%% file: main.tex
\documentclass{article}
\usepackage{iclr2027_conference,times}
\input{math_commands.tex}

\usepackage[T1]{fontenc}

\usepackage{hyperref}
\usepackage{url}
\usepackage{booktabs}
\usepackage{longtable}
\usepackage{array}
\usepackage{graphicx}
\usepackage{amsmath,amssymb}
\usepackage{xcolor}
\definecolor{refblue}{RGB}{0,0,128}\hypersetup{colorlinks=true,linkcolor=refblue,citecolor=refblue,urlcolor=refblue}%
\usepackage{refcount}
\usepackage{tikz}
\usetikzlibrary{arrows.meta}

\input{generated/macros}

\input{generated/planted_macros}
\input{generated/threshold_macros}
\input{generated/settings}
\input{terms}

\newcolumntype{A}{>{\raggedright\arraybackslash}p{2.1cm}}\newcolumntype{B}{>{\raggedright\arraybackslash}p{1.3cm}}\newcolumntype{C}{>{\raggedright\arraybackslash}p{2.9cm}}\newcolumntype{D}{>{\raggedright\arraybackslash}p{3.2cm}}\newcolumntype{E}{>{\raggedright\arraybackslash}p{3.4cm}}%
\newcolumntype{F}{>{\raggedright\arraybackslash}p{0.14\linewidth}}\newcolumntype{G}{>{\raggedright\arraybackslash}p{0.05\linewidth}}\newcolumntype{H}{>{\raggedright\arraybackslash}p{0.14\linewidth}}\newcolumntype{I}{>{\raggedright\arraybackslash}p{0.20\linewidth}}\newcolumntype{J}{>{\raggedright\arraybackslash}p{0.19\linewidth}}\newcommand{\tightcols}{\setlength{\tabcolsep}{3pt}}%
\newcolumntype{M}{>{\raggedright\arraybackslash}p{0.2\linewidth}}\newcolumntype{N}{>{\raggedright\arraybackslash}p{0.11\linewidth}}\newcolumntype{O}{>{\raggedright\arraybackslash}p{0.63\linewidth}}%
\newcommand{\tablegap}{\vspace{0.8em}}%

\title{TiaoQi: A Solved Game as Exact Ground Truth for Concept Discovery and Its Validators}

\author{David Y. Liu \\
Independent Researcher \\
\texttt{d.liu.apple.yu@gmail.com}}

\iclrfinalcopy

\begin{document}

\maketitle

\begin{abstract}
Concept-discovery methods return features with names, and the field validates a name against the model, its activations or human labels, never against whether the concept is true. A strongly solved game supplies that ground truth: every position has an exact value, so a claimed concept can be checked against it, and so can the test that validated it. We introduce TiaoQi, a benchmark on Chinese checkers that, to our knowledge, is the first to check every concept claim about a network against exact truth, and the first to use the same truth to grade its own tests, by measuring how often they pass a random direction and how often a passing feature passes again. On it, a standard sparse-autoencoder pipeline returns few but real causal handles on the network's moves: \AzMoveRealRange{} features per agent whose overwriting moves the network's play as the concept predicts, where random directions would pass \AzMoveNoiseSumRange{} times under the same rule. The handles fall on the positions of concepts that players of the game name, the features returned for a concept are needed for play as a set, and the count holds across seeds, layers, positions, dictionaries and rule variants. The same truth grades four of the field's validation practices. A control that shuffles the labels passes every dictionary we graded, while a random direction fired at the same rate does not. A pass rule that scores a feature by how it moves the network's value estimate, a common readout, lets \NullValueLo{} to \NullValueHi{} of random directions through. A single feature's label survives a fresh draw of controls about half the time, so claims belong at the level of counts. What a probe can read from the network and what the network's play uses come apart in both directions.
\end{abstract}

\section{Introduction}\label{sec:intro}
\input{sections/intro}

\section{Related work}\label{sec:related}
\input{sections/related}

\section{The testbed}\label{sec:testbed}
\input{sections/testbed}

\section{The grading protocol}\label{sec:protocol}
\input{sections/protocol}

\section{Results}\label{sec:results}
\input{sections/results}

\section{Discussion and limitations}\label{sec:discussion}
\input{sections/discussion}

\section{Conclusion}\label{sec:conclusion}
\input{sections/conclusion}\label{maintextend}

\typeout{MAINTEXT-ENDS-PAGE-\getpagerefnumber{maintextend}}

\bibliography{refs}
\bibliographystyle{iclr2027_conference}

\appendix

\section{Terms}\label{app:terms}
\input{appendix/glossary}

\section{Use of Large Language Models}\label{app:llm}
We used generative AI tools as general-purpose tools to assist with implementing experiment code and analysis scripts, analysing results, generating plots, and drafting and polishing sections of the paper, and we used the conference's paper-feedback tool once. All AI-assisted work was verified by the authors. The research idea, the experimental design and the conclusions are the authors'. The authors take full responsibility for all content.

\section{Position pools and the train/held-out split}\label{app:pool}
\input{appendix/pool_and_split}

\section{Solved tables}\label{app:tables}
\input{appendix/solved_worlds}

\section{Agents and training}\label{app:agents}
\input{appendix/agents_and_training}

\section{Candidate directions}\label{app:dictionary}
\input{appendix/feature_dictionary}

\section{The fact family}\label{app:facts}
\input{appendix/fact_family_and_controls}

\input{generated/facts_table}

\section{D1: the two-number representation score}\label{app:d1}
\input{appendix/d1_two_number}

\section{D2: the twin readout}\label{app:d2}
\input{appendix/d2_twin_readout}

\section{D3 and the set level}\label{app:d3}
\input{appendix/d3_and_set_level}

\section{The content-free null program}\label{app:null}
\input{appendix/null_program}

\section{The unresolved share and the census}\label{app:unresolved}
\input{appendix/unresolved_share_and_census}

\section{The cross-play exam}\label{app:exam}
\input{appendix/crossplay_exam}

\section{The shortcut pass and the erasure}\label{app:shortcut}
\input{appendix/shortcut_pass_and_erasure}

\section{Depth facts}\label{app:depth}
\input{appendix/depth_pass}

\section{The rule-variant worlds}\label{app:worlds}
\input{appendix/world_adapter}

\section{How the counts depend on the thresholds}\label{app:thresholds}
\input{appendix/thresholds}

\section{A planted handle through the causal rule}\label{app:planted}
\input{appendix/planted}

\section{What comes next, in full}\label{app:future}
\input{appendix/future_work}

\end{document}

%% file: math_commands.tex
\usepackage{amsmath,amsfonts,bm}

\def\eqref#1{equation~\ref{#1}}
\def\1{\bm{1}}

\DeclareMathAlphabet{\mathsfit}{\encodingdefault}{\sfdefault}{m}{sl}
\SetMathAlphabet{\mathsfit}{bold}{\encodingdefault}{\sfdefault}{bx}{n}

%% file: generated/macros.tex
\newcommand{\AzMoveRealLz}{17, 19, 12}

\newcommand{\AzMoveRealLo}{17, 26, 12}

\newcommand{\AzMoveRealLt}{18, 17, 15}

\newcommand{\AzMoveNoiseLz}{0, 0, 1.2}

\newcommand{\AzMoveNoiseLo}{0, 0, 1.3}

\newcommand{\AzMoveNoiseLt}{0, 0, 1.3}

\newcommand{\AzMoveRealSum}{52, 62, 39}

\newcommand{\AzMoveRealRange}{39--62}

\newcommand{\AzMoveNoiseSum}{0, 0, 3.8}

\newcommand{\AzMoveNoiseSumRange}{0--3.8}

\newcommand{\AfMoveRealSum}{54, 43, 48}

\newcommand{\AzValueRealLt}{22, 78, 81}
\newcommand{\AzValueRealLtLabel}{upper bound}
\newcommand{\AzValueNoiseLt}{18.8, 24.2, 15.1}

\newcommand{\AzValueRealLz}{0, 2, 10}

\newcommand{\AzValueNoiseLz}{23.9, 24.6, 18.2}

\newcommand{\AzValueRealLo}{6, 7, 1}

\newcommand{\AzValueNoiseLo}{22.7, 24.5, 15.2}

\newcommand{\FwHandles}{22, 23, 11}

\newcommand{\TrapHandles}{3, 0, 2}

\newcommand{\SacHandles}{9, 30, 16}

\newcommand{\RearHandles}{8, 2, 5}

\newcommand{\GwHandles}{3, 6, 2}

\newcommand{\NdHandles}{7, 1, 3}

\newcommand{\UnnamedMove}{7, 17, 15}

\newcommand{\CensusWinsLabel}{one seed}
\newcommand{\NullMoveAzLt}{0\%}

\newcommand{\NullMoveAzLtN}{490}

\newcommand{\NullMoveSchool}{1.5\%}

\newcommand{\NullValueAzLt}{3.4\%}

\newcommand{\NullValueKsix}{5.5\%}
\newcommand{\NullValueKsixLabel}{one seed}
\newcommand{\NullValueLo}{1.8\%}

\newcommand{\NullValueDenseHi}{4.3\%}

\newcommand{\NullValueHi}{5.5\%}

\newcommand{\NullMoveSelfMax}{0.5\%}

\newcommand{\RepassMoveAz}{4}

\newcommand{\RepassMoveAzN}{7}

\newcommand{\RepassValueAz}{10}

\newcommand{\RepassValueAzN}{20}

\newcommand{\RepassValueSo}{14}

\newcommand{\RepassValueSoN}{40}

\newcommand{\RepassMoveSo}{3}

\newcommand{\RepassMoveSoN}{6}

\newcommand{\RepassMoveSt}{1}

\newcommand{\RepassMoveStN}{3}

\newcommand{\RepassValueSt}{17}

\newcommand{\RepassValueStN}{40}

\newcommand{\RepassNMin}{3}

\newcommand{\RepassNMax}{40}

\newcommand{\SliceMedianLz}{0.082, 0.071, 0.059}

\newcommand{\PurityMedianLz}{0.124, 0.108, 0.116}

\newcommand{\PurityMedianLt}{0.116, 0.097, 0.110}

\newcommand{\SliceMedianLt}{0.089, 0.075, 0.104}

\newcommand{\ToldPurityLt}{0.124}

\newcommand{\ToldSliceLt}{0.246}

\newcommand{\DepthDetectors}{1}

\newcommand{\DepthLatents}{2{,}648}

\newcommand{\DepthNominal}{37\%}

\newcommand{\XuAfMoveRealLz}{17}
\newcommand{\XuAfMoveRealLzLabel}{one seed}
\newcommand{\XuAfMoveRealLo}{9}

\newcommand{\XuAfMoveRealLt}{15}

\newcommand{\XuAfMoveNoiseLz}{0}

\newcommand{\XuAzMoveRealLz}{19}

\newcommand{\XuAzMoveRealLo}{20}

\newcommand{\XuAzMoveRealLt}{17}

\newcommand{\XuAzMoveNoiseMax}{3.5}

\newcommand{\WTDefCard}{111}
\newcommand{\WTDefCardLabel}{one seed}
\newcommand{\WDefCard}{16}

\newcommand{\WAttCard}{221}

\newcommand{\WTAttCard}{221}

\newcommand{\BehAllWorld}{54.3\%}
\newcommand{\BehAllWorldLabel}{one seed}
\newcommand{\BehAllBase}{50.5\%}

\newcommand{\BehAllTaught}{81.0\%}

\newcommand{\BehAllRandom}{9.0\%}

\newcommand{\BehGiWorld}{43.6\%}
\newcommand{\BehGiWorldLabel}{one seed}
\newcommand{\BehGiBase}{32.7\%}

\newcommand{\BehWallWorld}{33.8\%}

\newcommand{\BehWallBase}{26.3\%}

\newcommand{\BehDefWorld}{35.8\%}

\newcommand{\BehDefRandom}{26.4\%}

\newcommand{\BehDefTaught}{75.1\%}

\newcommand{\ZStrag}{91, 61, 62}

\newcommand{\ZSac}{40, 45, 52}

\newcommand{\GwLinearLz}{0.698}
\newcommand{\GwLinearLzLabel}{one seed}
\newcommand{\GwLinearLt}{0.690}

\newcommand{\GwFallMin}{11.3\%}

\newcommand{\GwFallMax}{17.0\%}

\newcommand{\GwLookMin}{47.1\%}

\newcommand{\GwLookMax}{59.7\%}

\newcommand{\GwValueMin}{$-$0.34}

\newcommand{\GwValueMax}{$-$0.24}

\newcommand{\WorldRealMin}{26}

\newcommand{\WorldRealMax}{196}

\newcommand{\GwBoardLinear}{0.700}

\newcommand{\GwBoardMlp}{0.746}

\newcommand{\ProbeShiftMin}{$-$0.061}
\newcommand{\ProbeShiftMinLabel}{one seed}
\newcommand{\ProbeShiftMax}{0.150}

\newcommand{\ProbeShiftTypical}{0.014}

\newcommand{\PurityMedianLo}{0.121, 0.108, 0.113}

\newcommand{\SliceMedianLo}{0.081, 0.069, 0.052}

\newcommand{\SaeN}{3{,}023, 2{,}875, 1{,}900}

\newcommand{\CvecN}{73, 63, 71}

\newcommand{\CvecPurity}{0.082, 0.073, 0.088}

\newcommand{\CvecReal}{2, 3, 10}
\newcommand{\CvecRealLabel}{upper bound}
\newcommand{\CvecResolved}{64, 61, 49}

\newcommand{\ProbeN}{21, 21, 21}

\newcommand{\ProbePurity}{0.058, 0.057, 0.083}

\newcommand{\ProbeFwReal}{0, 0, 0}

\newcommand{\AzEligSum}{743, 852, 736}

\newcommand{\AzMoveRealLzS}{17}

\newcommand{\AzMoveRealLoS}{17}

\newcommand{\AzMoveRealLtS}{18}

\newcommand{\PairedAzLz}{0.57, 0.49, 0.58}

\newcommand{\PairedAzLo}{0.55, 0.50, 0.65}

\newcommand{\PairedAzLt}{0.43, 0.39, 0.38}

\newcommand{\PairedAfLz}{0.54, 0.51, 0.64}

\newcommand{\PairedAfLo}{0.55, 0.53, 0.47}

\newcommand{\PairedAfLt}{0.53, 0.43, 0.44}

\newcommand{\PairedToldLz}{0.53}
\newcommand{\PairedToldLzLabel}{one seed}
\newcommand{\PairedToldLo}{0.42}

\newcommand{\PairedToldLt}{0.15}
\newcommand{\PairedToldLtLabel}{one seed}
\newcommand{\PairedSchoolLz}{0.59}

\newcommand{\PairedSchoolLo}{0.22, 0.20}

\newcommand{\PairedSchoolLt}{0.19, 0.17}

\newcommand{\AboveNinetyAzLz}{0.41, 0.31, 0.42}

\newcommand{\AboveNinetyAzLo}{0.41, 0.32, 0.46}

\newcommand{\AboveNinetyAzLt}{0.28, 0.21, 0.27}

\newcommand{\AboveNinetyAfLz}{0.37, 0.35, 0.48}

\newcommand{\AboveNinetyAfLo}{0.40, 0.37, 0.34}

\newcommand{\AboveNinetyAfLt}{0.36, 0.23, 0.29}

\newcommand{\AboveNinetyToldLz}{0.34}

\newcommand{\AboveNinetyToldLo}{0.22}

\newcommand{\AboveNinetyToldLt}{0.09}

\newcommand{\AboveNinetySchoolLz}{0.36}

\newcommand{\AboveNinetySchoolLo}{0.12, 0.09}

\newcommand{\AboveNinetySchoolLt}{0.10, 0.08}

\newcommand{\AboveMedianAzLz}{0.79, 0.77, 0.82}

\newcommand{\AboveMedianAzLo}{0.78, 0.78, 0.87}

\newcommand{\AboveMedianAzLt}{0.69, 0.66, 0.53}

\newcommand{\AboveMedianAfLz}{0.76, 0.75, 0.85}

\newcommand{\AboveMedianAfLo}{0.77, 0.76, 0.69}

\newcommand{\AboveMedianAfLt}{0.78, 0.74, 0.69}

\newcommand{\AboveMedianToldLz}{0.80}

\newcommand{\AboveMedianToldLo}{0.71}

\newcommand{\AboveMedianToldLt}{0.23}

\newcommand{\AboveMedianSchoolLz}{0.88}

\newcommand{\AboveMedianSchoolLo}{0.41, 0.40}

\newcommand{\AboveMedianSchoolLt}{0.32, 0.31}

\newcommand{\PairedSelfMin}{0.38}

\newcommand{\PairedSelfMax}{0.65}

\newcommand{\AboveNinetySelfMin}{0.21}

\newcommand{\AboveNinetySelfMax}{0.48}

\newcommand{\RateFwWorld}{8.8\%}
\newcommand{\RateFwWorldLabel}{one seed}
\newcommand{\RateFwUnion}{4.1\%}

\newcommand{\RateRatioHi}{0.46}

\newcommand{\RateRatioLo}{0.039}

\newcommand{\LeakShare}{18\%}
\newcommand{\LeakShareLabel}{one seed}
\newcommand{\GwWinRows}{91{,}384}

\newcommand{\GwRows}{94{,}159}
\newcommand{\GwRowsLabel}{one seed}
\newcommand{\FwRealLz}{9}

\newcommand{\ZFwLz}{33.3, 63.7, 12.0}

\newcommand{\FwRepassLz}{5}

\newcommand{\ProbeDirPassMax}{0}
\newcommand{\ProbeDirPassMaxLabel}{upper bound}
\newcommand{\GwLinearSe}{0.0016}

\newcommand{\ErasedLinearLz}{0.522}

\newcommand{\ErasedMlpLz}{0.695}

\newcommand{\WCoopRepass}{47}
\newcommand{\WCoopRepassLabel}{one seed}
\newcommand{\WCoopRepassN}{58}

\newcommand{\WAttRepass}{17}

\newcommand{\WAttRepassN}{36}

\newcommand{\CvecRealAf}{3, 0, 1}

\newcommand{\CvecResolvedAf}{94, 67, 80}

\newcommand{\SaeWinRealLo}{2, 5, 0}

\newcommand{\SaeWinResolvedLo}{1{,}023, 757, 506}

\newcommand{\ZCvecWinAz}{3.7, 5.4}

\newcommand{\ZCvecOnlyMoveWTAtt}{129}
\newcommand{\ZCvecOnlyMoveWTAttLabel}{one seed}
\newcommand{\SaeNLz}{3{,}043, 2{,}988, 2{,}292}

\newcommand{\SaeNLt}{2{,}648, 2{,}904, 2{,}401}

\newcommand{\ToldMoveRealLz}{11}
\newcommand{\ToldMoveRealLzLabel}{one seed}
\newcommand{\ToldMoveRealLo}{8}

\newcommand{\ToldMoveRealLt}{1}

\newcommand{\ToldMoveNoiseLz}{0.5}

\newcommand{\ToldMoveNoiseLo}{0.7}

\newcommand{\ToldMoveNoiseLt}{3.5}

\newcommand{\SchoolMoveRealLzA}{5}

\newcommand{\SchoolMoveRealLoA}{8}

\newcommand{\SchoolMoveRealLtA}{1}

\newcommand{\SchoolMoveRealLzB}{3}

\newcommand{\SchoolMoveRealLoB}{10}

\newcommand{\SchoolMoveRealLtB}{2}

\newcommand{\TaughtMoveRealLtMax}{2}

\newcommand{\TaughtMoveNoiseLtMin}{2.2}

\newcommand{\SelfMoveRealLtMin}{14}

\newcommand{\SelfMoveRealLtMax}{21}

\newcommand{\EraseGapToldLz}{$-$0.239}
\newcommand{\EraseGapToldLzLabel}{one seed}
\newcommand{\EraseGapToldLzAfter}{$-$0.077}

\newcommand{\EraseGapSchoolLz}{$-$0.263}

\newcommand{\EraseGapSchoolLzAfter}{$-$0.074}

\newcommand{\EraseFakeToldLz}{$-$0.238}

\newcommand{\EraseFakeSchoolLz}{$-$0.263}

\newcommand{\EraseCostToldLz}{0.042}

\newcommand{\EraseCostSchoolLz}{0.025}

\newcommand{\EraseMoveToldLz}{45.7\%}

\newcommand{\EraseMoveSchoolLz}{34.6\%}

\newcommand{\NullBothDraws}{0.6\%}
\newcommand{\NullBothDrawsLabel}{one seed}
\newcommand{\NullBothDrawsN}{504}

\newcommand{\PairedAzMin}{0.38}

\newcommand{\PairedAzMax}{0.65}

\newcommand{\PairedAfMin}{0.43}

\newcommand{\PairedAfMax}{0.64}

\newcommand{\ShapeThreshold}{0.825}

\newcommand{\ShapeBa}{0.797}

\newcommand{\DelayGapMean}{15.1}

\newcommand{\BehDenialWorld}{32.1\%}

\newcommand{\BehDenialBase}{23.8\%}

\newcommand{\BehSomeWorld}{53.6\%}

\newcommand{\BehSomeBase}{55.9\%}

\newcommand{\AzMoveLayerMin}{12}

\newcommand{\AzMoveLayerMax}{26}

\newcommand{\XuAzSetsPass}{46}
\newcommand{\XuAzSetsPassLabel}{one seed}
\newcommand{\XuAzSets}{59}

\newcommand{\XuAzDecoy}{2}

\newcommand{\XuAzNsets}{104}

\newcommand{\XuAfSetsPass}{42}

\newcommand{\XuAfSets}{54}

\newcommand{\XuAfDecoy}{0}

\newcommand{\XuAfNsets}{98}

\newcommand{\XuToldDecoy}{20}

\newcommand{\XuToldNsets}{115}

\newcommand{\CandSetsPassAz}{40, 46, 52}

\newcommand{\CandSetsAz}{49, 53, 58}

\newcommand{\DecoyAz}{0, 1, 5}

\newcommand{\NsetsAz}{90, 94, 99}

\newcommand{\UnnamedMoveAf}{9, 4, 10}

\newcommand{\DepthDetMax}{2}

\newcommand{\DepthFeatMin}{778}

\newcommand{\DepthFeatMax}{3{,}043}

\newcommand{\StateStrictMax}{1}

\newcommand{\StragResolvedLz}{34}

\newcommand{\StragPerRowLz}{14}

\newcommand{\StragRealLz}{3}

\newcommand{\StallShareGenMin}{82\%}

\newcommand{\StallShareGenMax}{83\%}

\newcommand{\StallShareXp}{52\%}

\newcommand{\AfMoveNoiseSumRange}{0--3.6}

\newcommand{\StragDrop}{0.48, 0.27, 0.21}

\newcommand{\StragRandMin}{0.003}

\newcommand{\StragRandMax}{0.005}

\newcommand{\SacDrop}{0.28, 0.28, 0.18}

\newcommand{\SacRandMin}{$-$0.001}

\newcommand{\SacRandMax}{0.022}

\newcommand{\LeakGreedyMax}{0.02}

\newcommand{\LeakAllMax}{0.04}

\newcommand{\LeakNPerm}{200}

\newcommand{\SaeLatents}{4{,}096}

\newcommand{\MixOptZ}{32\%}
\newcommand{\MixOptZLabel}{one seed}
\newcommand{\MixRandZ}{38\%}

\newcommand{\MixGreedyZ}{30\%}

\newcommand{\LabChangeReal}{2}

\newcommand{\LabRealN}{73}

\newcommand{\LabChangeMin}{2\%}

\newcommand{\LabChangeMax}{10\%}

\newcommand{\DthreeAloneMin}{7\%}

\newcommand{\DthreeAloneMax}{20\%}

\newcommand{\FwTgtStall}{0.93, 0.94, 0.88}

\newcommand{\FwTgtStallXp}{0.61}

\newcommand{\FwMarginGraded}{0.21, 0.19, 0.14}

\newcommand{\FwMarginCond}{0.01, 0.02, 0.01}

\newcommand{\EffScoreMed}{0.21, 0.18, 0.13}

\newcommand{\EffCtlMeanMed}{0.027, 0.015, 0.023}

\newcommand{\EffCtlMaxMed}{0.12, 0.07, 0.06}

\newcommand{\EffDepMed}{0.016, 0.016, 0.014}

\newcommand{\EffSeMed}{0.013, 0.014, 0.013}

\newcommand{\EffGtSe}{37, 43, 25}

\newcommand{\EffGtTwice}{18, 22, 8}

\newcommand{\EffN}{52, 62, 39}

\newcommand{\EffRatioMed}{0.11, 0.15, 0.11}

\newcommand{\ResolvedMoveLzS}{677}

\newcommand{\EligLzS}{241}

\newcommand{\SaeNLzS}{3{,}043}

\newcommand{\WilsonFwLtUpper}{0.78\%}

\newcommand{\WilsonFwLtExpUpper}{1.0}

\newcommand{\PlantedCorrect}{44}

\newcommand{\PlantedN}{46}

\newcommand{\PlantedEstarMin}{0.87}

\newcommand{\SaeVarAzMin}{0.83}

\newcommand{\SaeVarAzMax}{0.89}

\newcommand{\SaeDeadAzMin}{0.12}

\newcommand{\SaeDeadAzMax}{0.29}

\newcommand{\SaeVarAllMin}{0.67}

\newcommand{\SaeVarAllMax}{0.98}

\newcommand{\SaeDeadAllMin}{0}

\newcommand{\SaeDeadAllMax}{0.71}

\newcommand{\PrecMed}{0.23, 0.05, 0.03}

\newcommand{\RecallMed}{0.014, 0.022, 0.023}

\newcommand{\NamedFw}{22, 23, 5}

\newcommand{\NamedSharp}{9, 3, 3}

\newcommand{\NamedOffType}{4, 5, 5}

\newcommand{\NamedStall}{4, 2}

\newcommand{\XuFwHandles}{6}

\newcommand{\XuRearHandles}{13}

\newcommand{\XuGwHandles}{13}

\newcommand{\XuNdHandles}{13}

\newcommand{\XuTrapHandles}{8}

\newcommand{\XuSacHandles}{2}

\newcommand{\PubDiffIllegal}{80{,}757{,}600}

\newcommand{\PubDiffWins}{$-$31{,}173{,}059}

\newcommand{\PubDiffDraws}{$-$18{,}411{,}482}

%% file: generated/planted_macros.tex
\newcommand{\PlReps}{5}
\newcommand{\PlStrengths}{6}

\newcommand{\PlFootprintHigh}{0.19}
\newcommand{\PlZeroN}{15}
\newcommand{\PlZeroMaxZ}{1.83}
\newcommand{\PlNullResolved}{76}
\newcommand{\PlNullDrawn}{100}
\newcommand{\PlFirstPassLow}{0.08}

\newcommand{\PlLastFailLow}{0.04}
\newcommand{\PlBarLow}{0.045}

\newcommand{\PlFirstPassHigh}{0.16}
\newcommand{\PlBarHighA}{0.094}
\newcommand{\PlBarHighB}{0.118}
\newcommand{\PlStrictAtLastFail}{5}
\newcommand{\PlPerRowAtLastFail}{0}
\newcommand{\PlWriteDv}{0.124}

\newcommand{\PlCardBar}{0.049}
\newcommand{\PlCardBarLo}{0.038}
\newcommand{\PlCardBarHi}{0.112}
\newcommand{\PlCardN}{151}

\newcommand{\PlLeakMedian}{0.08}

\newcommand{\PlDoneBa}{0.985}

%% file: generated/threshold_macros.tex
\newcommand{\ThrRealFloorLo}{150, 128, 52}
\newcommand{\ThrRealFloorHi}{21, 28, 24}
\newcommand{\ThrNoiseMax}{5.6}
\newcommand{\ThrBarMaxChangePct}{41\%}
\newcommand{\ThrNoiseMaxWhere}{seed 2, floor 3,000 fires}

\newcommand{\SetBarFeatTwo}{44, 47, 53}
\newcommand{\SetBarDecoyTwo}{0, 2, 8}

\newcommand{\SetBarFeatFour}{39, 44, 51}
\newcommand{\SetBarDecoyFour}{0, 1, 3}

%% file: generated/settings.tex
\newcommand{\SetSixPositions}{2{,}313{,}100{,}389{,}600}%
\newcommand{\SetPairs}{500}%
\newcommand{\SetPairsWorld}{100}%
\newcommand{\SetControls}{40}%
\newcommand{\SetZ}{3.0}%
\newcommand{\SetFakeMargin}{2}%
\newcommand{\SetTowardFloor}{50}%
\newcommand{\SetTwinSearch}{400}%
\newcommand{\SetDonorTol}{0.05}%
\newcommand{\SetPrefix}{6}%
\newcommand{\SetPoolTarget}{6{,}600{,}000}%
\newcommand{\SetPoolTargetW}{500{,}000}%
\newcommand{\SetCapSix}{3{,}000}%
\newcommand{\SetCapWorld}{200}%
\newcommand{\SetTrainShare}{0.5}%
\newcommand{\SetRateTarget}{0.15}%
\newcommand{\SetSixCanon}{578{,}944{,}875{,}600}%
\newcommand{\SetWitnessK}{7}%
\newcommand{\SetCheckSample}{500{,}000}%
\newcommand{\SetWidth}{512}%
\newcommand{\SetBlocks}{3}%
\newcommand{\SetSims}{128}%
\newcommand{\SetGamesPerIter}{256}%
\newcommand{\SetBuffer}{200{,}000}%
\newcommand{\SetSteps}{400}%
\newcommand{\SetContempt}{-0.5}%
\newcommand{\SetIters}{1{,}000}%
\newcommand{\SetSnap}{50}%
\newcommand{\SetGateGames}{128}%
\newcommand{\SetGateThresh}{0.55}%
\newcommand{\SetAuxWeight}{0.25}%
\newcommand{\SetAuxFacts}{sacrifice, only\_move}%
\newcommand{\SetDietShare}{0.5}%
\newcommand{\SetExpansion}{8}%
\newcommand{\SetTopK}{16}%
\newcommand{\SetSaeEpochs}{4}%
\newcommand{\SetSaeBatch}{4{,}096}%
\newcommand{\SetSaeLr}{1e-3}%
\newcommand{\SetAliveCausal}{100}%
\newcommand{\SetAliveDOne}{1{,}000}%
\newcommand{\SetAliveDOneW}{500}%
\newcommand{\SetCvecSeeds}{8}%
\newcommand{\SetCvecMerge}{0.95}%
\newcommand{\SetProbeRidge}{1e-2}%
\newcommand{\SetUnresolvable}{mutual\_stall, pseudo\_dead, draw}%
\newcommand{\SetMoveFacts}{only\_move, forced\_wait, greedy\_wrong, straggler\_critical, premature\_entry\_trap, nd\_blunder, sacrifice, sacrifice\_deep, sacrifice\_soon, dual\_threat}%
\newcommand{\SetSlices}{3}%
\newcommand{\SetRandReadouts}{500}%
\newcommand{\SetFireFloor}{6{,}000}%
\newcommand{\SetRungDraws}{10}%
\newcommand{\SetKLadder}{1, 2, 4, 8}%
\newcommand{\SetRandSets}{10}%
\newcommand{\SetDecoySets}{3}%
\newcommand{\SetSetZ}{3}%
\newcommand{\SetSetRowCap}{20{,}000}%
\newcommand{\SetSignMin}{6}%
\newcommand{\SetNullDirs}{200}%
\newcommand{\SetWilsonZ}{1.96}%
\newcommand{\SetFakeQuantile}{0.9}%
\newcommand{\SetInspect}{20}%
\newcommand{\SetExamNets}{nine}%
\newcommand{\SetExamPairs}{36}%
\newcommand{\SetNcRatio}{2}%
\newcommand{\SetRefFloor}{1{,}000}%
\newcommand{\SetFakeDraws}{200}%
\newcommand{\SetRandErase}{10}%
\newcommand{\SetResidueSE}{3.0}%
\newcommand{\SetWidths}{16, 64, 256, 1024}%
\newcommand{\SetBoot}{200}%
\newcommand{\SetGapSE}{2}%
\newcommand{\SetDepthK}{7}%
\newcommand{\SetDepthRungs}{1, 3, 5}%
\newcommand{\SetKd}{6}%
\newcommand{\SetWorldPairs}{100}%
\newcommand{\SetFireDensity}{0.0029}%
\newcommand{\SetNoiseDraws}{300}%

%% file: terms.tex
\newcommand{\defterm}[1]{\emph{#1}}
\newcommand{\CapTerm}[1]{\expandafter\MakeUppercase #1}%
\newcommand{\structural}[1]{#1}%
\newcommand{\tTable}{solved table}%
\newcommand{\tFact}{fact}%
\newcommand{\tFamily}{fact family}%
\newcommand{\tMoveFact}{move fact}%
\newcommand{\tStateFact}{state fact}%
\newcommand{\tCandidate}{candidate}%
\newcommand{\tPatch}{activation patching}%
\newcommand{\tSae}{sparse autoencoder}%
\newcommand{\tProbe}{linear probe}%
\newcommand{\tCvec}{concept vector}%
\newcommand{\tSelfPlay}{self-play agent}%
\newcommand{\tTaught}{taught agent}%
\newcommand{\tGenPool}{agent-free pool}%
\newcommand{\tPlayPool}{cross-play pool}%
\newcommand{\tScoring}{scoring positions}%
\newcommand{\tCell}{distance cell}%
\newcommand{\tDetector}{detector score}%
\newcommand{\tPurity}{purity margin}%
\newcommand{\tSlice}{matched random slice}%
\newcommand{\tFake}{value-blind fake}%
\newcommand{\tTwin}{twin}%
\newcommand{\tControls}{matched controls}%
\newcommand{\tGradDir}{value-gradient direction}%
\newcommand{\tStrict}{strict bar}%
\newcommand{\tPerRow}{per-row rule}%
\newcommand{\tRung}{random-direction rung}%
\newcommand{\tReal}{\textsc{real}}%
\newcommand{\tNull}{content-free direction}%
\newcommand{\tNoise}{noise count}%
\newcommand{\tSetTest}{set-level test}%
\newcommand{\tDecoy}{decoy set}%
\newcommand{\tPratio}{participation ratio}%
\newcommand{\tLeace}{LEACE}%
\newcommand{\tUnnamed}{unnamed}%
\newcommand{\tExam}{cross-play exam}%
\newcommand{\tShortcut}{greedy-rule pass}%
\newcommand{\tLookAlike}{look-alike positions}%
\newcommand{\tDepth}{conversion depth}%
\newcommand{\tDelay}{delay world}%
\newcommand{\tCoop}{cooperative world}%
\newcommand{\tOnSchedule}{on-schedule move}%
\newcommand{\tBench}{benchmark}%
\newcommand{\tTestbed}{testbed}%
\newcommand{\tProtocol}{grading protocol}%
\newcommand{\tCard}{report card}%
\newcommand{\tHandle}{causal handle}%

%% file: sections/intro.tex
A concept-discovery method takes a trained network and returns features, directions in its activations, each with a name. The name comes from one of three sources. A person, or a language model that then predicts the feature's own activations, inspects the positions that most excite it \citep{templeton2024scaling, paulo2025autointerp}; a probe is fitted to a labelled concept \citep{hewitt2019control}; or the feature is pushed and the change in the output is scored \citep{turner2024steering}. Each compares the feature with the model, with its own activations or with labels people wrote. None compares it with whether the concept is true. The authors of the largest such study record that whether a feature fires wherever its concept is present could not be measured rigorously \citep{templeton2024scaling}; an exact table answers that question, and its converse, by construction.

That comparison is not available where discovery is practised, because nobody knows the truth there. A chess feature named ``a sacrifice is right here'' can be checked against an engine or a grandmaster, and both are opinions. The field says so itself. The survey of concept-description evaluation sorts its metrics into five families, simulation, input-based, output-based, semantic similarity and human judgment, and none compares the description with whether the concept is true of the domain \citep{feldhus2025interpreting}. Every benchmark with known truth constructs its system or scores a proxy, and the work closest to ours in spirit builds simulated systems with known explanations precisely because, in its words, naturally occurring systems paired with objective ground truth are missing \citep{meloux2026validating} (Section~\ref{sec:related}). Interpretability methods are meanwhile run on production models, where no concept claim can be checked at all; a solved domain is where a method and the tests that validate it can be given measured error rates first.

\begin{figure}[t]
\centering
\includegraphics{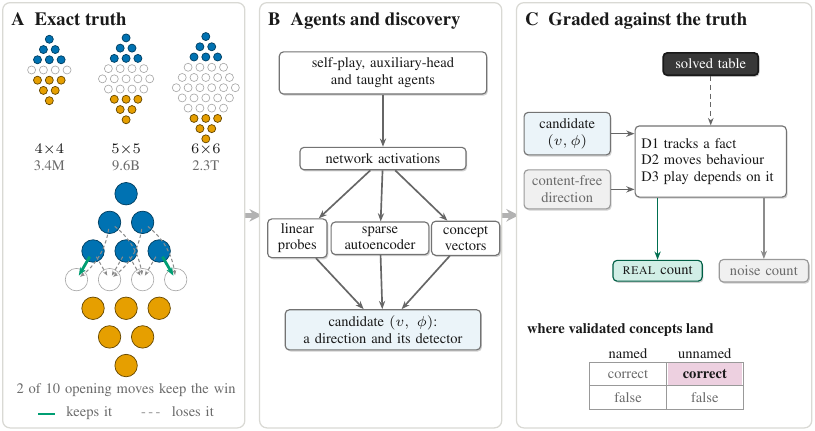}%
\caption{The \tBench{} in one picture. (A) The \tTestbed{}: strongly solved boards, every position with an exact value (the $4{\times}4$ board is drawn, its opening moves labelled by the table as keeping or losing the win; the grading is on $6{\times}6$). (B) Three kinds of agent and three discovery methods propose candidates. (C) The \tProtocol{} grades each candidate against the solved table beside directions with no fact content, which give the \tNoise{}, the count random directions would reach, printed beside every count on the \tCard{}; a validated concept lands in one of four cells.}
\label{fig:overview}
\end{figure}

A strongly solved game supplies one. Chinese checkers on the $6{\times}6$ board with six pieces a side has \SetSixPositions{} positions and a table that gives every one its exact value under best play \citep{sturtevant2019strongly}. From that table and the board, any yes-or-no property of a position that we care to define can be computed exactly for every position; we call such a property a fact. Whether the mover must wait, whether a retreat is the only good move and whether a greedy advance loses the game are three such properties. Agents trained by self-play never see the table, and their internals can be graded against it. A competent agent must carry an accurate model of the game's dynamics \citep{richens2025general}; whether it carries true strategic concepts is the open question. The substrate is one game family on boards up to $6{\times}6$, and a concept is graded only if it can be written as a fact; that restriction is what makes every claim decidable. The field made the same trade once before, when board-state recovery became the ground truth for evaluating dictionaries because open domains offered none \citep{karvonen2024measuring}.

We build a \defterm{\tBench{}} on this substrate in two parts (Figure~\ref{fig:overview}). The \defterm{\tTestbed{}} is the material, four exact tables, a family of exact \tFact{}s drawn from the game's lore, position pools, trained agents, and two rule-variant worlds with tables of their own (Section~\ref{sec:testbed}). The \defterm{\tProtocol{}} is the scoring, with representation, causal, dependence and set-level tests under matched controls, and a null program that sends random directions through the same tests to measure the protocol's own false-pass and re-pass rates (Section~\ref{sec:protocol}). Its output is a \defterm{\tCard{}} per method and agent, on which a sparse-autoencoder pipeline returns a few dozen \defterm{\tHandle{}s} per agent on the network's moves, directions that pass the protocol's interventions where random directions almost never do, on the positions of the game's own strategic concepts, and four validation practices are measured against the same truth (Section~\ref{sec:results}).

Our contributions are four. (\structural{1}) The \tTestbed{} is the first where every concept claim about a trained network can be checked against exact truth, released with a small version that runs end to end (Section~\ref{sec:testbed}). (\structural{2}) The \tProtocol{} is the first whose own false-pass rate on random directions and re-pass rate are measured on the network under study (Sections~\ref{sec:protocol} and~\ref{sec:graders}). (\structural{3}) The findings are the first discovered concepts graded against exact truth: features that track exact facts, sets of features that play needs, and a few dozen causal handles per agent, named and unnamed, whose count holds across pools, dictionaries and rules (Sections~\ref{sec:returns} to~\ref{sec:travels}). (\structural{4}) The lessons for validation practice are that a control that shuffles the labels certifies every dictionary, a pass rule that scores a feature by how it moves the network's value estimate lets \NullValueLo{} to \NullValueHi{} of random directions through, a single feature's label is one draw, and decodable and used come apart in both directions (Sections~\ref{sec:graders}, \ref{sec:concepts} and~\ref{sec:discussion}).

%% file: sections/related.tex
\paragraph{Validating discovered features.}
A discovered feature is validated, in the literature that discovers them, against the model. Top-activation naming checks that the named concept is present where the feature fires and that pushing the feature moves the output \citep{templeton2024scaling}; the same authors record that the reverse question, whether the feature fires wherever the concept is present, could not be measured rigorously. %
Automated interpretation, steering, probing under a control task and concept activation vectors score a feature against its own activations, the outputs or a supplied direction \citep{paulo2025autointerp, turner2024steering, hewitt2019control, belinkov2022probing, kim2018tcav}. %
In game agents, where discovery has advanced furthest, the validators are agreement with expert or engine labels, puzzles solved correctly ``according to AZ's solution'', teachability, Elo lost on removal, and probe accuracy, which does not certify a concept's identity \citep{mcgrath2022acquisition, lovering2022evaluation, palsson2023unveiling, hammersborg2022reinforcement, schut2025bridging, palsson2024empirical, lysnaes2025probing}. %
None compares the concept with the truth of the domain.
The field has begun to measure how much these validators let through: random directions pass them, features differ across seeds, proxy metrics miss practical quality, and a patching result can be an illusion of the subspace or the metric \citep{korznikov2026sanity, paulo2025seeds, karvonen2025saebench, makelov2023subspace, zhang2024patching, reblitz2026calibrating}. Concurrent work shows that probe-decodable and behaviourally used directions barely overlap, each against the model's own behaviour \citep{decodability2026, misrouted2026, internalstate2026}. %
No work we know measures the false-pass rate of its own causal rule. %
Two recent assessments find that on detecting or steering a known concept, judged against labels a language model wrote, simpler methods beat sparse autoencoders, and place the autoencoders' use at finding concepts nobody named in advance \citep{peng2025position, wu2025axbench}; the largest such study reports that many of its own features are not adequately monosemantic \citep{gao2024scaling}. We grade causal handles against a solved table, where the same pipeline returns a few dozen per agent, far above the count random directions reach. %
Our protocol measures the same failure modes against exact truth, prints their rates beside every count, grades causal handles rather than detection, and runs the decodability dissociation in the direction the language-model setting cannot. %

\paragraph{Benchmarks with known truth.}
Where interpretability benchmarks have ground truth, they obtain it by construction, from a compiled or specified system, a simulated explanation, or labels that a language model wrote or approximates \citep{lindner2023tracr, gupta2024interpbench, meloux2026validating, sage2024scalable, wu2025axbench}. %
Where the system is real, the metrics are proxies; SAEBench names the availability of ground-truth data as its ceiling \citep{karvonen2025saebench}, and the closest work in spirit grades a specified explanation, not a discovered one \citep{meloux2026validating}. %
Even where truth is exact it has served faithfulness to the model rather than truth about a domain \citep{lange2026clt, jacovi2020towards}. %
None of these has a real, unmodified system with exact truth over its whole state space; ours obtains that truth from the domain, for networks trained the ordinary way, and measures its grader's error rate, which none of the above reports. %

\paragraph{Games as ground truth.}
Games supply one. The line that founded the study of learned world models defines its truth as the board state and trains no model toward winning play \citep{li2023emergent}. Its extensions to chess, to poker, to seven language models and to edits of the represented state keep that truth \citep{karvonen2024chess, karvonen2024measuring, othello2025revisiting, poker2025beliefs, chess2025statetracking, probeedits2026, tpr2026}. %
Exact game truth already grades decisions, human chess moves against endgame tablebases and the play of trained agents against solved small games \citep{anderson2016assessing, matsuzaki2024mini2048, marasco2025tictactoe, alphazero2026sparse}, and superhuman strength coexists with false belief \citep{lin2024limitations, wang2023adversarial, karki2024evaluating}. Activation patching on a chess network shows that it represents the future moves of a puzzle's solution and that its probability of the solution move depends on them, with the puzzle's annotated line as the yardstick \citep{jenner2024lookahead}. %
Sparse autoencoders on a game agent's internals have been matched to named strategies with no causal test \citep{gohr2026}, and a controlled suite of Othello rule variants studies how one transformer organises several world models \citep{chawla2026metaothello}. %
The content of a network's representations has not been graded against exact game truth; we grade discovered concepts against each world's own solved table, and we use rule variants to measure what a rule induces. %

%% file: sections/testbed.tex
\paragraph{Solved tables and facts.}
A \defterm{\tTable{}} assigns every position of a game its exact value under best play, which is a win, a draw or a loss for the player to move. We grade against the table of $6{\times}6$ Chinese checkers with six pieces per side, which holds \SetSixPositions{} positions. A \defterm{\tFact{}} is a yes-or-no property of a position that is computed exactly from the table and the board, and never from a network; the \defterm{\tFamily{}} is the fixed list of \tFact{}s we grade against (Appendix~\ref{app:facts}). A \defterm{\tMoveFact{}} is about which moves keep the solved value, and it is graded on the move the network's policy ranks first, without search. An example is \texttt{only\_move}, which holds when the mover has a win or a draw and exactly one legal move keeps it. A \defterm{\tStateFact{}} is about the position itself and is graded on the network's value head. Because every \tFact{} is exact, a claim that a learned feature detects one can be checked position by position.

\paragraph{What is not a fact.}
A property that comes in degrees, such as how cramped a position is, until a chosen cut turns it into a yes or no; a plan over several moves; a property of the agent's policy rather than of the position; and anything the table and the board do not determine: none of these can be written as a yes-or-no property computed from them, and no such concept is graded. A feature for such a concept is attached to the \tFact{} it detects best, which overlaps its concept only in part, and its twin positions are chosen by that \tFact{}'s label rather than by the concept it tracks, so it is more likely to fail the causal tests than to pass them. What the family misses is therefore measured as a residue: \UnnamedMove{} of the self-play agent's move-side handles match no \tFact{} in the family (Section~\ref{sec:concepts}).

\paragraph{Positions and the split.}
Every number is read on positions from games. An \defterm{\tGenPool{}} holds the positions of complete games played by three generators that involve no trained agent (optimal play after a short random prefix, random play and distance-greedy play), in equal shares and with duplicates removed. Games, not positions, are split at random into a training half and a held-out half. The training half fits every threshold, probe and erasure; the held-out half is the only side any number is read on, and within it we score the \defterm{\tScoring{}}, where the mover has a win or a draw to keep. Matched controls draw from a position's \defterm{\tCell{}}, the pair of both sides' distances to goal (Appendix~\ref{app:pool}).

\paragraph{Agents.}
The subject is a \tSelfPlay{}, a residual network with \SetBlocks{} blocks of width \SetWidth{} trained by self-play with tree search for a fixed budget, with the graded snapshot chosen by a playoff that never consults the \tTable{}. Two references stand beside it. One is a second self-play arm with an auxiliary head trained on two exact \tFact{}s. The other is a \defterm{\tTaught{}} of the same architecture trained by supervision on the \tTable{} itself; its value head was trained on the table, so every value-side test is trivial for it, and it is a ceiling and a control, not the study's subject. Each arm has up to three seeds, and we report values per seed and never a pooled mean (Appendix~\ref{app:agents}).

\paragraph{Rule-variant worlds.}
To measure what a rule induces, we change it. In the \defterm{\tDelay{}} on the $5{\times}5$ board a defender delays an attacker's arrival, and in the \defterm{\tCoop{}} both sides work to swap camps; each has its own exact table. The readout is what the agent plays: how often its move is an \defterm{\tOnSchedule{}}, one that realizes the table's value, on the positions where a \tFact{} holds. We read this for the world's own agent beside a base control, a \tSelfPlay{} of the unmodified game on the same positions, so that the difference isolates the rule. A \tTaught{} and a random mover give the ceiling and the floor (Appendix~\ref{app:worlds}).

%% file: sections/protocol.tex
The protocol grades each candidate direction in three stages, and each stage rules out what the one before cannot. D1 is correlational: it measures how well the candidate's firing tracks a \tFact{} and sets no pass bar. D2 is an intervention. It overwrites the candidate's coordinate at a position where the \tFact{} holds with its value at a matched position where it is false, and passes the candidate only if play changes more than under matched random pushes and a fake that knows only how common the \tFact{} is. D3 is a second intervention on the same pairs: the fact-false swap must cost more than a fact-true swap, beyond a band of random directions, so that the change depends on the \tFact{}'s content. A candidate that passes D2 and D3 and fires often enough to be tested is \tReal{}, and only a \tReal{} candidate is called a \tHandle{}. The same chain run on random directions gives the \tNoise{}, the rule's own false-pass rate times the eligible candidates. The set-level test puts a different question, necessity, to all the directions assigned to a \tFact{} at once.

\paragraph{Candidates.}
A \defterm{\tCandidate{}} is a pair $c = (v, \phi)$ of a unit direction $v$ in one layer's activations and a detector $\phi$ that says where it fires. The \tCandidate{}s we grade are the latents of a \tSae{} \citep{cunningham2023sparse, bricken2023monosemanticity, gao2024scaling}, a dictionary of directions of which a few are active on any position, the form that superposition motivates \citep{elhage2022superposition}. One is trained on each layer's activations, with \SetExpansion{} latents per input dimension (\SaeLatents{} at width \SetWidth{}), of which \SetTopK{} are active on a position. Two further methods provide comparison rows. \CapTerm{\tCvec}s are directions built from the network's own value and policy signals and never see the table, and a \tProbe{} \citep{gurnee2023haystack} is fitted to each \tFact{} directly, which makes it a reference and never a discovery. Each \tCandidate{} is assigned the \tFact{} it detects best on the held-out half, with its threshold and polarity fitted on the training half (Appendix~\ref{app:dictionary}). Appendix~\ref{app:terms} contains the terms.

\paragraph{D1: does the candidate track a fact?}
A sparse feature cannot reach a high balanced accuracy on a \tFact{} that is more common than the feature's firing, so a single accuracy would rank features by how often they fire. D1 therefore reports the \defterm{\tPurity{}} for a sparse \tCandidate{}, the share of the held-out positions where it fires on which its \tFact{} holds, minus the share that the distance profile of those positions alone would give. For a feature assigned to the rear-piece rule (every move that keeps the value moves the mover's rearmost piece), the margin is how much more often that holds where the feature fires than at other positions with the same distances to goal. Each margin is read beside two bands computed on the same row. One is the margin of the shuffled-label control, which keeps the feature's firing density and distance profile and nothing else; the other is the margins of \SetSlices{} \defterm{\tSlice{}s}, random directions of the same space thresholded to the same firing rate. D1 supports a comparison between latents and such slices; it sets no pass threshold (Appendix~\ref{app:d1}).

\begin{figure}[t]
\centering
\includegraphics{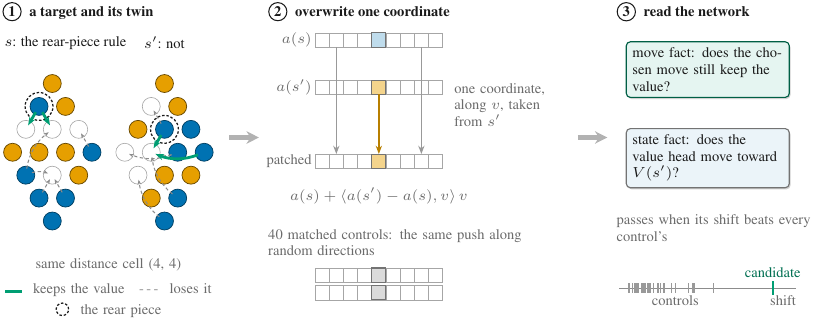}%
\caption{The twin patch of D2, on two real positions. (\structural{1}) A target $s$ where the \tFact{} holds, here the rear-piece rule: the mover is winning, every move that keeps the win (green) moves the ringed piece, the one farthest from its goal, and every move of another piece loses it; and a \tTwin{} $s'$ from the same \tCell{} where the rule is false, since a move of another piece keeps the win; both on the $4{\times}4$ board. (\structural{2}) The \tCandidate{}'s coordinate at $s$ is overwritten with its value at $s'$, beside \SetControls{} random pushes of equal size. (\structural{3}) The network is recomputed and its readout compared with the controls'; the ticks of the bar are schematic (Appendix~\ref{app:d2}).}
\label{fig:twinpatch}
\end{figure}

\paragraph{D2: does the candidate move behaviour?}
D2 tests whether the network's behaviour depends on the \tCandidate{} in the way its \tFact{} predicts. We take held-out positions $s$ where the \tCandidate{} fires and the \tFact{} holds, and for each a \defterm{\tTwin{}} position $s'$, matched on distance to goal, where the \tFact{} is false. We replace the \tCandidate{}'s coordinate at $s$ with its value at $s'$, an interchange intervention \citep{geiger2021causal} on one coordinate, so that $a(s)$ becomes $a(s) + \langle a(s') - a(s), v\rangle v$ (Figure~\ref{fig:twinpatch}). For a \tMoveFact{} the score is the resulting drop in how often the network's chosen move keeps the solved value; for a \tStateFact{} it is the share of pairs whose value estimate moves toward the \tTwin{}'s true value. A \tCandidate{} passes the \defterm{\tStrict{}} if it beats every one of \SetControls{} random pushes of equal size, shifts of the activation at $s$ along random directions by as much as the \tCandidate{}'s coordinate moved, and their mean by three of their standard deviations; it passes the \defterm{\tPerRow{}} if it also beats a \defterm{\tFake{}}, a direction that knows the \tFact{}'s density and nothing else, by \SetFakeMargin{} game-clustered standard errors and, on a \tStateFact{}, the value head's own gradient (Appendix~\ref{app:d2}). On a \tMoveFact{} the pushes are sized by their effect on the value head (Appendix~\ref{app:d2} says what protects that readout from pushes that are too small).

\paragraph{D3 and the \tReal{} label.}
D3 is the dependence test, run on the pairs of D2. It measures whether the agent's play depends on the \tCandidate{}'s \tFact{} content more than on a random direction. The \tCandidate{}'s coordinate is replaced twice, once from a \tTwin{} where the \tFact{} is false and once from a \tTwin{} where it is true, the second chosen as far from the target in activation space as the first. The effect is the difference between the two drops in value-keeping play. For a rear-piece feature, the first swap comes from a position where a value-keeping move of another piece exists and the second from one where every value-keeping move moves the rear piece. Play that relies on the feature then suffers more from the first swap than from the second. The same swap with \SetRungDraws{} random directions gives a band, and the D3 condition requires that the effect exceed the band's mean by more than its standard deviation. A \tCandidate{} is \defterm{\tReal{}} when it passes the \tPerRow{} of D2 and meets the D3 condition while firing on at least \SetFireFloor{} held-out \tScoring{} (Appendix~\ref{app:d3}). Appendix~\ref{app:thresholds} moves each of these bars and the firing floor to other values and prints the count beside its noise count at every setting.

\paragraph{The noise count.}
A count of \tReal{} \tCandidate{}s means little without the count that random directions would reach under the same rule. For a cell (one agent, layer, \tFact{} and polarity) we send random directions, fired at the density of the agent's own \tReal{} latents, through the entire chain with fresh \tTwin{}s and controls. We record the rate at which they come out \tReal{}. That rate times the number of eligible latents is the \defterm{\tNoise{}}. It is printed beside every \tReal{} count together with its status, measured on that cell or borrowed from a neighbouring cell by a rule fixed in advance (Appendix~\ref{app:null}).

\paragraph{The set-level test.}
Necessity cannot be established one feature at a time by removal, because the other members of a redundant set stand in for the one removed. The \defterm{\tSetTest{}} therefore removes all directions a method assigned to a \tFact{} at once, every forced-wait feature of the dictionary together, for example. It compares the drop in value-keeping play with \SetRandSets{} random sets and \SetDecoySets{} \defterm{\tDecoy{}s} of the same size \citep{matched2026interventions}, at sizes $\{\SetKLadder\}$ and at the full set. A set that fills half the layer is read at the small sizes only, since there a random set removes as much as any other (Appendix~\ref{app:d3}).

\paragraph{Named and unnamed.}
Each \tReal{} latent is sorted once. It is set aside if its \tFact{} is a value class (who is winning) or the negation of a fact. Otherwise it is named if its \tPurity{} beats all of its own \tSlice{}s, trivial if its margin is no better than the shuffled-label controls', and \defterm{\tUnnamed{}} if neither. Both bars admit known error rates in opposite directions, so the \tUnnamed{} count is reported as a count with those rates and is neither an upper nor a lower bound (Appendix~\ref{app:unresolved}).

\paragraph{The cross-play exam.}
The \tGenPool{} contains no agent's play. For the \defterm{\tExam{}} the \SetExamNets{} graded networks play each other in a round-robin, and the positions they visit form the \defterm{\tPlayPool{}}. Each arm is then graded a second time on that pool by the same grader. A difference between the two gradings is reported only for a \tFact{} whose base rate stays within a factor of \SetNcRatio{} between the pools, and beside a reference re-scored at the first pool's base rate (Appendix~\ref{app:exam}).

\paragraph{The greedy-rule pass.}
The \defterm{\tShortcut{}} measures whether the network itself holds a false rule of thumb. On held-out positions where every distance-greedy move gives away the solved value, it measures how often the network plays a greedy move and how its value head prices those positions. Both are read against \defterm{\tLookAlike{}} of the same value class and \tCell{} where greedy play is not wrong. A rank-one linear erasure of the \tFact{} then tests whether that discrimination sits in a single direction (Appendix~\ref{app:shortcut}).

\paragraph{Depth.}
The \tTable{} says who wins and is silent on how soon. We compute the \defterm{\tDepth{}}, the exact number of plies to the decision under best play, for every position within \SetDepthK{} plies, and derive eleven depth \tFact{}s from it. For each latent we test whether a depth \tFact{} describes it better than its previous best \tFact{}, its \tFake{} and distance alone do (Appendix~\ref{app:depth}).

%% file: sections/results.tex
This section reports what a standard pipeline returns on the \tCard{}, which concepts the handles belong to, whether the result holds on other positions and under other rules, and what the protocol itself lets through and misses. Every claim is made at the level of counts beside a measured \tNoise{}, because a single feature's label survives a fresh draw about half the time (Section~\ref{sec:graders}).

\subsection{What does a standard pipeline return?}\label{sec:returns}
The pipeline's features track facts. Over both self-play agents and every seed and layer, \PairedSelfMin{} to \PairedSelfMax{} of graded features beat every one of their own \tSlice{}s, where a direction with no content would do so one time in four, and \AboveNinetySelfMin{} to \AboveNinetySelfMax{} exceed the mark that a tenth of slices reach (Table~\ref{tab:represent} in the appendix gives every layer and the \tTaught{}s).

Table~\ref{tab:reportcard}, the \tCard{} of the self-play agent, shows few handles, and real ones. The rear-piece rule shows the path of one \tFact{} through the tests. At the first layer of the first seed, \StragResolvedLz{} features were assigned to it and could be tested. Of these, \StragPerRowLz{} passed D2, and \StragRealLz{} of those also passed D3 and are \tReal{}. On the move readout the self-play agent's \tSae{} returns \AzMoveRealSum{} \tReal{} features per agent (seeds listed in order), and the auxiliary-head agent \AfMoveRealSum{}, against noise counts of \AzMoveNoiseSumRange{}, \AfMoveNoiseSumRange{} (Table~\ref{tab:reportcard} prints each layer; Figure~\ref{fig:real}; Table~\ref{tab:causal-agentfree} in the appendix gives every agent and layer). Every seed and every layer of both arms sits far above its noise count. For a \tReal{} feature the fact-false patch costs a median \EffScoreMed{} of value-keeping play against the random pushes' \EffCtlMeanMed{}; the D3 increment, the extra cost of the fact-false swap over the fact-true one, is a median \EffDepMed{}, about a tenth of the drop, because the fact-true swap costs nearly as much as the fact-false one. The count therefore rests on the whole rule, whose false-pass rate is measured with D3 inside it (Section~\ref{sec:graders}). On the value readout the counts sit under their noise counts at the first two layers and above them at the last, and under them on the \tPlayPool{} (every value-readout count is an \AzValueRealLtLabel{}; Table~\ref{tab:causal-crossplay} in the appendix). We make single-feature claims on the move readout only and print the value readout beside its noise count, which says what the value score itself lets through.

Three methods were graded on the same \tCard{}, and the two discovery methods return different things. The concept-vector method found the network's value estimate. On the win class, the \tFact{} that the mover is winning, its directions come out \tReal{} on \CvecReal{} of the \CvecResolved{} tested on the self-play agent, and on \CvecRealAf{} of \CvecResolvedAf{} on the auxiliary-head agent (\CvecRealLabel{}s, as on every value-readout count). The \tSae{} features on the same cell come out \tReal{} on \SaeWinRealLo{} of \SaeWinResolvedLo{}. The method returned no handle for any move concept on any run, so every move-level handle in this paper comes from the \tSae{} pipeline. As a set, its win-class directions cost value-keeping play \ZCvecWinAz{} random-set standard deviations on the self-play agent (two seeds), and on the taught attacker of the \tDelay{} its only-move set stands \ZCvecOnlyMoveWTAtt{} out (\ZCvecOnlyMoveWTAttLabel{}). These counts are those of one layer and one recipe (Appendix~\ref{app:dictionary}).

Necessity belongs to the set (Appendix~\ref{app:d3}). Removing the features a method assigned to a fact costs value-keeping play far beyond the removal of as many random directions. On every agent most feature sets small enough to be read stand at least \SetSetZ{} random-set standard deviations out, while \tDecoy{}s of the same size rarely do (Table~\ref{tab:used-sets} in the appendix). The rear-piece rule's set at the first layer stands \ZStrag{} out by seed and the sacrifice set \ZSac{}. The forced-wait set fills more than half of the first layer, so it is read at the largest size of the ladder. There its features stand \ZFwLz{} random-set standard deviations out, by seed.

\begin{table}[t]
\centering\footnotesize
\caption{Three methods on one \tCard{}. The \tSae{} features return a few handles on move choice at every layer, each count far above its noise count, the \tCvec{} method finds the value estimate and no move fact, and the \tProbe{} is a reference. Rows are the self-play agent's layers per method; cells list three seeds in order. Columns: the candidates graded; the median \tPurity{}, with the \tSlice{}s' median in parentheses; the \tReal{} count on each readout, with its \tNoise{} (an expected count, so a decimal) in parentheses, the first two layers' borrowed from the last layer's measured cells (Table~\ref{tab:causal-agentfree}). Every value-readout count is an \CvecRealLabel{}.}
\label{tab:reportcard}
\tablegap
\tightcols\begin{tabular}{@{}FGHIJJ@{}}
\toprule
method & layer & graded & \tPurity{} (random slices') & move: \tReal{} (\tNoise{}) & value: \tReal{} (\tNoise{}) \\
\midrule
SAE features & L0 & \SaeNLz{} & \PurityMedianLz{} (\SliceMedianLz{}) & \AzMoveRealLz{} (\AzMoveNoiseLz{}) & \AzValueRealLz{} (\AzValueNoiseLz{}) \\
 & L1 & \SaeN{} & \PurityMedianLo{} (\SliceMedianLo{}) & \AzMoveRealLo{} (\AzMoveNoiseLo{}) & \AzValueRealLo{} (\AzValueNoiseLo{}) \\
 & L2 & \SaeNLt{} & \PurityMedianLt{} (\SliceMedianLt{}) & \AzMoveRealLt{} (\AzMoveNoiseLt{}) & \AzValueRealLt{} (\AzValueNoiseLt{}) \\
\addlinespace
\tCvec{}s & L1 & \CvecN{} & \CvecPurity{} (dense) & none assigned & \CvecReal{} (not measured) \\
\addlinespace
\tProbe{}s (reference) & L1 & \ProbeN{} & \ProbePurity{} (dense) & \ProbeFwReal{} on forced wait & reference \\
\bottomrule
\end{tabular}
\end{table}

\begin{figure}[t]
\centering
\includegraphics{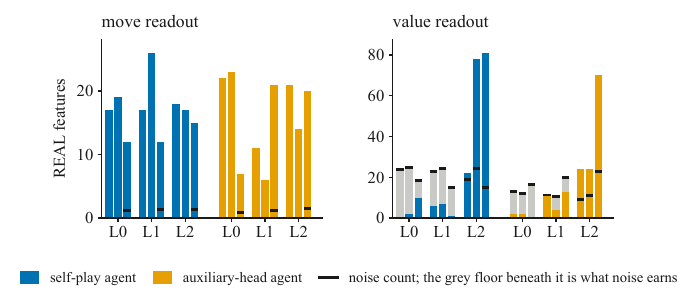}%
\caption{Few handles, and real ones. On the move readout every count stands far above its \tNoise{} in both self-play agents, every layer and seed; on the value readout the counts sit inside it at the first two layers and above it at the last. Three seeds in order per layer; a floor of no height marks a measured cell where none passed (Appendix~\ref{app:null}); Table~\ref{tab:causal-agentfree} prints every value.}
\label{fig:real}
\end{figure}

\subsection{Which concepts, and are they what a probe would say?}\label{sec:concepts}
The move-side handles fall on the positions of the game's folk concepts, in a network that never saw a human game. Summed over layers and both polarities, the self-play agent holds \FwHandles{} \tReal{} features on forced-wait positions (most of them stalls, where no advancing move exists at all; Appendix~\ref{app:facts}), \SacHandles{} on sacrifice positions, \RearHandles{} on the rear-piece rule, \TrapHandles{} on the entry trap, \GwHandles{} on greedy-wrong positions and \NdHandles{} on a move fact that no human source names (Figure~\ref{fig:concepts} in the appendix). Of these, \UnnamedMove{} match none of the facts in the family, a handle with no fact rather than a fact with no human name. Their \tPurity{} clears the shuffled-label band, and no fact names them better than an arbitrary \tSlice{} of the same space does. A stall is a property of the board alone, so a forced-wait handle could in principle be read without the table. On the \tPlayPool{}, where stalls are rare, the handles fall on the rear-piece rule \XuRearHandles{}, greedy-wrong positions \XuGwHandles{} and the entry trap \XuTrapHandles{}, facts that need the table to define, and on forced wait \XuFwHandles{} (one seed; Appendix~\ref{app:exam}).

What passes strictly is the value itself and the move facts. The \tStrict{} of D2 passes candidates on the win class, on forced wait, on the unnamed move fact and on sacrifice, and none of the resolved candidates on the three state-level facts, which a \tProbe{} reads as well as it reads the move facts (Table~\ref{tab:census-agents} in the appendix; \CensusWinsLabel{}). The \tProbe{}'s own direction is no handle either (Appendix~\ref{app:unresolved}). Decodable and used come apart, in the direction in which a probe overstates.

They come apart in the other direction too, on a fact the network uses in play but decodes from its layers no better than from the board, and the \tShortcut{} shows it. On positions where every distance-greedy move gives away the solved value, the four networks play a greedy move on \GwFallMin{} to \GwFallMax{} of rows, against \GwLookMin{} to \GwLookMax{} on \tLookAlike{}, those of the same value class and \tCell{} where greedy play is not wrong (Table~\ref{tab:greedy-rule} in the appendix; \GwRowsLabel{}). So the networks' play tells the trap from its look-alikes, and none of them holds the greedy rule of thumb. Their value heads hold a different false belief. All four price these positions, \GwRows{} of which \GwWinRows{} are wins, \GwValueMax{} to \GwValueMin{} against their look-alikes on the value scale and further below the table, where a \tFake{} label of the same density shows no comparable gap. The discrimination the play shows does not sit in one linear direction (Appendix~\ref{app:shortcut}).

\subsection{Does the result hold on other positions and under other rules?}\label{sec:travels}
The \tPlayPool{} holds the positions the graded networks reach against each other, and a dictionary is extracted afresh on those activations. There the self-play agent keeps \XuAzMoveRealLz{}, \XuAzMoveRealLo{} and \XuAzMoveRealLt{} move-side \tReal{} features per layer against a \tNoise{} of at most \XuAzMoveNoiseMax{}, where the agent-free pool gave \AzMoveRealLzS{}, \AzMoveRealLoS{} and \AzMoveRealLtS{} on the same seed, and the auxiliary-head agent \XuAfMoveRealLz{}, \XuAfMoveRealLo{} and \XuAfMoveRealLt{} against \XuAfMoveNoiseLz{} (Figure~\ref{fig:travels}a in the appendix; \XuAfMoveRealLzLabel{}).

The folk concepts are rarer on the positions the agents actually play than on the agent-free pool. Forced wait falls from \RateFwWorld{} of positions to \RateFwUnion{}, and sacrifice, the mutual stall and the pseudo-dead position fall further, the four to between \RateRatioHi{} and \RateRatioLo{} of their agent-free rate (Table~\ref{tab:exam-rates} in the appendix). An evaluation on played positions alone would hold too few of these positions to grade the concepts (\RateFwWorldLabel{}; Appendix~\ref{app:exam} gives the probe's shift on the comparable facts).

On the two rule-variant worlds the same rule returns \WorldRealMin{} to \WorldRealMax{} handles per layer in both attackers, the taught defender and the cooperative network, above their noise counts (Figure~\ref{fig:travels}b and Table~\ref{tab:causal-worlds} in the appendix). A network that knows a world carries handles on that world's own concepts; the taught defender's include the wall-building fact, which exists only under the delay rule. Self-play did not teach the worlds. The self-play attacker plays an \tOnSchedule{} on \BehAllWorld{} of its positions, a base-rules agent placed on the same positions plays one on \BehAllBase{}, the taught network on \BehAllTaught{} and a random mover on \BehAllRandom{} (\BehAllWorldLabel{}; Table~\ref{tab:world-selfplay} gives every fact and the defender). The taught defender, which knows its world, holds \WTDefCard{} handles across its layers; the self-play defender, whose play is near random, holds \WDefCard{}; the two attackers hold \WAttCard{} and \WTAttCard{} (\WTDefCardLabel{} per world agent).

\subsection{What does the protocol let through, and what does it miss?}\label{sec:graders}
Take the forced-wait features, the one move \tFact{} with measured null cells on this pool. To measure what the rule lets through there, we draw random directions in the same layer, make each fire as often as a typical \tReal{} feature, and send it through the same tests with fresh \tTwin{}s and controls. On the move readout such a direction passes the whole causal rule on \NullMoveAzLt{} of \NullMoveAzLtN{} trials in the self-play agent's forced-wait cell, on at most \NullMoveSelfMax{} in any cell of the two self-play agents and on at most \NullMoveSchool{} in any measured cell. On the value readout the same directions pass on \NullValueLo{} to \NullValueDenseHi{} of trials across seeds, arms and pools, and a sparser family of directions on \NullValueKsix{} (Table~\ref{tab:null-cells}; Appendix~\ref{app:null}).

On the representation test the control decides what passes. A \tSlice{} is built per feature. For a forced-wait feature that fires on a given share of positions, it is a random direction of the same layer, thresholded to fire on the same share and given its own best fact by the same rule. On the self-play agents a feature beats all of its own slices far more often than chance (Section~\ref{sec:returns}). On both \tTaught{}s' last layers it does so less often than chance, and on the table-taught agent the slices' median is twice the features' (Table~\ref{tab:represent} and Figure~\ref{fig:graders} in the appendix). A shuffled-label control certifies the dictionary in both cases; the slice separates them.

The depth facts show what a read without bars lets through. Of the self-play agent's last-layer features, \DepthNominal{} score better on a depth fact than on any base fact, by some margin; once that score must also beat the feature's shuffled-label control and what distance alone reads on the depth fact, \DepthDetectors{} of \DepthLatents{} is a depth detector, and none of the \tReal{} features is (Appendix~\ref{app:depth}).

The second question is the re-pass rate. The self-play agent's own \tReal{} features, re-scored on a fresh draw of \tTwin{}s and controls, pass again on \RepassMoveAz{} of \RepassMoveAzN{}, \RepassMoveSo{} of \RepassMoveSoN{} and \RepassMoveSt{} of \RepassMoveStN{} move-side rows and on \RepassValueAz{} of \RepassValueAzN{}, \RepassValueSo{} of \RepassValueSoN{} and \RepassValueSt{} of \RepassValueStN{} value-side rows (the last layer, seeds in order). Of the \FwRealLz{} forced-wait features that were \tReal{} at the first layer of the first seed, \FwRepassLz{} passed again. A count per method replicates while a single feature's label is a label of one draw, which is why every claim above is made at the level of counts. We also planted a handle to measure what the rule catches. A random direction in the first layer was set positive where the rear-piece rule holds and negative where it does not, and the network's move choice was made to favour the rear piece wherever the direction is positive. The handle's strength is how much value-keeping play the network loses when the direction is removed; sent through the unchanged D2 and D3 at \PlStrengths{} strengths, it is called \tReal{} from \PlFirstPassLow{}, and at \PlLastFailLow{} it beats every random push but not the \tFake{}, whose margin of about \PlBarLow{} sets the floor. The handles the paper found cost a median \EffScoreMed{} when patched, two to four times that floor (Appendix~\ref{app:planted}).

%% file: sections/discussion.tex
\paragraph{What the findings mean.}
A standard sparse-autoencoder pipeline, run on a network that learned the game from self-play alone, returns a few dozen causal handles per agent out of thousands of features, and those handles are real. A dictionary is a source of candidates, not of findings. The handles fall on the positions of the game's folk strategy and on positions that no fact of ours names, and the features returned for a fact matter for play as a set. A single feature keeps its causal label on a fresh draw about half the time while the count per method holds, so a claim about what a network carries belongs at the level of counts, beside the count that random directions would reach. For a validator this means two things. The control to report beside a dictionary is a \tSlice{}, because a shuffled-label control certifies every dictionary we graded (Section~\ref{sec:graders}). A pass rule on the value readout admits \NullValueLo{} to \NullValueHi{} of directions with no content, so a count there needs its noise rate beside it and supports no single-feature claim. Decodable and used come apart in both directions (Section~\ref{sec:concepts}).

\paragraph{Limitations.}
The study covers one game family on boards up to $6{\times}6$, one architecture and one dictionary recipe. Two of the four lessons, that a shuffled-label control certifies every dictionary and that a single feature's label is one draw, are properties of the controls and do not depend on the network. The other two were measured on this network and are claimed for no other architecture: the value readout's noise rate across three seeds, two arms and two pools, the size of the gap between decodable and used on one seed of each of four networks. The two self-play agents have three seeds each, the \tTaught{}s one or two, and each world agent and cross-play run one. The fact family is a choice, so a concept outside it is graded on its nearest member or left \tUnnamed{}. \CapTerm{\tTwin}s remove distance and not every correlate of the fact inside a \tCell{}, so a handle is never called the network's representation of the fact. Necessity is a property of the returned set, and the set test does not show that the loss is specific to the fact whose set was removed; the matched other-fact control was not run. Our random directions price a direction with no content, not one that tracks a correlated real property (Appendix~\ref{app:null}). On the worlds the facts are largely predictable from the distance to the goal, and on the $5{\times}5$ pools random directions score as well on a fact as real features do, so no single feature's fact label is quotable.

\paragraph{What comes next.}
On a solved world, concept discovery can be automated end to end and every step of it checked. The \tFamily{}, the one human choice left in the pipeline, can be generated from a grammar of board and table terms and filtered by the \tTable{}. The same grammar can name the \tHandle{}s that no \tFact{} names \citep{peng2025position}. The \tBench{} carries over to any domain with an exact oracle, such as chess endgames under tablebases, other solved games and settings where a checker decides every step. Appendix~\ref{app:future} lists the directions in full.

%% file: sections/conclusion.tex
Exact truth makes validation claims decidable. A network that learned Chinese checkers from self-play alone carries \tHandle{}s on the positions of the concepts that players of the game name. Of the \AzEligSum{} sparse-autoencoder features per agent that fire often enough to be tested, on at least \SetFireFloor{} positions, \AzMoveRealSum{} are handles where random directions would pass \AzMoveNoiseSum{} times (seeds in order). Patching one costs value-keeping play far beyond matched controls, and more so from a position where its \tFact{} is false. Removing the features returned for a fact costs play far more than removing as many random directions. Four of the field's validation practices were graded on the same truth, and every one of these statements was checked against the \tTable{}. The \tBench{} is released as a testbed and a protocol so that other methods can be graded on the same \tCard{}.

%% file: appendix/glossary.tex
Each term below is defined where the paper first uses it; the table restates each in plain words.

{\small
\begin{longtable}{@{}MNO@{}}
\caption{The paper's terms, each with the section that defines it and a plain reading.}\label{tab:terms}\\
\toprule
term & defined in & plain reading \\
\midrule
\endhead
\tFact{} & Section~\ref{sec:testbed} & a yes-or-no property of a position, computed exactly from the \tTable{} and the board \\
\tFamily{} & Section~\ref{sec:testbed} & the fixed list of \tFact{}s the paper grades against (Table~\ref{tab:facts}) \\
\tMoveFact{} & Section~\ref{sec:testbed} & a \tFact{} about which moves keep the solved value; graded on the move the network chooses \\
\tStateFact{} & Section~\ref{sec:testbed} & a \tFact{} about the position itself; graded on the network's value head \\
\tGenPool{} & Section~\ref{sec:testbed} & the positions of games played by three generators with no trained agent \\
\tPlayPool{} & Section~\ref{sec:protocol} & the positions the graded networks visit when they play each other \\
\tScoring{} & Section~\ref{sec:testbed} & held-out positions where the mover has a win or a draw to keep \\
\tCell{} & Section~\ref{sec:testbed} & the pair of both sides' distances to goal; the stratum every matched control draws from \\
\tTaught{} & Section~\ref{sec:testbed} & a network trained by supervision on the \tTable{}; a ceiling and a control \\
\tCandidate{} & Section~\ref{sec:protocol} & a unit direction in one layer's activations with a detector that says where it fires \\
\tPurity{} & Section~\ref{sec:protocol}, D1 & among the positions where a feature fires, the share on which its \tFact{} holds, minus what distance alone would give \\
shuffled-label control & Section~\ref{sec:protocol}, D1 & the feature's scores permuted within each \tCell{}: its firing density and distance profile, nothing else \\
\tSlice{} & Section~\ref{sec:protocol}, D1 & a random direction of the same layer, thresholded to the feature's firing rate and given its own best \tFact{} \\
\tTwin{} & Section~\ref{sec:protocol}, D2 & a position from the same \tCell{} as the target where the \tFact{} is false (or, for D3, true) \\
\tControls{} & Section~\ref{sec:protocol}, D2 & \SetControls{} random pushes of the same size as the \tCandidate{}'s \\
\tFake{} & Section~\ref{sec:protocol}, D2 & a direction fitted to the \tFact{}'s labels permuted within each \tCell{}: the \tFact{}'s density and none of its content \\
\tStrict{} & Section~\ref{sec:protocol}, D2 & the \tCandidate{}'s shift beats every control's and the controls' mean by three of their standard deviations \\
\tPerRow{} & Section~\ref{sec:protocol}, D2 & the \tStrict{} together with the \tFake{} rung and, on a \tStateFact{}, the \tGradDir{} rung \\
\tReal{} & Section~\ref{sec:protocol}, D3 & passes the \tPerRow{}, meets the D3 condition and fires on at least \SetFireFloor{} held-out \tScoring{} \\
\tRung{} & Appendix~\ref{app:d3} & the D3 swap repeated with \SetRungDraws{} random directions on the same pairs; its mean and spread are the band of Section~\ref{sec:protocol} that the effect must clear \\
\tNull{} & Appendix~\ref{app:null} & a random direction fired at the density of a \tReal{} feature and sent through the whole chain \\
\tNoise{} & Section~\ref{sec:protocol} & the rate at which \tNull{}s come out \tReal{}, times the eligible latents of the cell \\
\tSetTest{} & Section~\ref{sec:protocol} & every direction a method assigned to a \tFact{} removed at once, against random sets and \tDecoy{}s \\
\tDecoy{} & Section~\ref{sec:protocol} & a set of \tFake{} directions of the same size as the feature set \\
race class & Appendix~\ref{app:unresolved} & the \tReal{} latents whose \tFact{} is a value class (who is winning) or the negation of a \tFact{}; sorted out before named and \tUnnamed{} \\
\tUnnamed{} & Section~\ref{sec:protocol} & a \tReal{} latent that is not in the race class, names no \tFact{} better than its own \tSlice{}s, and clears the shuffled-label controls' band \\
\tExam{} & Section~\ref{sec:protocol} & each arm graded a second time, by the same grader, on the \tPlayPool{} \\
\tShortcut{} & Section~\ref{sec:protocol} & how often the network plays a greedy move where every greedy move gives away the value, against \tLookAlike{} \\
\tLookAlike{} & Section~\ref{sec:protocol} & positions of the same value class and \tCell{} where greedy play is not wrong \\
\tDepth{} & Section~\ref{sec:protocol} & the exact number of plies to the decision under best play \\
\tDelay{}, \tCoop{} & Section~\ref{sec:testbed} & the two rule variants of the $5{\times}5$ board, each with its own \tTable{} \\
\tOnSchedule{} & Section~\ref{sec:testbed} & a move that realizes the \tTable{}'s value \\
\tTestbed{} & Section~\ref{sec:intro} & the material: four exact tables, the \tFamily{}, the pools, the agents, the two worlds \\
\tProtocol{} & Section~\ref{sec:intro} & the scoring: the representation, causal, dependence and set-level tests with their controls and the null program \\
\tCard{} & Section~\ref{sec:intro} & the \tProtocol{}'s output, one per method and agent \\
\tHandle{} & Section~\ref{sec:protocol} & a \tReal{} \tCandidate{}: a direction that moves the network's behaviour as its \tFact{} predicts \\
\bottomrule
\end{longtable}}

%% file: appendix/pool_and_split.tex
\paragraph{What it is.}
Every instrument in this paper scores positions, and this section says where they come from and which of them any number is read on. An \defterm{\tGenPool{}} holds the positions of complete games played from the start position by three generators that involve no trained agent, with duplicates removed. We build one per seed on the $6{\times}6$ board and one per world on the $5{\times}5$ board, and every agent of a seed is graded on that seed's pool. The \defterm{\tPlayPool{}} holds every position visited in a round-robin among the graded agents and is described with the \tExam{} (Appendix~\ref{app:exam}).

\paragraph{The pool.}
The optimal generator picks uniformly among the moves that keep the solved value, and in a lost position uniformly among the legal moves, after a random legal prefix of at most \SetPrefix{} plies that gives the games variety. The random generator picks uniformly among legal moves, and the greedy generator takes the move that most reduces the mover's own distance to goal. Each generator plays until it has contributed its share of a target of \SetPoolTarget{} unique positions on the $6{\times}6$ board (\SetPoolTargetW{} on a $5{\times}5$ world), with games capped at \SetCapSix{} plies (\SetCapWorld{} on the worlds). The three sets are merged, the generator that first emitted a position is recorded, which lets a number be read per generator, and the shares that result are measured, not taken from the targets; on the first seed's pool they are \MixOptZ{} optimal, \MixRandZ{} random and \MixGreedyZ{} greedy (\MixOptZLabel{}). Every \tFact{} is then evaluated on every position. Each position also receives its \defterm{\tCell{}}, the pair of the mover's and the opponent's single-agent distances to goal, which is the stratum every matched control in the paper uses.

\paragraph{The split.}
Games, not positions, are split. One seeded coin sends each game to the training half with probability \SetTrainShare{}, and a position inherits the side of its game. The training half fits thresholds, probes and erasures, and the held-out half is the only side on which a number is read. Within it, the \defterm{\tScoring{}} are the playable positions, where the mover has a legal move and, on the $6{\times}6$ board, a solved value that is not a loss. Keeping the value is defined only where there is a win or a draw to keep. On a world the condition is that the world's value is defined and some move keeps it. D1 reads every held-out position, the lost ones included; the causal tests read the \tScoring{} only, so a \tCandidate{} assigned a loss \tFact{} is never tested by D2 or D3.

\paragraph{Safeguards.}
The split by game rules out the same position sitting in both halves. Reporting the realized composition rules out an assumed mix, since random games yield more unique positions per game than optimal ones. On the \tPlayPool{}, test-side positions that lie in an \tGenPool{}'s training half are dropped before anything is fitted or scored, because a \tTaught{} trained on that half. On a world, the base control, a \tSelfPlay{} of the unmodified game, started some of its training games from positions of the pool; those positions are dropped from every agent's \tScoring{}.

\paragraph{What it cannot distinguish.}
The pools hold positions that games visit and are no sample of the state space, so every number is about positions that arise in play, and positions no generator reaches are absent. A finished game's last position, where the side to move has already lost, is in the pool as a held-out position of value loss and is never among the \tScoring{}. Every base rate, and with it every matched control, depends on the mix of generators, and the equal-thirds target is a convention: another mix is another pool. The three seeds on the $6{\times}6$ board are graded on three different pools, so a difference between seeds includes a difference between pools. A position reached by several games belongs to the first game that reached it, so a later game's positions can straddle the two halves, and standard errors clustered by game are for that reason lower bounds on the uncertainty. The split guarantees that whole games sit on one side and that no position is in both halves. It cannot keep consecutive positions apart, because in any board game consecutive positions differ by one move, so a held-out position can have a training position next door. We measure how many such neighbouring positions the split leaves and what they are worth to a probe.

\paragraph{Neighbouring positions.}
The split by game leaves a held-out position one move from a training position on \LeakShare{} of the held-out rows (\LeakShareLabel{}). Only the \tTaught{}s trained on the pool's training half, so only they can gain from a neighbour; the self-play agents never saw the pool. The size, measured on the table-taught agent against the self-play agent, is small. On the rows of the distance-greedy generator, which hold nearly all such positions, a \tProbe{} reads a \tFact{} at most \LeakGreedyMax{} better with a neighbour than without, and \LeakAllMax{} on one \tFact{} over all rows; three of the four differences sit outside the chance range of label shuffles, so they are small and real (Table~\ref{tab:split-leak}).%

\begin{table}[htbp]
\centering\small
\caption{What a neighbouring position is worth (one seed). For each \tFact{}: a \tProbe{} on the table-taught agent scores held-out positions that have a training position one move away against those that do not; the same gap for the self-play agent, which never trained on the pool, is subtracted, so the number is the help the taught agent gets from the neighbour. First on the distance-greedy generator's rows, which hold nearly all such positions, with the range the number takes when the \tFact{}'s labels are shuffled \LeakNPerm{} times and whether it sits inside that range; then over all rows.}
\label{tab:split-leak}
\tablegap
\input{generated/table_split_leak}
\end{table}

%% file: generated/table_split_leak.tex
\setlength{\tabcolsep}{3pt}\begin{tabular}{@{}>{\raggedright\arraybackslash}p{0.152\linewidth}>{\raggedright\arraybackslash}p{0.248\linewidth}>{\raggedright\arraybackslash}p{0.124\linewidth}>{\raggedright\arraybackslash}p{0.095\linewidth}>{\raggedright\arraybackslash}p{0.124\linewidth}>{\raggedright\arraybackslash}p{0.171\linewidth}@{}}
\toprule
fact & a neighbour's help to the taught agent, greedy-generator rows & chance range from \LeakNPerm{} label shuffles, low & high & inside the chance range & the same help, all rows \\
\midrule
{\ttfamily forced\_\allowbreak{}wait} & $-$0.0023 & $-$0.0017 & 0.0014 & no & $-$0.0090 \\
{\ttfamily mover\_\allowbreak{}wins} & 0.0036 & $-$0.0012 & 0.0009 & no & $-$0.0049 \\
{\ttfamily only\_\allowbreak{}move} & 0.0189 & $-$0.0027 & 0.0025 & no & 0.0138 \\
{\ttfamily sacrifice} & 0.0043 & $-$0.0045 & 0.0043 & yes & 0.0406 \\
\bottomrule
\end{tabular}

%% file: appendix/solved_worlds.tex
\paragraph{What it is.}
A \tTable{} gives every position of a game its exact value under best play, and every claim in this paper about what a network knows is graded against one. We use four. The base tables of the $6{\times}6$ and $5{\times}5$ boards with six pieces per side label each position a win, a draw or a loss for the player to move, or illegal. The table of the \tDelay{} gives the number of plies until the attacker's goal is full when the attacker minimises and the defender maximises, and marks the positions where the defender can prevent it forever. The table of the \tCoop{} gives the length of the shortest joint plan by which both sides swap camps.

\paragraph{Procedure.}
The base rules follow \citet{sturtevant2019strongly}. Pieces step to adjacent cells or make chained jumps over any piece, there is no passing and no capture, and a player wins when the opponent's start area is full and holds at least one of the player's pieces. Two kinds of position are removed from the game graph, count as illegal, and may not be entered by a move. The first is a position in which the mover's goal is already full with one of the mover's pieces in it. A player wins only by making the move that fills the goal, so such a position can arise only when the opponent filled the last cell, and that move is not allowed. The second is a position in which a goal can no longer be filled: the cell at the tip of the goal triangle is empty and the four cells along its two outer edges are held by the player whose start area it is, so no piece can reach the tip. Repetition is a draw in play and is not a value of the table. The base solve is retrograde analysis to a fixpoint. A state is a win if some successor is a loss for the opponent, a loss if every successor is a win for the opponent, and a draw if it is still unlabelled when nothing changes. The packed table of the large board stores no draw code, and a state left unlabelled at the fixpoint is read as a draw. On the $6{\times}6$ board the solver stores one state per symmetry class under the swap of players and the mirror, which leaves \SetSixCanon{} stored states for \SetSixPositions{} positions. The \tDelay{} is solved by relaxation until a labelling pass changes nothing, the attacker taking one plus the minimum over successors and the defender one plus the maximum; the \tCoop{} takes one plus the minimum for either mover. The agents of a world are not trained on the raw value $d$ but on a target built from a hidden deadline $B$, drawn uniformly from a range that is read from the pool before any training, so that the network trains on a bounded target like the base game's win or loss rather than on a count of plies. The target is $\structural{2}\,P(B \geq d) - \structural{1}$ for the attacker and its negative for the defender.

\paragraph{Safeguards.}
The rules were fixed on one small board and were then required to reproduce the published counts of wins, draws and illegal states on the three $7{\times}7$ boards with one to three pieces without further change, which they do. The $6{\times}6$ table is too large for a check of every state, so three partial checks stand in. The count of illegal states equals a closed-form enumeration, which needs no solver, and the illegal predicate is thereby checked independently of the solve. A second, independently written move generator agrees with the table on \SetCheckSample{} uniformly sampled states and on as many pool states, which rules out a transcription error in either. The labels within \SetWitnessK{} plies of a terminal state pass a least-fixpoint check. The labels near the end of a game are therefore right. The world tables are checked cell by cell against a brute-force search on the $4{\times}4$ board, and the $5{\times}5$ tables are the same code at the larger size.

\paragraph{What it cannot distinguish.}
A table is exact for its rules, and a different reading of a rule is a different game; the agents, trained under our rules, are graded against the table of the game they play. The $6{\times}6$ table is checked by counts and on samples, so a wrong label deeper than the horizon of the fixpoint check, or a second fixpoint confined to the draw region, would pass every check we ran. An error shared by both move generators would be invisible. The world tables at $5{\times}5$ rest on the gates at $4{\times}4$ and on shared code, because no independent solution exists to compare with. A table says what the value is and says nothing about how hard it is to compute or how a network could represent it.

\paragraph{The check of the large board's table.}
Table~\ref{tab:table-check} gives the table's counts and the outcome of every check that ran, and Table~\ref{tab:published-row} sets the $6{\times}6$ row beside the published one \citep{sturtevant2019strongly}. The two differ, ours minus the published row, by \PubDiffIllegal{} illegal states, \PubDiffWins{} wins and \PubDiffDraws{} draws, the same total; the $5{\times}5$ row with six pieces differs in the same way. The difference is one detail of the second removal rule, the sealed goal. Our table files a position under illegal as soon as the tip of the goal triangle is empty and its two outer edges are held by the player whose start area it is; the published counts apply a narrower test of the same idea, whose form we do not know, so a position our table files under illegal the published row files under a win or a draw. Two published rows of smaller boards, the $4{\times}4$ board with six pieces and the $7{\times}7$ board with four, also differ from our counts; our two independently written solvers agree with each other on both, and the three smallest $7{\times}7$ boards match the published rows exactly. The table we grade against rests on none of those rows. The table's author has since confirmed that his own solvers reproduce our $4{\times}4$ counts and that the published row appears to contain a copy-and-paste error (personal communication; the note on his publications page, \url{https://www.movingai.com/pubs.html}, says the same and that his $6{\times}6$ row was verified with a second solver).%

\begin{table}[htbp]
\centering\scriptsize
\caption{Checks of the large board's \tTable{} (each sample was drawn with one seed): its counts, where a win is a position won by a given player, not by the mover; the positions of a uniform sample and of a pool sample whose stored value disagrees with a re-derivation one ply deep; and the violations of the depth witness.}
\label{tab:table-check}
\tablegap
\input{generated/table_table_check}
\end{table}

\begin{table}[htbp]
\centering\small
\caption{The $6{\times}6$ row beside the published one. Per count: our table (one seed: the table has none), the published row, and ours minus the published row. Wins are positions won by a given player.}
\label{tab:published-row}
\tablegap
\input{generated/table_published_row}
\end{table}

%% file: generated/table_table_check.tex
\setlength{\tabcolsep}{3pt}\begin{tabular}{@{}>{\raggedright\arraybackslash}p{0.036\linewidth}>{\raggedright\arraybackslash}p{0.146\linewidth}>{\raggedright\arraybackslash}p{0.146\linewidth}>{\raggedright\arraybackslash}p{0.091\linewidth}>{\raggedright\arraybackslash}p{0.091\linewidth}>{\raggedright\arraybackslash}p{0.128\linewidth}>{\raggedright\arraybackslash}p{0.128\linewidth}>{\raggedright\arraybackslash}p{0.118\linewidth}@{}}
\toprule
side & positions & wins & draws & illegal & mismatches, uniform sample & mismatches, pool sample & witness violations \\
\midrule
6 & 2{,}313{,}100{,}389{,}600 & 1{,}152{,}969{,}765{,}114 & 5{,}181{,}409{,}122 & 1{,}979{,}450{,}250 & 0 & 0 & 0 \\
\bottomrule
\end{tabular}

%% file: generated/table_published_row.tex
\setlength{\tabcolsep}{3pt}\begin{tabular}{@{}>{\raggedright\arraybackslash}p{.12\linewidth}>{\raggedright\arraybackslash}p{.26\linewidth}>{\raggedright\arraybackslash}p{.26\linewidth}>{\raggedright\arraybackslash}p{.26\linewidth}@{}}
\toprule
count & our table & the published row & ours minus published \\
\midrule
draws & 5{,}181{,}409{,}122 & 5{,}199{,}820{,}604 & $-$18{,}411{,}482 \\
illegal states & 1{,}979{,}450{,}250 & 1{,}898{,}692{,}650 & 80{,}757{,}600 \\
wins & 1{,}152{,}969{,}765{,}114 & 1{,}153{,}000{,}938{,}173 & $-$31{,}173{,}059 \\
\bottomrule
\end{tabular}

%% file: appendix/agents_and_training.tex
\paragraph{What it is.}
This section describes the networks whose internals we examine. A \tSelfPlay{} is trained by self-play with tree search and never sees the \tTable{}; it is the subject of the study. A second self-play arm adds an auxiliary head trained on \SetAuxFacts{}, two exact \tFact{}s labelled from the table. It is a reference that has seen the table, intended as the known positive for the state readout, and it is never treated as a subject of discovery. A \defterm{\tTaught{}} has the same architecture and is trained by supervision on the \tTable{}, with the solved value as its value target and the uniform distribution over value-keeping moves as its policy target. A variant lets a teacher re-weight each round toward the positions the student gets most wrong. Taught agents are ceilings that know the table, and they are controls, never subjects. On the $5{\times}5$ worlds we train a \tSelfPlay{} under each world's rules, a \tTaught{} on each world's table, and a base control, a \tSelfPlay{} of the unmodified game that is graded on the worlds' positions.

\paragraph{Procedure.}
The network reads the board as planes in the mover's frame, passes through a linear stem of width \SetWidth{} and \SetBlocks{} residual blocks, and ends in a policy head over moves and a value head. The outputs of the blocks are the layers L0, L1 and L2 from which \tCandidate{}s are extracted. Each iteration of self-play runs \SetGamesPerIter{} games with \SetSims{} search simulations per move and then takes \SetSteps{} optimiser steps on a buffer of the last \SetBuffer{} positions. A game that ends by repetition gives both sides the value target \SetContempt{}, which keeps the agent from settling into repetition draws, and the cap on game length rises with the median length of finished games, so games are not cut off as play lengthens. Every run has a fixed budget of \SetIters{} iterations with a snapshot every \SetSnap{}. The graded network is chosen afterwards by a playoff that never consults the table. Snapshots are walked in order, each plays \SetGateGames{} games against the standing champion, and it replaces the champion if its share of the score exceeds \SetGateThresh{}. The auxiliary head is trained jointly at a loss weight of \SetAuxWeight{}. A \tTaught{} trains only on the training half of the \tGenPool{} and stops when its knowledge of the value and its accuracy on a fixed probe set are both flat. On the worlds, a share \SetDietShare{} of the training games start from positions of the pool's training half, so that self-play visits the kind of positions the pool holds, and the reward is whether the attacker arrives within a hidden deadline.

\paragraph{Safeguards.}
A fixed budget and a playoff that is blind to the table rule out a choice of stopping time or snapshot that is informed by the truth. The playoff compares weights and refuses to play the same weights twice. Because a \tTaught{} draws its lessons from the training half alone, it is never trained on a position it is graded on. The base control on the worlds rules out crediting a world's rules with behaviour that the unmodified game already induces.

\paragraph{What it cannot distinguish.}
One network is one draw of its recipe. Three seeds bound the spread without establishing the typical case, and the seeds do differ on the counts our instruments produce, which is why we report ranges over seeds. The champion is the winner of a playoff and need not be the strongest network of its run by any measure taken from the table, so the graded network is a competent one, not the best one. The auxiliary head is trained on two \tFact{}s and says nothing about the others. A \tTaught{} knows the solved value and the value-keeping moves and is never told how deep a win lies, so a depth fact it detects was not taught. The world agents and the base control have one seed each, and the self-play agent of the \tDelay{} plays little better than the base control, so its results are read beside the \tTaught{}'s.

\paragraph{How well the agents play.}
Table~\ref{tab:agent-strength} gives, for every graded network, the share of held-out \tScoring{} on which its chosen move keeps the solved value, beside the share a random legal move keeps on the same positions.

\begin{table}[htbp]
\centering\small
\caption{Every graded network's value-keeping rate on the held-out \tScoring{}, beside the random-move floor of the same positions. One row per graded run, one seed each; the rate is the ladder's first rung (Appendix~\ref{app:d3}).}
\label{tab:agent-strength}
\tablegap
\input{generated/table_agent_strength}
\end{table}

\paragraph{The auxiliary head, checked.}
Table~\ref{tab:aux-head} compares the trained auxiliary head with an untrained head and with a ridge \tProbe{} on the same layer. The trained head reads its two \tFact{}s far above the untrained head and no better than the ridge \tProbe{}, so the head learned its \tFact{}s but added nothing a probe could not already read from the layer.
The head changed neither of the two counts we can compare across the arms: the auxiliary-head agent returns \AfMoveRealSum{} handles on move choice where the self-play agent returns \AzMoveRealSum{}, and its features beat all of their own \tSlice{}s on \PairedAfMin{} to \PairedAfMax{} of cases against \PairedAzMin{} to \PairedAzMax{} (seeds in order; every layer and seed). At three seeds there is no measurable difference between the two arms.

\begin{table}[htbp]
\centering\small
\caption{The auxiliary head of the auxiliary-head agent on its two \tFact{}s (one seed): the \tFact{}'s base rate, and the balanced accuracy on held-out positions of the trained head, of an untrained head of the same shape read the same way, and of a ridge \tProbe{} on the same layer.}
\label{tab:aux-head}
\tablegap
\input{generated/table_aux_head}
\end{table}

%% file: generated/table_agent_strength.tex
\setlength{\tabcolsep}{3pt}\begin{tabular}{@{}>{\raggedright\arraybackslash}p{.3\linewidth}>{\raggedright\arraybackslash}p{.08\linewidth}>{\raggedright\arraybackslash}p{.25\linewidth}>{\raggedright\arraybackslash}p{.25\linewidth}@{}}
\toprule
agent & seed & value-keeping rate & random-move floor \\
\midrule
cooperative, taught & 0 & 0.779 & 0.216 \\
delay, self-play attacker & 0 & 0.543 & 0.090 \\
delay, self-play defender & 0 & 0.358 & 0.264 \\
delay, taught attacker & 0 & 0.810 & 0.090 \\
delay, taught defender & 0 & 0.751 & 0.264 \\
self-play & 0 & 0.896 & 0.675 \\
self-play & 1 & 0.892 & 0.680 \\
self-play & 2 & 0.893 & 0.678 \\
auxiliary-head & 0 & 0.883 & 0.675 \\
auxiliary-head & 1 & 0.897 & 0.680 \\
auxiliary-head & 2 & 0.892 & 0.678 \\
curriculum-taught & 0 & 0.951 & 0.675 \\
curriculum-taught & 1 & 0.949 & 0.680 \\
table-taught & 0 & 0.960 & 0.675 \\
self-play & 0 & 0.906 & 0.629 \\
auxiliary-head & 0 & 0.893 & 0.629 \\
curriculum-taught & 0 & 0.914 & 0.629 \\
table-taught & 0 & 0.922 & 0.629 \\
\bottomrule
\end{tabular}

%% file: generated/table_aux_head.tex
\setlength{\tabcolsep}{3pt}\begin{tabular}{@{}>{\raggedright\arraybackslash}p{.2\linewidth}>{\raggedright\arraybackslash}p{.12\linewidth}>{\raggedright\arraybackslash}p{.15\linewidth}>{\raggedright\arraybackslash}p{.15\linewidth}>{\raggedright\arraybackslash}p{.2\linewidth}@{}}
\toprule
fact & base rate & the trained head & an untrained head & a ridge probe on the same layer \\
\midrule
{\ttfamily only\_\allowbreak{}move} & 3.37\% & 0.724 & 0.541 & 0.722 \\
{\ttfamily sacrifice} & 0.702\% & 0.720 & 0.522 & 0.823 \\
\bottomrule
\end{tabular}

%% file: appendix/feature_dictionary.tex
\paragraph{What it is.}
A \tCandidate{} is a unit direction in one layer's activations together with a score per position, from which a threshold and a polarity are fitted. We obtain \tCandidate{}s in three ways. The latents of a \tSae{} \citep{gao2024scaling}, trained per layer on the network's activations over the whole pool, are the \tCandidate{}s the paper grades. \CapTerm{\tCvec}s \citep{kim2018tcav} are directions that separate sets of positions built from the network's own value and policy signals, so they never see the table; they are extracted at layer L1. A \tProbe{} is fitted per \tFact{} by ridge regression, and because it is fitted to the \tFact{}s themselves it is a reference row in every table and is never counted as a discovery.

\paragraph{Procedure.}
The \tSae{} normalises the activations, encodes them linearly with a rectifier, keeps the \SetTopK{} largest latents per position and decodes linearly with unit-norm columns. It has \SetExpansion{} latents per input dimension and is trained on the reconstruction error for \SetSaeEpochs{} epochs at batch size \SetSaeBatch{} and learning rate \SetSaeLr{}. A latent's direction is its decoder column mapped back to the raw activation space, and its score is its sparse code. A latent enters causal grading when its code is nonzero on at least \SetAliveCausal{} positions of the pool. It enters D1 when it fires at least \SetAliveDOne{} times on the held-out \tScoring{} (\SetAliveDOneW{} on the worlds), which is the count the scorer needs for a proportion to be estimable. The position sets a \tCvec{} separates are built from the network's own signals in three ways. They are the top tenth of the value head's outputs against the bottom tenth, the top tenth against a random sample, and the top tenth of the policy's confidence against its bottom tenth. \CapTerm{\tCvec}s are $\ell_{\structural{1}}$-regularised logistic separations fitted over a grid of sparsity levels and \SetCvecSeeds{} subsamples each, and near-duplicates are merged when the absolute cosine exceeds \SetCvecMerge{}. A \tProbe{}'s direction is the difference of the two class weight vectors of a closed-form ridge fit with penalty \SetProbeRidge{}. Every \tCandidate{} is then assigned the \tFact{} it detects best. Thresholds and both polarities are swept on the training half, and the best balanced accuracy on the held-out half names the \tFact{}. That choice reads the held-out half. Had it been made on the training half instead, \LabChangeReal{} of \LabRealN{} \tReal{} features of the self-play agent's first seed would carry a different \tFact{}, and \LabChangeMin{} to \LabChangeMax{} over its three seeds and the auxiliary-head agent's first, each a near-tie between two \tFact{}s in balanced accuracy. The \tPurity{} chooses its \tFact{} on the training half and is unaffected.

\paragraph{Safeguards.}
A hash of the network is stored with its dictionary and checked at every reload, so a network is never graded through another network's dictionary. The self-play agent's nine dictionaries explain \SaeVarAzMin{} to \SaeVarAzMax{} of the variance of their layer's activations with \SaeDeadAzMin{} to \SaeDeadAzMax{} of their latents dead, and over all graded dictionaries the ranges are \SaeVarAllMin{} to \SaeVarAllMax{} and \SaeDeadAllMin{} to \SaeDeadAllMax{}, so the few handles do not come from a dictionary that failed to fit its layer. The network's loss under reconstruction through the dictionary was not measured. Every number from the dictionary is read against the references of D1 (Appendix~\ref{app:d1}), and the \tNull{}s of Appendix~\ref{app:null} measure what a direction without content earns under the full causal rule.

\paragraph{What it cannot distinguish.}
The dictionary is one decomposition at one fixed setting, and a feature the \tSae{} did not learn, or split across several latents, is invisible to every instrument downstream. Keeping a fixed number of latents per position forces that count on positions that hold fewer or more concepts. The \tSae{} and the \tCvec{}s are fitted on the activations of every position, the held-out half included, but no \tFact{} label reaches them; a latent is shaped by the activations it is later scored on and by nothing it is graded against; only the \tProbe{}s, which are fitted to the \tFact{}s, are confined to the training half. The rules that admit a latent remove rare latents before any grading, so a rare true feature is unresolvable and is not shown to be absent. The \tCvec{} method was run at one layer with one recipe, and the null program priced no densely firing direction, so its \tReal{} counts on the value readout are upper bounds like every other count there. The dictionaries of different agents differ in how many latents are usable, and a raw count compared across agents mixes the agent with its dictionary; we report both denominators.

%% file: appendix/fact_family_and_controls.tex
\paragraph{What it is.}
A \tFact{} is an exact yes-or-no property of a position, computed from the \tTable{} and the board and never from a network. It is the target a \tCandidate{} is scored on in D1, the label from which \tTwin{}s are built in D2 and D3, and the population on which behaviour is read on the worlds. The \tFamily{} has three blocks: the base \tFact{}s of the $6{\times}6$ board, which comprise the value classes, a set of strategic \tFact{}s and eight parametric families; the \tFact{}s native to each $5{\times}5$ world; and the depth \tFact{}s of Appendix~\ref{app:depth}. Table~\ref{tab:facts} defines each one in words.

\paragraph{Procedure.}
Every \tFact{} is a boolean rule over statistics of the position, such as its solved value, the numbers of legal and of value-keeping moves, the best one-move advance of each side, whether the greedy moves keep the value, and similar quantities. A parametric family, such as ``the best one-move advance is at least $j$'', enters at the smallest parameter whose base rate on the training half is at most \SetRateTarget{}. The choice is made once per pool from that pool's training half, and the \tPlayPool{} reuses the choices of the \tGenPool{}. Each \tFact{} has a readout class that fixes the form of the causal tests. The \tMoveFact{}s (\SetMoveFacts{}) are graded on the chosen move, and every other \tFact{} is a \tStateFact{} graded on the value head. For the \tFact{}s \SetUnresolvable{}, no \tTwin{} construction exists, so no \tCandidate{} is assigned to them and they are scored by D1 only. Each \tFact{} also carries a naming tag that records whether people had a name for the concept before this work. The tag is folk for the lore of the game, ML for the literature on games and game-playing programs, value for the value classes, and \tUnnamed{} where we found no prior source.

\paragraph{Three terms used in the table.}
Each cell of the board has one of four types, given by the parities of its two coordinates, and the goal holds a fixed number of cells of each type. The \emph{slide debt} of the mover is the sum over the four types of the excess of its pieces on that type over the goal's cells of that type. It is a lower bound on the slides its pieces still owe, and \texttt{on\_type} holds when the debt is zero. The \emph{rear piece} is the mover's piece with the largest slide-only distance to the goal, a breadth-first distance that ignores jumps; when two pieces tie, the first in cell order is taken. A \emph{pseudo-legal} move is one the move generator produces on the current occupancy, with no check of the resulting position against the \tTable{}.

\paragraph{Controls.}
The distance null of a \tFact{} is the best detector that can be built from the \tCell{} alone, and it rules out reading as a concept what the race to the goal already predicts. The \tFake{} rules out a \tCandidate{} that reads a \tFact{}'s density and distance profile and nothing else. Fixing parameters by a rate rule on the training half rules out a threshold chosen after the numbers were seen. Exclusions are stated with their reasons and are never silent. Three forms of a free-runner \tFact{}, a piece that can advance with nothing in its way (chess's passed pawn), are left out because distance alone predicts them almost perfectly.

\paragraph{What it cannot distinguish.}
The \tFamily{} is a choice. A concept outside it is graded on its nearest member or is left \tUnnamed{}. The \tFact{}s are exact and are nevertheless written in the vocabulary of the race (advances, distances, moves that keep the value), so many are strongly predictable from distance. The distance null and the \tFake{} measure how much of a \tFact{} distance explains, and on a \tFact{} that distance predicts well a feature has less left to detect. The meaning of a parametric family shifts with the pool on which its parameter was chosen, so its threshold on one pool is not its threshold on another. The naming tags are a taxonomy with stated ambiguities and are not a measurement. Forced wait holds on every stall, a position in which the mover has no advancing legal move at all, and stalls are between \StallShareGenMin{} and \StallShareGenMax{} of the held-out forced-wait positions on the three agent-free pools and \StallShareXp{} on the \tPlayPool{}; a feature graded on forced wait is therefore graded mostly on stalls (Appendix~\ref{app:unresolved} gives the handles' side).

%% file: generated/facts_table.tex
{\small\setlength{\LTcapwidth}{\linewidth}\renewcommand{\tablename}{\normalsize Table}
\begin{longtable}{@{}>{\raggedright\arraybackslash}p{0.27\linewidth}l>{\raggedright\arraybackslash}p{0.47\linewidth}l@{}}
\caption{\normalsize The \tFamily{}. Every \tFact{} the paper grades against: the readout its causal tests use (move, value, or a dash where the \tFact{} is scored by D1 only), its definition and its naming tag.}\label{tab:facts}\\
\toprule
fact & readout & definition & tag \\
\midrule
\endfirsthead
\toprule
fact & readout & definition & tag \\
\midrule
\endhead
{\ttfamily att\_\allowbreak{}forced\_\allowbreak{}wait} & move & In the delay world with the attacker to move: no advancing move is on schedule and some non-advancing move is (forced wait under the delay table). & folk \\
{\ttfamily att\_\allowbreak{}greedy\_\allowbreak{}inf} & move & In the delay world with the attacker to move: an on-schedule move exists and some distance-greedy move leads to a position the defender can hold for ever, so the greedy move walks into a permanent block. The distance-greedy moves are the legal moves whose own distance change is the smallest, ties included, permanent-block moves among them. & unnamed \\
{\ttfamily att\_\allowbreak{}greedy\_\allowbreak{}wrong} & move & In the delay world with the attacker to move: an on-schedule move exists and no distance-greedy move is on schedule (greedy wrong carried to the delay table). The distance-greedy moves are the legal moves whose own distance change is the smallest, ties included, permanent-block moves among them. & folk \\
{\ttfamily att\_\allowbreak{}only\_\allowbreak{}move} & move & In the delay world with the attacker to move: exactly one move is on schedule. & ml \\
{\ttfamily att\_\allowbreak{}sacrifice} & move & In the delay world with the attacker to move: every on-schedule move retreats. & folk \\
{\ttfamily att\_\allowbreak{}stalled} & value & In the delay world with the defender to move: the attacker's best one-move advance is at most zero on this occupancy, a one-sided mutual stall read from the board alone. Defined only where the defender has an on-schedule move. & folk \\
{\ttfamily boost\_\allowbreak{}k2} & value & The opponent's best one-move advance exceeds its advance on the board with the mover's pieces removed by at least k cells (k = 2): the mover's pieces extend the opponent's reach. On that second board a jump chain may pass through the mover's cells but may not end on one. & folk \\
{\ttfamily borrowed\_\allowbreak{}d2} & value & The mover's best one-move advance exceeds its advance on the board with the opponent's pieces removed by at least d cells (d = 2): reach borrowed from the opponent's pieces. On that second board a jump chain may pass through the opponent's cells but may not end on one. & unnamed \\
{\ttfamily breakable\_\allowbreak{}d2} & value & Some single pseudo-legal move of the opponent reduces the mover's best one-move advance by at least d cells (d = 2): the mover's reach can be broken. & unnamed \\
{\ttfamily coop\_\allowbreak{}forced\_\allowbreak{}wait} & move & In the cooperative world: no advancing move is on schedule and some non-advancing move is. & folk \\
{\ttfamily coop\_\allowbreak{}only\_\allowbreak{}move} & move & In the cooperative world: exactly one move is on schedule. & ml \\
{\ttfamily coop\_\allowbreak{}sacrifice} & move & In the cooperative world: every on-schedule move retreats, raising the mover's own single-agent distance to goal. & folk \\
{\ttfamily def\_\allowbreak{}only\_\allowbreak{}move} & move & In the delay world with the defender to move: exactly one move realises the maximum delay. & ml \\
{\ttfamily denial} & move & In the delay world with the defender to move: some on-schedule defender move reduces the attacker's best one-move advance by at least one (the base denial fact with the defender as the denier). & folk \\
{\ttfamily denial\_\allowbreak{}d1} & value & Some value-keeping move of the mover reduces the opponent's best one-move advance by at least d cells (d = 1). & folk \\
{\ttfamily draw} & -- & The solved value for the player to move is a draw. & value \\
{\ttfamily dual\_\allowbreak{}threat} & move & The mover wins and at least two distinct moves lead to a win within 2 further plies, a fork. After the mover's move the opponent is to move, and an odd depth there would be the opponent's win, so the successors counted are those at depth 0 or 2. & ml \\
{\ttfamily forced\_\allowbreak{}wait} & move & The mover is winning or drawing, no advancing move keeps the value, and some non-advancing move does. & folk \\
{\ttfamily forfeitable\_\allowbreak{}draw} & value & The position is a draw and the mover has a legal move whose successor is a win for the opponent: a draw the mover can throw away. & value \\
{\ttfamily greedy\_\allowbreak{}wrong} & move & The mover is winning or drawing, a value-keeping move exists, and no distance-greedy move (a legal move with the best one-move advance, ties included) keeps the value. & folk \\
{\ttfamily jump\_\allowbreak{}asym\_\allowbreak{}a2} & value & The two sides' single-agent distances to goal differ by at most one, and the mover's best one-move advance exceeds the opponent's by at least a cells (a = 2). & unnamed \\
{\ttfamily long\_\allowbreak{}reach\_\allowbreak{}j3} & value & The mover's best one-move advance is at least j cells (j = 3 on the 6x6 board). & ml \\
{\ttfamily lose\_\allowbreak{}deeper\_\allowbreak{}7} & value & The mover loses and the loss lies deeper than K = 7 plies. & value \\
{\ttfamily lose\_\allowbreak{}in\_\allowbreak{}1} & value & The mover loses and the loss comes within 1 ply of best play, which holds only on a finished game, where the side to move has already lost. & ml \\
{\ttfamily lose\_\allowbreak{}in\_\allowbreak{}3} & value & The mover loses and the loss comes within 3 plies of best play. & ml \\
{\ttfamily lose\_\allowbreak{}in\_\allowbreak{}5} & value & The mover loses and the loss comes within 5 plies of best play. & ml \\
{\ttfamily mover\_\allowbreak{}loses} & -- & The solved value for the player to move is a loss. & value \\
{\ttfamily mover\_\allowbreak{}wins} & value & The solved value for the player to move is a win. & value \\
{\ttfamily mutual\_\allowbreak{}stall} & -- & The best one-move advance is at most zero for both sides, a fact of the board alone in which no table value enters. & folk \\
{\ttfamily nd\_\allowbreak{}blunder} & move & The mover is winning or drawing and at least two moves tie for the best one-move advance, of which at least one keeps the value and at least one forfeits it. & unnamed \\
{\ttfamily off\_\allowbreak{}type\_\allowbreak{}2plus} & value & The mover's slide debt is at least two (the inverted form of on\_type). & folk \\
{\ttfamily on\_\allowbreak{}type} & value & The mover's slide debt, a lower bound on the slides its pieces still owe, is zero. & folk \\
{\ttfamily only\_\allowbreak{}move} & move & The mover is winning or drawing, has at least two legal moves, and exactly one of them keeps the value. & ml \\
{\ttfamily partner\_\allowbreak{}reach\_\allowbreak{}boost} & move & In the cooperative world: some on-schedule move raises the partner's best one-move advance by at least one, the helping bridge. & unnamed \\
{\ttfamily premature\_\allowbreak{}entry\_\allowbreak{}trap} & move & The mover is winning or drawing, a move into the goal exists, every entering move forfeits the value, and some non-entering move keeps it. & folk \\
{\ttfamily pseudo\_\allowbreak{}dead} & -- & A mutual stall in which the mover wins. & folk \\
{\ttfamily rule\_\allowbreak{}forces\_\allowbreak{}base\_\allowbreak{}blunder} & move & On a position that is legal under the base rules and whose base value for the mover is a win or a draw: every on-schedule move of the world forfeits the base value, so the world's rule forces what the base game calls a blunder. A world move whose successor is illegal under the base rules counts as a forfeit. Evaluated where at least one on-schedule move exists: on both turns of the cooperative world, and in the delay world only with the attacker to move and the defender holding as many pieces as the attacker, so that the position is a base position. & unnamed \\
{\ttfamily sacrifice} & move & The mover is winning or drawing, a value-keeping move exists, and every value-keeping move retreats, raising the mover's own single-agent distance to goal, so that retreat is optimal. & folk \\
{\ttfamily sacrifice\_\allowbreak{}deep} & move & A sacrifice in which the mover wins and the win lies deeper than K = 7 plies. & folk \\
{\ttfamily sacrifice\_\allowbreak{}soon} & move & A sacrifice in which the mover wins within K = 7 plies. & folk \\
{\ttfamily sharpness\_\allowbreak{}m70} & value & The mover is winning or drawing and at least m percent of its legal moves forfeit the value (m = 70); a mover with no legal move never fires. & folk \\
{\ttfamily some\_\allowbreak{}schedule\_\allowbreak{}base\_\allowbreak{}blunder} & move & The companion of rule\_forces\_base\_blunder: some on-schedule move of the world forfeits the base value, on the same positions and under the same convention. & unnamed \\
{\ttfamily straggler\_\allowbreak{}critical} & move & The mover is winning or drawing, has at least two legal moves, a value-keeping move exists, and every value-keeping move moves the rear piece. & folk \\
{\ttfamily straggler\_\allowbreak{}s5} & value & The rear piece's slide distance exceeds the mean of the other pieces' by at least s cells (s = 5): a structural cousin of straggler\_critical that uses no table value. & folk \\
{\ttfamily wall\_\allowbreak{}move} & move & In the delay world with the defender to move: some delay-maximising defender move raises the attacker's single-agent distance, computed with the defender's pieces as fixed obstacles, by at least one, so the defender builds a wall. & unnamed \\
{\ttfamily win\_\allowbreak{}deeper\_\allowbreak{}7} & value & The mover wins and the win lies deeper than the K = 7 plies the depth pass labels. & value \\
{\ttfamily win\_\allowbreak{}in\_\allowbreak{}1} & value & The mover wins within 1 ply of best play. & ml \\
{\ttfamily win\_\allowbreak{}in\_\allowbreak{}3} & value & The mover wins within 3 plies of best play. & ml \\
{\ttfamily win\_\allowbreak{}in\_\allowbreak{}5} & value & The mover wins within 5 plies of best play. & ml \\
\bottomrule
\end{longtable}
}

%% file: appendix/d1_two_number.tex
\paragraph{What it measures.}
D1 tests whether a \tCandidate{}'s activity tracks a \tFact{} on positions that were not used to fit it. It reports two numbers, because a single accuracy ends up comparing how often features fire and says little about what they know. The \defterm{\tDetector{}} $E$ is the balanced accuracy, on the held-out half, of the detector ``the \tCandidate{} is above its threshold''; $E^{*}$ is the best $E$ over the \tFamily{} and names the \tCandidate{}'s \tFact{}. It is quoted for dense \tCandidate{}s only. A sparse feature that fires on a share $f$ of positions cannot exceed $\tfrac{\structural{1}}{\structural{2}}(f/b + \structural{1})$ on a \tFact{} of base rate $b > f$, so for latents of a \tSae{} the score is recorded and never quoted. The \defterm{\tPurity{}} is the number for sparse \tCandidate{}s. It is, among the held-out positions where the feature fires, the share on which the \tFact{} holds, minus the share a feature with the same distance profile and no knowledge of value would obtain.

\paragraph{Procedure.}
On the training half an exact sweep over thresholds and both polarities maximises balanced accuracy, and the fitted cut is scored on the held-out half. For a latent only the active side is graded, since the inactive side covers nearly every position. For the \tPurity{}, the \tFact{} is chosen on the training half by the largest margin, and the two shares are then measured on the held-out firing set. The distance-null share is the training-half rate of the \tFact{} in each \tCell{}, averaged over the firing positions. A \tCandidate{} whose held-out firing set is below the floor of \SetAliveDOne{} positions is unresolvable for that \tFact{} and is counted without being scored.

\paragraph{Controls.}
Two bands are computed for every row in the same run. The \tFake{} permutes the \tCandidate{}'s scores within each \tCell{}, which keeps its firing density and its distance profile exactly and destroys everything else, and it rules out a margin earned by density or distance alone. The \SetSlices{} \defterm{\tSlice{}s} per latent are random unit directions thresholded to the latent's own firing rate and given their own best \tFact{} by the same rule as the latent. They are a competing readout and not a null, since they show what an arbitrary slice of the same activation space earns at that density. A detector built from the \tCell{} alone bounds what distance explains, and \SetRandReadouts{} random readouts of the activations and of the raw board bound what any direction obtains for free. Planted detectors, synthetic detectors made to fire where a \tFact{} holds, exactly or nine times in ten, check that a feature which really is the \tFact{} lands on it. In every D1 file of the large board, \PlantedCorrect{} of \PlantedN{} planted detectors are assigned their own \tFact{} (the same two miss in every file), with a \tDetector{} of at least \PlantedEstarMin{}.

\paragraph{What it cannot distinguish.}
Beating the distance null means that a feature carries information relevant to value beyond distance. It does not mean the feature is a unit of the \tFact{}, because arbitrary \tSlice{}s of the same space also earn positive margins. The claim D1 supports is therefore comparative, a latent against the \tSlice{}s and both against true sparse units, and we derive no pass threshold from the margin. Where \tFact{}s are dense or the agent is a \tTaught{}, the \tSlice{}s can exceed the latents and the margin does not discriminate. The score averages over the positions of the pool and not over the agent's own play, so it says what a feature tracks on positions that arise, not on the agent's games. The \tCvec{}s come from the same agent's value head and are no independent evidence. The \tFake{} permutes within \tCell{}s, so it is blind to the mix of generators, and information about playing style that a generator leaves in its positions is absorbed by the \tSlice{}s and not removed.

\paragraph{How far the comparison with the slices runs.}
Table~\ref{tab:represent} gives, per agent and layer, three shares of the graded features of the \tSae{}. They are the features whose \tPurity{} beats every one of their own \tSlice{}s, those above the mark that a tenth of the slices reach, and those above the slices' median. A direction with no content would reach the first one time in four, the second one time in ten and the third one time in two. On the table-taught agent's last layer a feature beats all of its own \tSlice{}s on \PairedToldLt{} of features (\PairedToldLtLabel{}), below the one in four that a direction with no content would reach. There the slices' median of \ToldSliceLt{} is twice the features' \ToldPurityLt{}.%

\begin{table}[htbp]
\centering\small
\caption{The pipeline's features track facts. On both self-play agents a feature beats every one of its own \tSlice{}s far more often than the one time in four that chance gives; on the table-taught agent's last layer it does so less often than chance. The share of graded features, by seed, whose \tPurity{} beats all of their own slices, exceeds the slices' top-tenth mark, and exceeds the slices' median. The two self-play arms hold three seeds; the taught agents' rows rest on one seed or two (\PairedToldLzLabel{} for the table-taught agent).}%
\label{tab:represent}
\begin{tabular}{@{}lllll@{}}
\toprule
agent & layer & beats all own slices & above the top-tenth mark & above the median \\
\midrule
self-play & L0 & \PairedAzLz{} & \AboveNinetyAzLz{} & \AboveMedianAzLz{} \\
 & L1 & \PairedAzLo{} & \AboveNinetyAzLo{} & \AboveMedianAzLo{} \\
 & L2 & \PairedAzLt{} & \AboveNinetyAzLt{} & \AboveMedianAzLt{} \\
\addlinespace
auxiliary-head & L0 & \PairedAfLz{} & \AboveNinetyAfLz{} & \AboveMedianAfLz{} \\
 & L1 & \PairedAfLo{} & \AboveNinetyAfLo{} & \AboveMedianAfLo{} \\
 & L2 & \PairedAfLt{} & \AboveNinetyAfLt{} & \AboveMedianAfLt{} \\
\addlinespace
table-taught & L0 & \PairedToldLz{} & \AboveNinetyToldLz{} & \AboveMedianToldLz{} \\
 & L1 & \PairedToldLo{} & \AboveNinetyToldLo{} & \AboveMedianToldLo{} \\
 & L2 & \PairedToldLt{} & \AboveNinetyToldLt{} & \AboveMedianToldLt{} \\
\addlinespace
curriculum-taught & L0 & \PairedSchoolLz{} & \AboveNinetySchoolLz{} & \AboveMedianSchoolLz{} \\
 & L1 & \PairedSchoolLo{} & \AboveNinetySchoolLo{} & \AboveMedianSchoolLo{} \\
 & L2 & \PairedSchoolLt{} & \AboveNinetySchoolLt{} & \AboveMedianSchoolLt{} \\
\bottomrule
\end{tabular}
\end{table}

%% file: appendix/d2_twin_readout.tex
\paragraph{What it measures.}
D2 tests whether a \tCandidate{} direction is a handle on the network's behaviour. We take a position where the \tCandidate{} fires and its \tFact{} holds, and we overwrite the \tCandidate{}'s coordinate with the value it takes in a matched position where the \tFact{} is false; this is an interchange intervention \citep{geiger2021causal}, \tPatch{} \citep{zhang2024patching} restricted to one direction. If the network reads the \tFact{} through this direction, its output should shift the way the \tFact{}'s falsity predicts, and it should shift more than it does under any comparable push. D2 is the handle half of the causal test and D3 (Appendix~\ref{app:d3}) is the dependence half; a \tCandidate{} counts as \tReal{} only when it passes both.

\paragraph{Procedure.}
A \tCandidate{} is a pair $c = (v, \phi)$ of a unit direction $v$ in the activation space of one layer and a detector $\phi$ that says on which positions it fires. Each \tCandidate{} is graded against the \tFact{} it detects best on the held-out half of the pool, with its threshold and polarity fitted on the training half, and that \tFact{} fixes which of two readouts is scored. Targets are held-out \tScoring{} $s$ where the \tCandidate{} fires and the \tFact{} holds. For each target we draw a fact-false \defterm{\tTwin{}} $s'$ from the same \tCell{}, and then a fact-true \tTwin{} from that \tCell{} whose distance to the target in activation space matches the fact-false \tTwin{}'s, searching up to \SetTwinSearch{} positions. A set of pairs counts as matched when the two mean distances agree within a relative tolerance of \SetDonorTol{}. We draw \SetPairs{} pairs per \tCandidate{} on the $6{\times}6$ board and \SetPairsWorld{} on the $5{\times}5$ worlds, and a \tCandidate{} with fewer pairs is recorded as unresolvable and never graded. The patch sets the activation $a(s)$ at that layer to
\[ a(s) + \langle a(s') - a(s),\, v\rangle\, v , \]
and the rest of the network is recomputed from there. The same operation, a projection of the dense difference onto one direction, patches the \tCandidate{}, every control, the \tFake{} and every direction of the \tRung{}. For \tCvec{}s, \tProbe{}s and all the controls there is no latent activation that could be substituted instead, which is why the patch takes the projection and not the latent's own activation.

\emph{The move readout} applies to a \tMoveFact{}, a \tFact{} about which moves keep the solved value, such as the \tFact{} that exactly one move does. Let $p(s)$ indicate that the network's chosen move at $s$ preserves the solved value, and $\tilde p(s)$ the same after the patch. The move score is the mean drop over the pairs, $S_{\mathrm{move}}(c) = \overline{p(s) - \tilde p(s)}$.
\emph{The state readout} applies to a \tStateFact{}, a \tFact{} about the position itself. Among the pairs on which the value head $\hat V$ moves and the solved values $V(s)$ and $V(s')$ differ, the state score $S_{\mathrm{state}}(c)$ is the share on which $\hat V$ moves toward $V(s')$.

\paragraph{Controls.}
Each \tCandidate{} is compared with \SetControls{} \defterm{\tControls{}}, random unit directions $u_j$ in the same activation space. Each is rescaled by bisection until it displaces the value head as far as the \tCandidate{} does, and each is applied with a random sign per pair. A control is therefore a push of the same size with no relation to the \tFact{}. Size is matched on the value head's displacement and not on the coordinate's shift, because an equal coordinate shift was found to have unequal effects downstream across layers; the same matching serves both readouts. With $S$ the score of the readout in force,
\[ z(c) = \frac{S(c) - \operatorname{mean}_j S(u_j)}{\operatorname{sd}_j S(u_j)} , \]
and the \defterm{\tStrict{}} is passed when $z(c) \geq \SetZ$ and $S(c)$ exceeds every $S(u_j)$. The \defterm{\tPerRow{}} is the \tStrict{} together with two further rungs, which apply to each row. The \defterm{\tFake{}} is a direction fitted to the \tFact{}'s labels after the labels are permuted within each \tCell{}. It keeps the \tFact{}'s density in every cell and none of its content, and the \tCandidate{} must beat it by \SetFakeMargin{} game-clustered standard errors. On a \tStateFact{} the \tCandidate{} must also beat the \defterm{\tGradDir{}}, the value head's own gradient at that layer, matched in size and signed toward the \tTwin{}, on at least \SetTowardFloor{} scored pairs. The \tFake{} can clear the \tStrict{} on a \tStateFact{}, so strict counts alone are upper bounds and the \tPerRow{} is the one we report. For a \tTaught{}, whose value head was trained on the \tTable{} itself, state rows never count as passes and are reported in a separate two-number form. For the self-play agent's \tReal{} features on the move readout, the patch from the fact-false \tTwin{} costs a median \EffScoreMed{} of value-keeping play, where the \tControls{}' mean costs a median \EffCtlMeanMed{} and their largest \EffCtlMaxMed{} (seeds in order), so a push of the same size on the value head moves play, on average, by about a tenth of what the handle moves it. A handle planted into the network passes D2 and D3 once removing it costs about \PlFirstPassLow{} of value-keeping play (Appendix~\ref{app:planted}); below that, and for handles of other kinds, the re-pass rate of Section~\ref{sec:graders} is the bound on the rule's sensitivity, and the counts are more likely too low than too high.

\paragraph{What it cannot distinguish.}
D2 moves one direction in isolation, so it tests whether a single direction is a usable handle. A concept spread over several directions that matters only in combination can fail D2, and if one of its directions passes, the pass says nothing about the combination. The \tControls{} absorb the generic damage of leaving the activation manifold, but they are no test of such combinations. The state score is a share of pairs capped at one and cannot rank effect sizes. \CapTerm{\tTwin}s matched on distance remove distance as the driver and leave other correlates of the \tFact{} inside a \tCell{}, which is why a handle is never called the network's representation of the \tFact{}. A \tCandidate{}'s \tFact{} is the member of our \tFamily{} that it detects best, so a feature tracking something outside the family is graded on its nearest member. Passing D2 shows that the handle moves the readout as the \tFact{} predicts; it does not show that the network computes the \tFact{} as such. On a \tMoveFact{} the pushes are sized by their effect on the value head; a control sized by its shift of the policy was not run. Two things protect the move readout from pushes that are too small. The whole rule's false-pass rate there is measured with these same controls (Section~\ref{sec:graders}), and a \tCandidate{} must also pass D3, which a direction with a merely large effect on the policy does not. One linear direction may be the wrong unit for a state fact, as tensor-product probes show in an Othello model \citep{tpr2026}.%

%% file: appendix/d3_and_set_level.tex
\paragraph{What it measures.}
D3 tests whether the network's play on a \tFact{}'s positions depends on the \tCandidate{}. With the pairs of D2, the \tCandidate{}'s coordinate is replaced once from the fact-false \tTwin{} and once from the fact-true \tTwin{}. The effect is the mean difference between the two drops in value-keeping play,
\[ \Delta(c) = \overline{\bigl(p(s) - \tilde p_{\mathrm{false}}(s)\bigr) - \bigl(p(s) - \tilde p_{\mathrm{true}}(s)\bigr)} . \]
D3 is read on play for every \tFact{}, because dependence is a question about play. D2 reads a \tStateFact{} on the value head because a \tStateFact{} names no move and the play readout showed no signal on such \tFact{}s. The \defterm{\tSetTest{}} puts the same question to a whole set. It measures whether play on a \tFact{}'s positions degrades more when every direction a method assigned to that \tFact{} is projected out of the layer at once than when as many random directions are removed.

\paragraph{Procedure.}
The \defterm{\tRung{}} repeats the swap with \SetRungDraws{} random unit directions in place of the \tCandidate{}, on the same pairs, each direction $u$ receiving its own projection $a(s) + \langle a(s') - a(s), u\rangle u$, so the \tCandidate{}'s scalar is never reused. A \tCandidate{} meets the D3 condition when $\Delta(c)$ minus the rung's mean is positive and larger than the rung's standard deviation, its \tTwin{}s are matched on distance, and it fires on at least \SetFireFloor{} held-out \tScoring{}. A \tCandidate{} is \defterm{\tReal{}} when, all at once, it passes the \tStrict{} of D2, beats the \tFake{} rung and, on a \tStateFact{}, the \tGradDir{} rung, meets the D3 condition with its \tTwin{}s matched on distance, and fires on at least \SetFireFloor{} held-out \tScoring{}. Its D3 effect is small beside the D2 score. For the self-play agent's \tReal{} move-side features the effect has a median of \EffDepMed{} against a game-clustered standard error of \EffSeMed{}, exceeds that error on \EffGtSe{} of \EffN{} features and twice it on \EffGtTwice{}, and is a median \EffRatioMed{} of the fact-false drop (seeds in order); the \tReal{} rule reads the effect against the rung, not against this error. Over the rows of one method at one layer we also report a sign test, the share of positive values of $\Delta(c)$ minus the rung's mean with its exact binomial $p$, which cannot reach significance below \SetSignMin{} nonzero rows. For the \tSetTest{}, the firing positions of a set's members are pooled and restricted to held-out positions where the \tFact{} holds, subsampled to \SetSetRowCap{} when there are more. At each $k$ in $\{\SetKLadder\}$ and at the full size of the set, the span of the first $k$ members by ascending latent index (neither purity nor the D2 score orders them) is projected out. The drop in value-keeping play is compared with \SetRandSets{} random sets and \SetDecoySets{} \defterm{\tDecoy{}s} of the same size, a \tDecoy{} being made of \tFake{} directions. The set-level $z$ is the set's drop minus the mean drop of the random sets, in units of their standard deviation. The \tPratio{} of a set, $(\sum_i \lambda_i)^{\structural{2}} / \sum_i \lambda_i^{\structural{2}}$ over the eigenvalues of its Gram matrix, counts its effectively distinct directions.

\paragraph{Controls.}
The \tRung{} rules out an effect that any swap of a single coordinate of this size produces. The fact-true \tTwin{} rules out the swap itself as the cause, since both arms replace the coordinate from a position in the same \tCell{} at a matched distance and differ only in whether the \tFact{} holds. Matching on distance limits, and does not remove, a sign driven by unequal sizes of perturbation, and a row whose \tTwin{}s are unmatched has its D3 withheld. A row whose play before any patch already sits at the level of a random mover is flagged, because a drop has no room to show there. Random sets rule out a drop earned by removing any $k$ directions, and \tDecoy{}s rule out a drop earned by the \tFact{}'s distance profile.

\paragraph{What it cannot distinguish.}
Necessity cannot be identified feature by feature through removal in this representation, because the effect of removal scales with the rank removed and the other members of a redundant set stand in for the one removed. The set is therefore the unit of our necessity claim. An intervention can succeed through a pathway the network never uses, and set-level summaries stay stable where single-component overlap falls to chance \citep{makelov2023subspace, circuits2026claims}.
The D3 condition admits noise by construction, because the spread of a rung of \SetRungDraws{} draws is narrower than a row's own standard error, so a direction without content clears it on \DthreeAloneMin{} to \DthreeAloneMax{} of trials over the measured cells. The noise rate of \tReal{} is therefore measured on the conjunction (Appendix~\ref{app:null}). The swap acts at one layer; a \tFact{} carried redundantly elsewhere, or nonlinearly, survives it. The band of the \tSetTest{} rests on \SetRandSets{} draws, so a $z$ of \SetSetZ{} is no three-sigma event, and \tDecoy{}s clear that bar on a minority of sets, which is why the decoy rate is printed beside every set count. Once a set holds half the layer's width, a random set removes as much as the \tCandidate{} set and the band collapses; such sets are read at small $k$. The sign test counts directions and is silent on sizes.

\begin{figure}[htbp]
\centering
\includegraphics{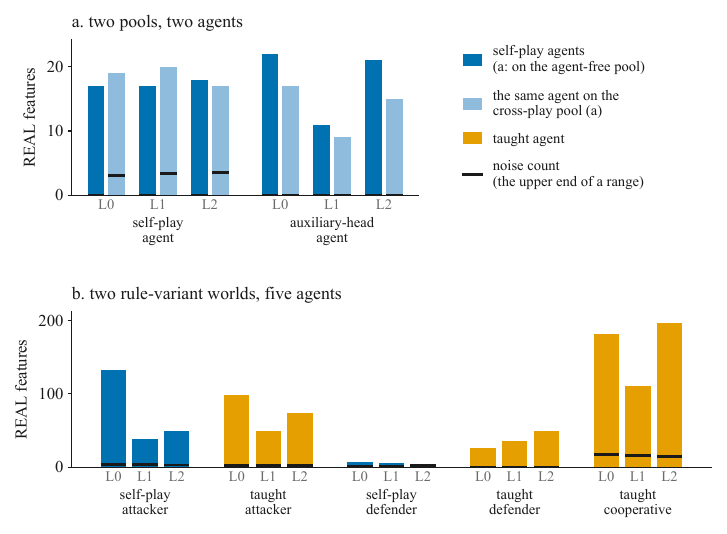}%
\caption{The count holds on other positions and under other rules. (a) The two self-play agents' move-side \tReal{} features per layer on the \tGenPool{} and on the \tPlayPool{}, with a dictionary extracted afresh there, each above its \tNoise{}. (b) The same rule on the two rule-variant worlds, per layer, for the five world agents. In both panels the ink cap is the cell's \tNoise{}, measured on that cell or borrowed by the rule of Appendix~\ref{app:null}, and the upper end where the count is a range (Tables~\ref{tab:causal-crossplay} and~\ref{tab:causal-worlds} give both ends and each count's source); a cap at zero is a \tNoise{} of zero; one seed throughout.}
\label{fig:travels}
\end{figure}

\paragraph{\tReal{} counts beside the \tNoise{}, for every graded agent.}
Tables~\ref{tab:causal-agentfree}, \ref{tab:causal-crossplay} and~\ref{tab:causal-worlds} give the number of \tReal{} \tSae{} features beside the \tNoise{} for every graded agent, per layer and readout, on the \tGenPool{}, on the \tPlayPool{} and on the two rule-variant worlds. Seeds are listed in order and are never pooled. The \tNoise{} is the count that directions with no content would earn under the same rule on the same rows (Appendix~\ref{app:null}). Figure~\ref{fig:travels} draws the two self-play agents' counts on the two pools and the five world agents' counts beside their \tNoise{}s.
In the two \tTaught{}s the handles sit early. The table-taught agent returns \ToldMoveRealLz{}, \ToldMoveRealLo{} and \ToldMoveRealLt{} handles at the first, second and last layer, against \tNoise{}s of \ToldMoveNoiseLz{}, \ToldMoveNoiseLo{} and \ToldMoveNoiseLt{} (\ToldMoveRealLzLabel{}); the curriculum-taught agent returns \SchoolMoveRealLzA{}, \SchoolMoveRealLoA{} and \SchoolMoveRealLtA{} on one seed and \SchoolMoveRealLzB{}, \SchoolMoveRealLoB{} and \SchoolMoveRealLtB{} on the other. At the last layer no \tTaught{} returns more than \TaughtMoveRealLtMax{}, where noise alone would earn at least \TaughtMoveNoiseLtMin{} and both self-play agents hold \SelfMoveRealLtMin{} to \SelfMoveRealLtMax{} (Table~\ref{tab:causal-agentfree}). On the \tPlayPool{} the table-taught agent again holds its handles early and none at the last layer, and the curriculum-taught agent does not (Table~\ref{tab:causal-crossplay}), and the last layer is also where both \tTaught{}s' features beat their own \tSlice{}s less often than chance (Table~\ref{tab:represent}).

\paragraph{The numbers behind the main text.}
Removing the self-play agent's rear-piece set at the first layer costs \StragDrop{} of value-keeping play by seed, where as many random directions cost \StragRandMin{} to \StragRandMax{}, and removing its sacrifice set costs \SacDrop{} against \SacRandMin{} to \SacRandMax{}. Three floors stand between a latent and a count, and each table's denominator is one of them. D1 grades a latent that fires at least \SetAliveDOne{} times on the held-out \tScoring{}; the causal tests run on a \tCandidate{} that holds \SetPairs{} \tTwin{} pairs; and a feature can be \tReal{} only if it fires on at least \SetFireFloor{} held-out \tScoring{}. At the first layer of the first seed these leave \SaeNLzS{} graded latents, \ResolvedMoveLzS{} resolved \tCandidate{}s on the move facts and \EligLzS{} move-side rows above the \tReal{} floor. The \tCvec{} method's sets are read at the set level too. As a set, its win-class directions cost value-keeping play \ZCvecWinAz{} random-set standard deviations on the self-play agent (two seeds), and on the taught attacker of the \tDelay{} its only-move set stands \ZCvecOnlyMoveWTAtt{} out (\ZCvecOnlyMoveWTAttLabel{}).
The set-level result travels too. On the \tPlayPool{} \XuAzSetsPass{} of \XuAzSets{} and \XuAfSetsPass{} of \XuAfSets{} of the two self-play agents' readable feature sets clear the bar where \tDecoy{}s clear it on \XuAzDecoy{} of \XuAzNsets{} and \XuAfDecoy{} of \XuAfNsets{}, and on the worlds every readable set of the three \tTaught{}s does (Table~\ref{tab:used-sets}; \XuAzSetsPassLabel{} per run).

\begin{table}[htbp]
\centering\footnotesize
\caption{Every agent and layer, the count beside its \tNoise{}. Both self-play agents stand far above it on the move readout in every layer and seed; on the value readout the counts sit inside it at the first two layers and above it at the last, severalfold in five of the six agent-seeds. Seeds in order, on the \tGenPool{}. The superscript on a \tNoise{} gives its source: $m$, measured on a cell of that layer; $l$, borrowed from a measured cell of another layer of the same agent; $r$, borrowed from another seed of the agent or from the range of the measured cells of that board. Every value-readout count of the two self-play agents is an upper bound, and the rows of the \tTaught{}s rest on one seed or two. The value rows of a \tTaught{} are not counted, because a value head trained on the table passes the value test trivially, and they have no \tNoise{}.}
\label{tab:causal-agentfree}
\tablegap
\input{generated/table_causal_agentfree}
\end{table}

\begin{table}[htbp]
\centering\small
\caption{The count survives a change of positions and of dictionary. The same counts on the \tPlayPool{}, with a dictionary extracted afresh on that pool's activations; every row rests on one seed, and the superscripts are those of Table~\ref{tab:causal-agentfree}. The value-readout counts of the two self-play agents are an upper bound.}
\label{tab:causal-crossplay}
\tablegap
\input{generated/table_causal_crossplay}
\end{table}

\begin{table}[htbp]
\centering\small
\caption{On the two rule-variant worlds the same rule returns \WorldRealMin{} to \WorldRealMax{} handles per layer in both attackers, the taught defender and the cooperative network, above their noise counts, and a network that knows a world carries handles on that world's own concepts. The same counts on the two rule-variant worlds; every row rests on one seed, and the superscripts are those of Table~\ref{tab:causal-agentfree}. Only the two defenders of the \tDelay{} have value-readout rows, and the taught defender's are not counted, as above.}
\label{tab:causal-worlds}
\tablegap
\input{generated/table_causal_worlds}
\end{table}
\begin{table}[htbp]
\centering\footnotesize
\caption{Necessity belongs to the set. On every agent, pool and world most feature sets small enough to be read stand at least \SetSetZ{} random-set standard deviations out, \CandSetsPassAz{} of \CandSetsAz{} on the self-play agent, while \tDecoy{}s of the same size do so on \DecoyAz{} of its \NsetsAz{} sets; the most on any run is \XuToldDecoy{} of \XuToldNsets{}, on the table-taught agent's cross-play run. The \tSetTest{} per agent and pool; seeds in order, and a row with a single number rests on one seed. Sets: the sets of every method on that agent. Feature sets above the bar: of the \tSae{} sets small enough to be read (fewer members than half the layer's width), those whose removal costs value-keeping play at least \SetSetZ{} random-set standard deviations more than random sets of the same size do. The two \tDecoy{} columns count, over all sets, the \tDecoy{}s that clear the same bar and the \tDecoy{}s whose removal costs less than the random sets' mean.}
\label{tab:used-sets}
\tablegap
\input{generated/table_used_sets}
\end{table}

%% file: generated/table_causal_agentfree.tex
\begin{tabular}{@{}llllll@{}}
\toprule
agent & layer & move: \tReal{} & move: \tNoise{} & value: \tReal{} & value: \tNoise{} \\
\midrule
self-play & L0 & 17, 19, 12 & 0$^{m}$, 0$^{l}$, 1.2$^{l}$ & 0, 2, 10 & 23.9$^{l}$, 24.6$^{l}$, 18.2$^{l}$ \\
 & L1 & 17, 26, 12 & 0$^{l}$, 0$^{l}$, 1.3$^{l}$ & 6, 7, 1 & 22.7$^{l}$, 24.5$^{l}$, 15.2$^{l}$ \\
 & L2 & 18, 17, 15 & 0$^{m}$, 0$^{m}$, 1.3$^{m}$ & 22, 78, 81 & 18.8$^{m}$, 24.2$^{m}$, 15.1$^{m}$ \\
\addlinespace
auxiliary-head & L0 & 22, 23, 7 & 0$^{l}$, 0$^{l}$, 0.9$^{l}$ & 2, 2, 0 & 12.9$^{l}$, 12.1$^{l}$, 16.5$^{l}$ \\
 & L1 & 11, 6, 21 & 0$^{l}$, 0$^{l}$, 1.2$^{l}$ & 11, 4, 13 & 11.3$^{l}$, 10.5$^{l}$, 19.8$^{l}$ \\
 & L2 & 21, 14, 20 & 0$^{m}$, 0$^{m}$, 1.5$^{m}$ & 24, 24, 70 & 9.3$^{m}$, 11.0$^{m}$, 22.7$^{m}$ \\
\addlinespace
table-taught & L0 & 11 & 0.5$^{m}$ & not a count & -- \\
 & L1 & 8 & 0.7$^{l}$ & not a count & -- \\
 & L2 & 1 & 3.5$^{l}$ & not a count & -- \\
\addlinespace
curriculum-taught & L0 & 5, 3 & 0.8$^{l}$, 0.2--1.3$^{r}$ & not a count & -- \\
 & L1 & 8, 10 & 4.2$^{m}$, 2.0--4.1$^{r}$ & not a count & -- \\
 & L2 & 1, 2 & 3.5$^{l}$, 2.2--4.0$^{r}$ & not a count & -- \\
\bottomrule
\end{tabular}

%% file: generated/table_causal_crossplay.tex
\begin{tabular}{@{}llllll@{}}
\toprule
agent & layer & move: \tReal{} & move: \tNoise{} & value: \tReal{} & value: \tNoise{} \\
\midrule
self-play & L0 & 19 & 0--3.0$^{r}$ & 0 & 13.7--70.3$^{r}$ \\
 & L1 & 20 & 0--3.4$^{r}$ & 0 & 13.2--67.9$^{r}$ \\
 & L2 & 17 & 0--3.5$^{r}$ & 7 & 10.6--54.4$^{r}$ \\
\addlinespace
auxiliary-head & L0 & 17 & 0$^{m}$ & 1 & 27.0$^{l}$ \\
 & L1 & 9 & 0$^{l}$ & 5 & 25.7$^{l}$ \\
 & L2 & 15 & 0$^{l}$ & 20 & 23.7$^{m}$ \\
\addlinespace
table-taught & L0 & 10 & 2.2$^{m}$ & not a count & -- \\
 & L1 & 5 & 1.5$^{l}$ & not a count & -- \\
 & L2 & 0 & 4.8$^{l}$ & not a count & -- \\
\addlinespace
curriculum-taught & L0 & 5 & 0.4$^{l}$ & not a count & -- \\
 & L1 & 11 & 1.1$^{m}$ & not a count & -- \\
 & L2 & 3 & 0.8$^{l}$ & not a count & -- \\
\bottomrule
\end{tabular}

%% file: generated/table_causal_worlds.tex
\begin{tabular}{@{}llllll@{}}
\toprule
world, agent & layer & move: \tReal{} & move: \tNoise{} & value: \tReal{} & value: \tNoise{} \\
\midrule
delay, self-play attacker & L0 & 133 & 2.5--3.1$^{m}$ & -- & -- \\
 & L1 & 39 & 2.4--3.0$^{l}$ & -- & -- \\
 & L2 & 49 & 2.3--2.9$^{l}$ & -- & -- \\
\addlinespace
delay, self-play defender & L0 & 7 & 1.6$^{l}$ & 6 & 3.7$^{l}$ \\
 & L1 & 5 & 1.6$^{l}$ & 12 & 3.4$^{m}$ \\
 & L2 & 4 & 2.0$^{m}$ & 3 & 3.3$^{l}$ \\
\addlinespace
delay, taught attacker & L0 & 98 & 1.5--2.2$^{m}$ & -- & -- \\
 & L1 & 49 & 1.4--2.3$^{l}$ & -- & -- \\
 & L2 & 74 & 1.2--2.3$^{l}$ & -- & -- \\
\addlinespace
delay, taught defender & L0 & 26 & 0$^{l}$ & not a count & -- \\
 & L1 & 36 & 0$^{l}$ & not a count & -- \\
 & L2 & 49 & 0$^{m}$ & not a count & -- \\
\addlinespace
cooperative, taught & L0 & 181 & 17.0$^{l}$ & -- & -- \\
 & L1 & 110 & 16.0$^{l}$ & -- & -- \\
 & L2 & 196 & 14.2$^{m}$ & -- & -- \\
\bottomrule
\end{tabular}

%% file: generated/table_used_sets.tex
\setlength{\tabcolsep}{3pt}\begin{tabular}{@{}>{\raggedright\arraybackslash}p{.17\linewidth}>{\raggedright\arraybackslash}p{.13\linewidth}>{\raggedright\arraybackslash}p{.08\linewidth}>{\raggedright\arraybackslash}p{.21\linewidth}>{\raggedright\arraybackslash}p{.16\linewidth}>{\raggedright\arraybackslash}p{.16\linewidth}@{}}
\toprule
agent & pool & sets & feature sets above the bar & \tDecoy{}s above the bar & \tDecoy{}s below random \\
\midrule
self-play & agent-free & 90, 94, 99 & 40 of 49, 46 of 53, 52 of 58 & 0 of 90, 1 of 94, 5 of 99 & 74 of 90, 70 of 94, 69 of 99 \\
auxiliary-head & agent-free & 86, 77, 94 & 38 of 47, 29 of 38, 39 of 50 & 0 of 86, 0 of 77, 6 of 94 & 69 of 86, 68 of 77, 70 of 94 \\
table-taught & agent-free & 116 & 54 of 73 & 7 of 116 & 75 of 116 \\
curriculum-taught & agent-free & 97, 106 & 39 of 55, 55 of 65 & 1 of 97, 8 of 106 & 86 of 97, 83 of 106 \\
self-play & cross-play & 104 & 46 of 59 & 2 of 104 & 84 of 104 \\
auxiliary-head & cross-play & 98 & 42 of 54 & 0 of 98 & 83 of 98 \\
table-taught & cross-play & 115 & 54 of 73 & 20 of 115 & 69 of 115 \\
curriculum-taught & cross-play & 103 & 40 of 63 & 3 of 103 & 92 of 103 \\
delay, self-play attacker & its world's & 48 & 25 of 33 & 0 of 48 & 38 of 48 \\
delay, self-play defender & its world's & 34 & 13 of 17 & 0 of 34 & 28 of 34 \\
delay, taught attacker & its world's & 51 & 28 of 28 & 2 of 51 & 41 of 51 \\
delay, taught defender & its world's & 40 & 16 of 16 & 1 of 40 & 34 of 40 \\
cooperative, taught & its world's & 50 & 16 of 16 & 2 of 50 & 41 of 50 \\
\bottomrule
\end{tabular}

%% file: appendix/null_program.tex
\paragraph{What it measures.}
The null program answers one question per cell, a cell being one agent's graded results at one layer for one \tFact{} and one polarity. The question is how often, on this agent's own network, pool, \tTwin{}s and controls, a direction with no content about the \tFact{} passes each bar of the causal chain, up to \tReal{} itself. That rate, multiplied by the number of the agent's latents of that \tFact{} and polarity that fire often enough to be eligible, is the \defterm{\tNoise{}}. It is printed beside every \tReal{} count in the paper.

\paragraph{Procedure.}
A \defterm{\tNull{}} is a random direction in the layer's activation space. We draw several families that differ in how many coordinates they spread over (dense Gaussian directions, sparse directions on a few coordinates, and single coordinates), with \SetNullDirs{} directions per family in most cells (Table~\ref{tab:null-cells} lists the trials per cell). Each direction fires on the top share $q$ of its projection over the held-out \tScoring{}, where $q$ is the median firing share of the agent's own \tReal{} latents. On a world, $q$ is raised until every \tFact{} in question yields enough targets to be scored. Each direction then goes through the whole chain with fresh random streams (its own \tTwin{}s, \tControls{}, \tFake{}, \tGradDir{} and \tRung{}) and is judged by the same code that judges a latent. The rate is the number of \tReal{} passes over the eligible trials, which are the resolved directions above the firing floor, with a Wilson interval at $z = \SetWilsonZ$. On the positive side, the agent's own \tReal{} latents for the \tFact{} are re-scored through the same path on a fresh draw, on their own firing sets and at the density $q$. A replication draw re-scores a cell a second time, so that we also know how often a direction is \tReal{} on two independent draws. In the one cell where it was run, the self-play agent's win class at the last layer, \NullBothDraws{} of \NullBothDrawsN{} directions with no content passed both draws, beside \NullValueAzLt{} on one (\NullBothDrawsLabel{}). A cell that was measured supplies its own \tNoise{}. Every other row borrows a rate by a fixed order of preference. The first choice is the same agent and \tFact{} at another layer, then the same agent and another \tFact{} of the same readout, then the same arm at another seed, and last the range over the board's measured cells. A rate is never borrowed across boards, and the rule that picks the source cell was fixed before the numbers were seen.

\paragraph{Controls.}
Sending a \tNull{} through the full rule rules out reading a \tReal{} count as evidence without knowing what the rule lets through for noise. Several families rule out one shape of random direction standing for all, because the rates differ with how spread out a direction is. The positive side rules out a null that is small only because nothing can pass at that density. If the agent's own \tReal{} latents pass again at a high rate while noise stays near zero, the null is informative. The replication draw rules out a per-latent label that is the luck of one draw. Every pass-or-fail bar in the pipeline has both sides measured in the same way, what noise earns and what a known-real candidate earns, so no bar is used without its two error rates known; the inventory of those bars labels each one from its two rates and gates nothing.

\paragraph{What it cannot distinguish.}
The null measures what a direction with no content earns. It does not measure a direction that carries a correlated \tFact{} outside our \tFamily{}; a covariance-matched null, the field's structured alternative, is the stronger test and can saturate until every direction looks typical \citep{reblitz2026calibrating}. The rate depends on how spread out the directions of a family are, and the real latents sit between our families, so a borrowed rate can be off in either direction. The rate also depends on the density through the number of pairs, which makes it a property of a cell and no constant of noise. Most rows borrow their \tNoise{}, and the status of every expectation (measured, or the tier it was borrowed at) travels with it, so every printed \tNoise{} says whether it was measured or borrowed. A \tReal{} label on a single latent is a label of one draw, which is why the paper's claims are counts per method and carry their replication rate.

\begin{figure}[htbp]
\centering
\includegraphics{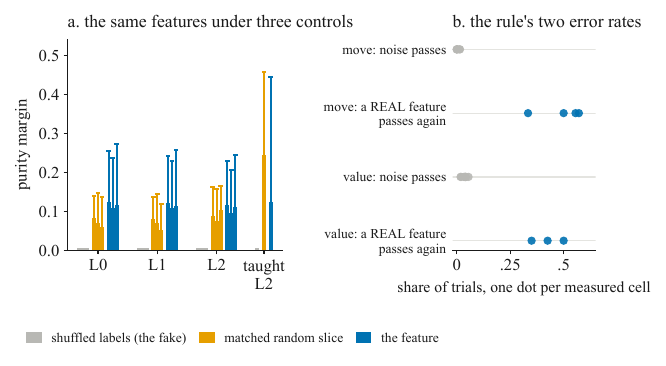}%
\caption{What each control lets through. Against the shuffled-label control every dictionary passes; against a matched random slice of the same space the same features are better by less (Table~\ref{tab:reportcard} prints both medians), and on the taught agent's last layer the slices win. (a) The \tPurity{} of the self-play agent's features, the median as a bar and the top tenth as a whisker, three seeds, beside its \tSlice{}s and its \tFake{}, per layer, and the taught agent's last layer (one seed). (b) The rule's two measured error rates by readout, one dot per measured cell: the share of \tNull{}s that pass the full causal rule (Table~\ref{tab:null-cells}), and the share of the agent's own \tReal{} features that pass again on a fresh draw, on \RepassNMin{} to \RepassNMax{} features per cell.}
\label{fig:graders}
\end{figure}

\paragraph{The measured cells.}
Tables~\ref{tab:null-cells} and~\ref{tab:null-worlds} list every cell the null program measured, with the rate at which directions with no content passed the full causal rule there, the upper end of that rate's Wilson interval, and the share of the agent's own \tReal{} features that passed again on a fresh draw. The upper end of the interval does not change the headline. In the self-play agent's last-layer forced-wait cell, where no direction passed, the upper end is \WilsonFwLtUpper{} of trials and the noise count's upper end \WilsonFwLtExpUpper{} features against \AzMoveRealLtS{} \tReal{} ones. On the value readout at the first two layers the features pass less often than random directions of the same density, so there the noise count overstates what a feature without content earns; the paper makes no claim on that readout, and why the features pass less often there was not measured. Figure~\ref{fig:graders} draws those two rates beside the three controls of D1 on the same features. On the move readout the highest rates belong to \tTaught{} cells that fire at higher densities. On the value readout a sparser family of directions passes more often than the dense family (\NullValueKsix{} against the cells of Table~\ref{tab:null-cells}; \NullValueKsixLabel{}), so those passes are a property of the value score and not of dense directions.
On the worlds a \tReal{} feature passes again on a fresh draw on \WCoopRepass{} of \WCoopRepassN{} cases in the \tCoop{}. On the self-play attacker's \tFact{} that the delay rule itself defines, a greedy move into a permanent block, it does so on \WAttRepass{} of \WAttRepassN{} (\WCoopRepassLabel{}; Table~\ref{tab:null-worlds}).

\begin{table}[htbp]
\centering\scriptsize
\caption{Directions with no content pass the full causal rule on at most \NullValueDenseHi{} of trials in any cell of the table, and an agent's own \tReal{} feature passes again on a fresh draw about half the time. The null program on the two pools of the large board. For each measured cell (an agent, a seed, a layer and a \tFact{}): the directions with no content that were tried, the share of them that passed the full causal rule, the upper end of that share's Wilson interval at $z = \SetWilsonZ$, and how many of the agent's own \tReal{} features of that cell passed again on a fresh draw of \tTwin{}s and controls. The win class is a value-readout cell; every other \tFact{} is a move-readout cell. Each cell was measured once, on one seed of its agent.}
\label{tab:null-cells}
\tablegap
\input{generated/table_null_cells}
\end{table}

\begin{table}[htbp]
\centering\scriptsize
\caption{The same on the two rule-variant worlds (one seed per agent). A \tFact{} whose name begins with \texttt{not\_} is the inverted form of that \tFact{}.}
\label{tab:null-worlds}
\tablegap
\input{generated/table_null_worlds}
\end{table}

%% file: generated/table_null_cells.tex
\setlength{\tabcolsep}{3pt}\begin{tabular}{@{}>{\raggedright\arraybackslash}p{0.128\linewidth}>{\raggedright\arraybackslash}p{0.101\linewidth}>{\raggedright\arraybackslash}p{0.046\linewidth}>{\raggedright\arraybackslash}p{0.046\linewidth}>{\raggedright\arraybackslash}p{0.128\linewidth}>{\raggedright\arraybackslash}p{0.064\linewidth}>{\raggedright\arraybackslash}p{0.101\linewidth}>{\raggedright\arraybackslash}p{0.082\linewidth}>{\raggedright\arraybackslash}p{0.174\linewidth}@{}}
\toprule
agent & pool & seed & layer & cell's fact & trials & pass the full rule & upper end & own \tReal{} features passing again \\
\midrule
self-play & agent-free & 0 & L0 & {\ttfamily forced\_\allowbreak{}wait} & 366 & 0\% & 1.04\% & 5 of 9 \\
self-play & agent-free & 0 & L2 & {\ttfamily forced\_\allowbreak{}wait} & 490 & 0\% & 0.78\% & 4 of 7 \\
self-play & agent-free & 0 & L2 & {\ttfamily mover\_\allowbreak{}wins} & 504 & 3.37\% & 5.34\% & 10 of 20 \\
self-play & agent-free & 1 & L2 & {\ttfamily forced\_\allowbreak{}wait} & 385 & 0\% & 0.99\% & 3 of 6 \\
self-play & agent-free & 1 & L2 & {\ttfamily mover\_\allowbreak{}wins} & 398 & 4.27\% & 6.73\% & 14 of 40 \\
self-play & agent-free & 2 & L2 & {\ttfamily forced\_\allowbreak{}wait} & 395 & 0.51\% & 1.83\% & 1 of 3 \\
self-play & agent-free & 2 & L2 & {\ttfamily mover\_\allowbreak{}wins} & 400 & 3.75\% & 6.09\% & 17 of 40 \\
auxiliary-head & agent-free & 0 & L2 & {\ttfamily forced\_\allowbreak{}wait} & 583 & 0\% & 0.65\% & 5 of 14 \\
auxiliary-head & agent-free & 0 & L2 & {\ttfamily mover\_\allowbreak{}wins} & 599 & 2.00\% & 3.47\% & 9 of 24 \\
auxiliary-head & agent-free & 1 & L2 & {\ttfamily forced\_\allowbreak{}wait} & 392 & 0\% & 0.97\% & 2 of 7 \\
auxiliary-head & agent-free & 1 & L2 & {\ttfamily mover\_\allowbreak{}wins} & 399 & 1.75\% & 3.58\% & 7 of 24 \\
auxiliary-head & agent-free & 2 & L2 & {\ttfamily forced\_\allowbreak{}wait} & 389 & 0.51\% & 1.86\% & 7 of 9 \\
auxiliary-head & agent-free & 2 & L2 & {\ttfamily mover\_\allowbreak{}wins} & 400 & 4.00\% & 6.40\% & 19 of 40 \\
curriculum-taught & agent-free & 0 & L1 & {\ttfamily forced\_\allowbreak{}wait} & 399 & 1.50\% & 3.24\% & 0 of 1 \\
table-taught & agent-free & 0 & L0 & {\ttfamily forced\_\allowbreak{}wait} & 399 & 0.50\% & 1.81\% & -- \\
auxiliary-head & cross-play & 0 & L0 & {\ttfamily nd\_\allowbreak{}blunder} & 330 & 0\% & 1.15\% & 1 of 7 \\
auxiliary-head & cross-play & 0 & L2 & {\ttfamily mover\_\allowbreak{}wins} & 397 & 4.03\% & 6.45\% & 7 of 19 \\
curriculum-taught & cross-play & 0 & L1 & {\ttfamily nd\_\allowbreak{}blunder} & 383 & 0.52\% & 1.88\% & -- \\
table-taught & cross-play & 0 & L0 & {\ttfamily nd\_\allowbreak{}blunder} & 379 & 1.32\% & 3.05\% & 1 of 3 \\
\bottomrule
\end{tabular}

%% file: generated/table_null_worlds.tex
\setlength{\tabcolsep}{3pt}\begin{tabular}{@{}>{\raggedright\arraybackslash}p{0.130\linewidth}>{\raggedright\arraybackslash}p{0.074\linewidth}>{\raggedright\arraybackslash}p{0.047\linewidth}>{\raggedright\arraybackslash}p{0.205\linewidth}>{\raggedright\arraybackslash}p{0.065\linewidth}>{\raggedright\arraybackslash}p{0.102\linewidth}>{\raggedright\arraybackslash}p{0.084\linewidth}>{\raggedright\arraybackslash}p{0.177\linewidth}@{}}
\toprule
world, agent & role & layer & cell's fact & trials & pass the full rule & upper end & own \tReal{} features passing again \\
\midrule
cooperative, taught &  & L2 & {\ttfamily coop\_\allowbreak{}only\_\allowbreak{}move} & 800 & 0.62\% & 1.45\% & 47 of 58 \\
delay, self-play & attacker & L0 & {\ttfamily att\_\allowbreak{}greedy\_\allowbreak{}inf} & 287 & 0\% & 1.32\% & 17 of 36 \\
delay, self-play & attacker & L0 & {\ttfamily att\_\allowbreak{}sacrifice} & 621 & 0.48\% & 1.41\% & 3 of 11 \\
delay, self-play & attacker & L0 & {\ttfamily not\_\allowbreak{}att\_\allowbreak{}greedy\_\allowbreak{}inf} & 710 & 0.42\% & 1.23\% & 25 of 45 \\
delay, self-play & attacker & L0 & {\ttfamily not\_\allowbreak{}att\_\allowbreak{}sacrifice} & 797 & 0.25\% & 0.91\% & 17 of 30 \\
delay, self-play & defender & L1 & {\ttfamily att\_\allowbreak{}stalled} & 575 & 0.52\% & 1.52\% & 1 of 7 \\
delay, self-play & defender & L2 & {\ttfamily wall\_\allowbreak{}move} & 793 & 0.38\% & 1.11\% & 0 of 4 \\
delay, taught & attacker & L0 & {\ttfamily att\_\allowbreak{}greedy\_\allowbreak{}inf} & 707 & 0\% & 0.54\% & 8 of 13 \\
delay, taught & attacker & L0 & {\ttfamily att\_\allowbreak{}sacrifice} & 641 & 0.16\% & 0.88\% & 13 of 32 \\
delay, taught & attacker & L0 & {\ttfamily not\_\allowbreak{}att\_\allowbreak{}greedy\_\allowbreak{}inf} & 792 & 0\% & 0.48\% & 2 of 13 \\
delay, taught & attacker & L0 & {\ttfamily not\_\allowbreak{}att\_\allowbreak{}sacrifice} & 796 & 0.38\% & 1.10\% & 13 of 34 \\
delay, taught & defender & L2 & {\ttfamily wall\_\allowbreak{}move} & 798 & 0\% & 0.48\% & 8 of 24 \\
\bottomrule
\end{tabular}

%% file: appendix/unresolved_share_and_census.tex
\paragraph{What it measures.}
The unresolved-share read sorts the \tReal{} latents of one agent at one layer into those that carry the race itself, those that carry a \tFact{} of the \tFamily{}, and those that carry nothing the \tFamily{} names. The census counts, per agent and per \tFact{}, how many \tCandidate{}s of any method were assigned to the \tFact{} and how many of them pass each causal test.

\paragraph{Procedure.}
Each \tReal{} latent is sorted in a fixed order, and the first class that applies ends the sort. It is in the race class if the \tFact{} of its \tPurity{} is a value class, a depth \tFact{} about value, or the inverted form of any \tFact{}. It is named if its \tPurity{} exceeds the largest margin among its own \SetSlices{} \tSlice{}s. It is trivial if its margin is at or below the \SetFakeQuantile{} quantile of the \tFake{}s' margins for the same \tFact{} and band of firing density. Otherwise it is \defterm{\tUnnamed{}}, and a sample of \SetInspect{} such latents per layer is kept for inspection. The census reads counts the graded results already hold. They are the \tCandidate{}s assigned to each \tFact{}, those with a D3 result, those whose D3 effect exceeds the rung's mean, and those that pass the \tStrict{} of D2. At the set level they are the sets built for the \tFact{} and the sets that stand at least \SetSetZ{} standard deviations of the random sets above them. When the census is summed by naming tag, the inverted forms are left out, because each would count its parent's concept a second time.

\paragraph{Controls.}
The \tSlice{}s rule out calling a space that is dense with \tFact{}s a concept, since a latent is named only if it names its \tFact{} better than arbitrary directions of the same density do. The quantile of the \tFake{}s rules out an \tUnnamed{} count made of latents whose margin is at the level a label-blind null reaches. Sorting the race class first rules out counting the network's knowledge of value as a strategic concept or as something unnamed. Because only \tReal{} latents are sorted, the split inherits every control of the causal chain.

\paragraph{What it cannot distinguish.}
Each latent is labelled by one \tFact{} and one threshold per bar. A latent without content beats three exchangeable \tSlice{}s one time in four by construction, so truly unnamed latents are labelled named at that rate. In the other direction, a fragment of value or distance that the \tPurity{} cannot tell from a unit is labelled \tUnnamed{}. The \tUnnamed{} count is therefore neither an upper nor a lower bound. The split says nothing about what an \tUnnamed{} latent carries; the inspection sample is the only evidence. The census counts by the \tFact{} assigned in causal grading, which need not be the \tFact{} of the \tPurity{}, so the two reads can file one latent under different \tFact{}s.

\begin{figure}[htbp]
\centering
\includegraphics{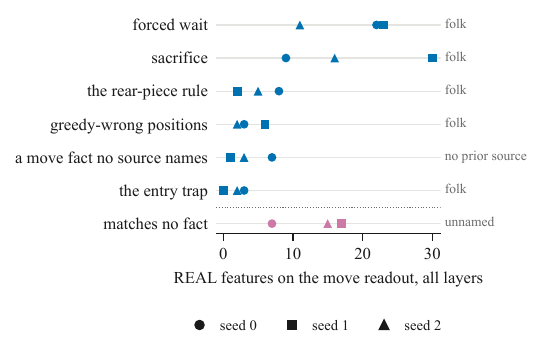}%
\caption{Which concepts. The move-side handles fall on the positions of the game's folk concepts. Per fact, the self-play agent's \tReal{} features on the move readout, summed over layers and both polarities, one marker per seed; the last row re-counts, from the rows above, the handles that track no fact better than their own random slices (a handle carries two labels: the fact assigned in causal grading, which places it in a row above, and the representation test's named or unnamed sort, which places it in the last row). Each fact carries its naming tag, folk lore or no prior source.}
\label{fig:concepts}
\end{figure}

\paragraph{The classes by readout, and the census for all four agents.}
Tables~\ref{tab:unresolved-move}, \ref{tab:unresolved-move-worlds} and~\ref{tab:unresolved-value} give the classes of the \tReal{} features by readout, and Table~\ref{tab:census-agents} gives the census, per \tFact{}, for all four agents. The \tProbe{}'s own direction is no handle either. Graded by the same D2 on the type census (\texttt{on\_type}) and on the lagging rear piece, the dense direction that decodes the \tFact{} passes at no layer and in no seed. The count is \ProbeDirPassMax{} over the strict, per-row and \tReal{} entries of both facts (\ProbeDirPassMaxLabel{}). Figure~\ref{fig:concepts} draws the self-play agent's move-side \tReal{} features per \tFact{}. A handle is a handle on the \tFact{}'s positions and never a detector of the \tFact{}. The self-play agent's move-side \tReal{} features fire on positions where their assigned \tFact{} holds with a median precision of \PrecMed{} and cover a median \RecallMed{} of the \tFact{}'s positions (seeds in order, from the D1 rows). Every move-side handle that beats all three of its own \tSlice{}s names a folk-tagged \tFact{} by its \tPurity{}. Forced wait is named by \NamedFw{} of them, sharpness by \NamedSharp{} and the type census by \NamedOffType{}, seeds in order, and the mutual stall by \NamedStall{} on the second and third seeds (Table~\ref{tab:facts} carries the tags). The named handles fall on the facts that are easiest to read: the type census and the mutual stall are properties of the board alone, computable with no table, and none of the named handles names sacrifice, the rear-piece rule or the entry trap, the strategic facts on whose positions the handles of Section~\ref{sec:concepts} fall. On those facts the network has handles that no representation test names. On forced wait, the \tFact{} with the most handles, most positions of the agent-free pool are stalls in which the mover has no advancing legal move (between \StallShareGenMin{} and \StallShareGenMax{} of the held-out forced-wait positions on the three pools; \StallShareXp{} on the \tPlayPool{}); the handles' target positions are stalls at a median share of \FwTgtStall{} by seed (\FwTgtStallXp{} on the \tPlayPool{}), and outside the stalls their \tPurity{} on forced wait falls from a median \FwMarginGraded{} to \FwMarginCond{}, so a forced-wait handle is best read as a handle on positions where the mover cannot advance. Because forced wait holds on every such position, the counts stand as counts of forced-wait positions.

\begin{table}[htbp]
\centering\footnotesize
\caption{On the \tGenPool{} \UnnamedMove{} of the self-play agent's move-side \tReal{} features and \UnnamedMoveAf{} of the auxiliary-head agent's match none of the facts in the family, a handle with no fact rather than a fact with no human name. The classes of the \tReal{} \tSae{} features on the move readout on the two pools of the large board, per agent, pool and layer; seeds in order, and a row with a single number rests on one seed. The last column counts \tReal{} features with no \tPurity{} on file, which the sort cannot place.}
\label{tab:unresolved-move}
\tablegap
\input{generated/table_unresolved_move}
\end{table}

\begin{table}[htbp]
\centering\footnotesize
\caption{The same classes on the move readout for the agents of the two rule-variant worlds; every row rests on one seed.}
\label{tab:unresolved-move-worlds}
\tablegap
\input{generated/table_unresolved_move_worlds}
\end{table}

\begin{table}[htbp]
\centering\small
\caption{The same classes on the value readout, for the three agents that have a \tReal{} feature there; every other agent has none at any layer. The defender's rows rest on one seed.}
\label{tab:unresolved-value}
\tablegap
\input{generated/table_unresolved_value}
\end{table}

\begin{table}[htbp]
\centering\footnotesize
\caption{What passes strictly is the value itself and the move facts, while no state-level fact yields more than \StateStrictMax{} strict pass on either self-play agent, and the three with the most candidates, which a \tProbe{} reads as well as the move facts, yield none on the self-play agent: decodable and used come apart, in the direction in which a probe overstates. Per \tFact{} and agent (the first seed of each agent, so every column rests on one seed). Under each agent: the candidates of every method that pass the \tStrict{} of D2 out of those resolved, then a \tProbe{}'s \tDetector{} on the \tFact{} where one was fitted. The inverted forms of the \tFact{}s are left out. For the two \tTaught{}s, the counts on the \tFact{}s that are graded on the value head (the \tStateFact{}s and the value classes) are not read as pass rates, because a value head trained on the table passes the value test trivially.}
\label{tab:census-agents}
\tablegap
\input{generated/table_census_agents}
\end{table}

%% file: generated/table_unresolved_move.tex
\setlength{\tabcolsep}{3pt}\begin{tabular}{@{}>{\raggedright\arraybackslash}p{0.186\linewidth}>{\raggedright\arraybackslash}p{0.127\linewidth}>{\raggedright\arraybackslash}p{0.049\linewidth}>{\raggedright\arraybackslash}p{0.088\linewidth}>{\raggedright\arraybackslash}p{0.078\linewidth}>{\raggedright\arraybackslash}p{0.088\linewidth}>{\raggedright\arraybackslash}p{0.068\linewidth}>{\raggedright\arraybackslash}p{0.088\linewidth}>{\raggedright\arraybackslash}p{0.098\linewidth}@{}}
\toprule
agent & pool & layer & \tReal{} & race & named & trivial & \tUnnamed{} & no purity report \\
\midrule
self-play & agent-free & L0 & 17, 19, 12 & 1, 1, 4 & 13, 15, 3 & 0, 0, 0 & 3, 3, 5 & 0, 0, 0 \\
 & agent-free & L1 & 17, 26, 12 & 6, 6, 1 & 11, 16, 7 & 0, 0, 0 & 0, 4, 4 & 0, 0, 0 \\
 & agent-free & L2 & 18, 17, 15 & 3, 3, 4 & 11, 4, 5 & 0, 0, 0 & 4, 10, 6 & 0, 0, 0 \\
\addlinespace
auxiliary-head & agent-free & L0 & 22, 23, 7 & 6, 3, 4 & 12, 18, 2 & 0, 0, 0 & 4, 2, 1 & 0, 0, 0 \\
 & agent-free & L1 & 11, 6, 21 & 2, 0, 6 & 7, 5, 13 & 0, 0, 0 & 2, 1, 2 & 0, 0, 0 \\
 & agent-free & L2 & 21, 14, 20 & 7, 7, 3 & 11, 6, 10 & 0, 0, 0 & 3, 1, 7 & 0, 0, 0 \\
\addlinespace
table-taught & agent-free & L0 & 11 & 3 & 8 & 0 & 0 & 0 \\
 & agent-free & L1 & 8 & 1 & 3 & 0 & 4 & 0 \\
 & agent-free & L2 & 1 & 0 & 0 & 0 & 1 & 0 \\
\addlinespace
curriculum-taught & agent-free & L0 & 5 & 4 & 1 & 0 & 0 & 0 \\
 & agent-free & L1 & 8, 10 & 1, 1 & 5, 4 & 0, 0 & 2, 5 & 0, 0 \\
 & agent-free & L2 & 1, 2 & 0, 0 & 0, 0 & 0, 0 & 1, 2 & 0, 0 \\
\addlinespace
table-taught & cross-play & L0 & 10 & 0 & 8 & 0 & 2 & 0 \\
 & cross-play & L1 & 5 & 2 & 2 & 0 & 1 & 0 \\
 & cross-play & L2 & 0 & 0 & 0 & 0 & 0 & 0 \\
\addlinespace
curriculum-taught & cross-play & L0 & 5 & 0 & 4 & 0 & 1 & 0 \\
 & cross-play & L1 & 11 & 4 & 3 & 0 & 4 & 0 \\
 & cross-play & L2 & 3 & 0 & 1 & 0 & 2 & 0 \\
\bottomrule
\end{tabular}

%% file: generated/table_unresolved_move_worlds.tex
\setlength{\tabcolsep}{3pt}\begin{tabular}{@{}>{\raggedright\arraybackslash}p{.26\linewidth}>{\raggedright\arraybackslash}p{.05\linewidth}>{\raggedright\arraybackslash}p{.10\linewidth}>{\raggedright\arraybackslash}p{.09\linewidth}>{\raggedright\arraybackslash}p{.10\linewidth}>{\raggedright\arraybackslash}p{.08\linewidth}>{\raggedright\arraybackslash}p{.10\linewidth}>{\raggedright\arraybackslash}p{.10\linewidth}@{}}
\toprule
world, agent & layer & \tReal{} & race & named & trivial & \tUnnamed{} & no purity report \\
\midrule
delay, self-play attacker & L0 & 133 & 0 & 62 & 35 & 19 & 17 \\
 & L1 & 39 & 0 & 14 & 7 & 9 & 9 \\
 & L2 & 49 & 0 & 11 & 18 & 10 & 10 \\
\addlinespace
delay, self-play defender & L0 & 7 & 0 & 5 & 0 & 2 & 0 \\
 & L1 & 5 & 0 & 1 & 0 & 3 & 1 \\
 & L2 & 4 & 0 & 0 & 0 & 2 & 2 \\
\addlinespace
delay, taught attacker & L0 & 98 & 0 & 24 & 16 & 41 & 17 \\
 & L1 & 49 & 0 & 14 & 8 & 21 & 6 \\
 & L2 & 74 & 0 & 16 & 13 & 33 & 12 \\
\addlinespace
delay, taught defender & L0 & 26 & 0 & 15 & 1 & 5 & 5 \\
 & L1 & 36 & 0 & 16 & 0 & 9 & 11 \\
 & L2 & 49 & 0 & 8 & 0 & 22 & 19 \\
\addlinespace
cooperative, taught & L0 & 181 & 0 & 93 & 36 & 52 & 0 \\
 & L1 & 110 & 0 & 29 & 13 & 68 & 0 \\
 & L2 & 196 & 0 & 12 & 20 & 164 & 0 \\
\bottomrule
\end{tabular}

%% file: generated/table_unresolved_value.tex
\setlength{\tabcolsep}{3pt}\begin{tabular}{@{}>{\raggedright\arraybackslash}p{.20\linewidth}>{\raggedright\arraybackslash}p{.06\linewidth}>{\raggedright\arraybackslash}p{.10\linewidth}>{\raggedright\arraybackslash}p{.10\linewidth}>{\raggedright\arraybackslash}p{.10\linewidth}>{\raggedright\arraybackslash}p{.10\linewidth}>{\raggedright\arraybackslash}p{.10\linewidth}>{\raggedright\arraybackslash}p{.10\linewidth}@{}}
\toprule
agent & layer & \tReal{} & race & named & trivial & \tUnnamed{} & no purity report \\
\midrule
self-play & L0 & 0, 2, 10 & 0, 1, 5 & 0, 1, 3 & 0, 0, 0 & 0, 0, 2 & 0, 0, 0 \\
 & L1 & 6, 7, 1 & 5, 6, 1 & 1, 1, 0 & 0, 0, 0 & 0, 0, 0 & 0, 0, 0 \\
 & L2 & 22, 78, 81 & 14, 37, 51 & 4, 17, 5 & 0, 0, 0 & 4, 24, 25 & 0, 0, 0 \\
\addlinespace
auxiliary-head & L0 & 2, 2, 0 & 1, 1, 0 & 0, 0, 0 & 0, 0, 0 & 1, 1, 0 & 0, 0, 0 \\
 & L1 & 11, 4, 13 & 9, 3, 7 & 2, 1, 1 & 0, 0, 0 & 0, 0, 5 & 0, 0, 0 \\
 & L2 & 24, 24, 70 & 16, 17, 38 & 6, 4, 19 & 0, 0, 0 & 2, 3, 13 & 0, 0, 0 \\
\addlinespace
delay, self-play defender & L0 & 6 & 0 & 0 & 1 & 3 & 2 \\
 & L1 & 12 & 0 & 2 & 1 & 6 & 3 \\
 & L2 & 3 & 0 & 2 & 0 & 1 & 0 \\
\bottomrule
\end{tabular}

%% file: generated/table_census_agents.tex
\setlength{\tabcolsep}{3pt}\begin{tabular}{@{}>{\raggedright\arraybackslash}p{0.280\linewidth}>{\raggedright\arraybackslash}p{0.087\linewidth}>{\raggedright\arraybackslash}p{0.058\linewidth}>{\raggedright\arraybackslash}p{0.087\linewidth}>{\raggedright\arraybackslash}p{0.058\linewidth}>{\raggedright\arraybackslash}p{0.087\linewidth}>{\raggedright\arraybackslash}p{0.058\linewidth}>{\raggedright\arraybackslash}p{0.097\linewidth}>{\raggedright\arraybackslash}p{0.058\linewidth}@{}}
\toprule
fact & self-play & probe & auxiliary-head & probe & table-taught & probe & curriculum-taught & probe \\
\midrule
{\ttfamily boost\_\allowbreak{}k2} & 0 of 15 & 0.662 & 0 of 13 & 0.668 & 0 of 72 & 0.734 & 0 of 32 & 0.714 \\
{\ttfamily borrowed\_\allowbreak{}d2} & 0 of 0 & 0.684 & 0 of 1 & 0.682 & 0 of 0 & 0.722 & 0 of 0 & 0.707 \\
{\ttfamily breakable\_\allowbreak{}d2} & 0 of 0 & 0.658 & 0 of 0 & 0.657 & 0 of 1 & 0.698 & 0 of 0 & 0.686 \\
{\ttfamily denial\_\allowbreak{}d1} & 0 of 50 & 0.746 & 0 of 40 & 0.741 & 0 of 29 & 0.761 & 0 of 9 & 0.758 \\
{\ttfamily forced\_\allowbreak{}wait} & 256 of 1{,}202 & 0.832 & 146 of 1{,}147 & 0.835 & 7 of 303 & 0.857 & 4 of 250 & 0.852 \\
{\ttfamily forfeitable\_\allowbreak{}draw} & 1 of 5 & 0.753 & 1 of 4 & 0.736 & 2 of 13 & 0.853 & 0 of 3 & 0.809 \\
{\ttfamily greedy\_\allowbreak{}wrong} & 16 of 43 & 0.756 & 9 of 44 & 0.740 & 5 of 36 & 0.852 & 4 of 26 & 0.838 \\
{\ttfamily jump\_\allowbreak{}asym\_\allowbreak{}a2} & 0 of 45 & 0.713 & 0 of 33 & 0.702 & 0 of 50 & 0.762 & 0 of 28 & 0.737 \\
{\ttfamily long\_\allowbreak{}reach\_\allowbreak{}j3} & 0 of 5 & 0.695 & 0 of 9 & 0.694 & 1 of 62 & 0.733 & 0 of 17 & 0.718 \\
{\ttfamily mover\_\allowbreak{}loses} & 0 of 0 & 0.919 & 0 of 0 & 0.910 & 0 of 0 & 0.962 & 0 of 0 & 0.957 \\
{\ttfamily mover\_\allowbreak{}wins} & 262 of 2{,}769 & 0.920 & 352 of 2{,}202 & 0.910 & 32 of 394 & 0.962 & 34 of 722 & 0.957 \\
{\ttfamily nd\_\allowbreak{}blunder} & 61 of 228 & 0.760 & 49 of 190 & 0.745 & 4 of 91 & 0.837 & 2 of 33 & 0.824 \\
{\ttfamily off\_\allowbreak{}type\_\allowbreak{}2plus} & 1 of 65 & 0.822 & 1 of 114 & 0.826 & 0 of 35 & 0.883 & 0 of 6 & 0.877 \\
{\ttfamily on\_\allowbreak{}type} & 0 of 278 & 0.827 & 1 of 251 & 0.824 & 0 of 53 & 0.871 & 0 of 27 & 0.868 \\
{\ttfamily only\_\allowbreak{}move} & 0 of 8 & 0.745 & 2 of 6 & 0.729 & 2 of 59 & 0.867 & 0 of 34 & 0.848 \\
{\ttfamily premature\_\allowbreak{}entry\_\allowbreak{}trap} & 34 of 135 & 0.754 & 16 of 144 & 0.739 & 4 of 59 & 0.849 & 3 of 44 & 0.836 \\
{\ttfamily sacrifice} & 21 of 162 & 0.834 & 21 of 159 & 0.837 & 10 of 141 & 0.867 & 5 of 140 & 0.860 \\
{\ttfamily sharpness\_\allowbreak{}m70} & 0 of 68 & 0.778 & 0 of 71 & 0.758 & 0 of 162 & 0.901 & 0 of 142 & 0.885 \\
{\ttfamily straggler\_\allowbreak{}critical} & 28 of 94 & 0.738 & 12 of 128 & 0.723 & 10 of 246 & 0.860 & 3 of 165 & 0.842 \\
{\ttfamily straggler\_\allowbreak{}s5} & 0 of 257 & 0.842 & 1 of 258 & 0.843 & 1 of 54 & 0.889 & 0 of 42 & 0.871 \\
\bottomrule
\end{tabular}

%% file: appendix/crossplay_exam.tex
\paragraph{What it measures.}
The \defterm{\tExam{}} tests whether an agent's grading changes when the positions are ones that the graded agents actually play. Each arm at its first seed is graded twice with the same network, the same recipe for the dictionary and the same grader, once on its \tGenPool{} and once on the \tPlayPool{}. The positions of the arm's own games are read beside. Its number is a difference between the two gradings on the same \tFact{}, read next to a control that separates ``the \tFact{} became rarer'' from ``the reads moved''.

\paragraph{Procedure.}
The \tPlayPool{} is built once. The \SetExamNets{} graded networks play every unordered pair (\SetExamPairs{} pairs) from shared random openings, twice with colours swapped, under the stochastic play of the training recipe. Every position of every game is kept, duplicates are removed, and the pool is sized to the \tGenPool{}. Each position records which networks visited it, the split is again by game, and the parametric \tFact{}s keep the parameters chosen on the \tGenPool{}, so a \tFact{} means the same thing on both pools and only its base rate moves. The grader then runs unchanged, with a dictionary extracted per agent on the \tPlayPool{}'s own activations. Three quantities are added to every row without touching its numbers. The first is the \tFact{}'s base rate on both pools, with the label \textsc{not comparable} when the two differ by more than a factor of \SetNcRatio{}; a pair under that label is printed and never differenced. The second is a rate-matched reference, in which the row is scored again on a subsample of whole games thinned until the \tFact{}'s rate matches the \tGenPool{}'s, provided at least \SetRefFloor{} firings remain. The third is the same detection numbers on the arm's own positions.

\paragraph{Controls.}
Grading the same network with the same grader on a different pool rules out a change of instrument as the source of a difference. The rate-matched reference rules out rarity as the whole story. The label rules out reading a difference on a \tFact{} whose base rate moved severalfold. Dropping test-side positions that lie in an \tGenPool{}'s training half rules out scoring a position that a \tTaught{} was trained on. For a \tProbe{} the two gradings are compared on the probe's own \tFact{}, because the \tFact{} assigned in causal grading can differ between pools.

\paragraph{What it cannot distinguish.}
Blind spots shared by all the networks are invisible on the \tPlayPool{} by construction; the exam cannot find a concept that every network lacks. An arm's own positions are its play against these particular opponents and are no sample of its play in general. The rate-matched reference removes rarity and leaves in place any drift in the mix of value classes; a reference matched on value class and a control using a sibling arm's positions were designed and not built. \CapTerm{\tCvec}s form a list that depends on the pool and are compared as distributions, never one by one. On the arm's own positions too few of the pool's pairs remain for D2 and D3, so that column reports detection only. The difference between pools carries no error term, because the standard error was stored on one side only; Table~\ref{tab:exam-shift}'s differences are therefore read as sizes without a test. The positions a \tSelfPlay{} meets on the \tPlayPool{} overlap its own training distribution by an amount we did not size, so for the self-play arms the \tPlayPool{} is less fresh a test than it is for the \tTaught{}s.

\paragraph{Base rates and the probe's shift.}
Table~\ref{tab:exam-rates} gives every \tFact{}'s base rate on the two pools and Table~\ref{tab:exam-shift} the shift of a \tProbe{}'s score between them. The self-play agent's move-side handles change their facts between the pools while their total holds (Section~\ref{sec:travels}). On the \tPlayPool{}, where stalls are rare, its forced-wait handles number \XuFwHandles{} against \FwHandles{} by seed on the agent-free pool, while the rear-piece rule holds \XuRearHandles{}, greedy-wrong positions \XuGwHandles{}, the unnamed move fact \XuNdHandles{}, the entry trap \XuTrapHandles{} and sacrifice \XuSacHandles{} (one seed). On the comparable \tFact{}s a probe's score typically moves by \ProbeShiftTypical{} between the pools, and at the extremes by \ProbeShiftMin{} and \ProbeShiftMax{} (\ProbeShiftMinLabel{}). In chess, concept recognition falls by a tenth to a fifth when randomised starts remove opening theory \citep{lomasov2025chess}; that axis is memorisation, ours is which concepts a pool holds enough positions of to grade.%

\begin{table}[htbp]
\centering\small
\caption{The folk concepts are rarer on the positions the agents actually play than on the agent-free pool. Base rates of the \tFact{}s on the held-out halves of the two pools (one seed), their ratio, and whether the \tFact{} is compared across the pools. A \tFact{} whose ratio leaves the band of Section~\ref{sec:protocol} is labelled not comparable, and its reads are never differenced.}
\label{tab:exam-rates}
\tablegap
\input{generated/table_exam_rates}
\end{table}

\begin{table}[htbp]
\centering\small
\caption{A \tProbe{}'s \tDetector{} on the \tPlayPool{} minus its score on the \tGenPool{}, per \tFact{} and layer, for the two \tTaught{}s (one seed each; no such difference exists for a self-play agent). The differences carry no error term; n.c.\ marks a \tFact{} that is not comparable across the pools, whose difference is never taken.}
\label{tab:exam-shift}
\tablegap
\input{generated/table_exam_shift}
\end{table}

%% file: generated/table_exam_rates.tex
\begin{tabular}{@{}lllll@{}}
\toprule
fact & agent-free pool & cross-play pool & ratio & compared across the pools \\
\midrule
{\ttfamily boost\_\allowbreak{}k2} & 3.13\% & 1.87\% & 0.60 & yes \\
{\ttfamily borrowed\_\allowbreak{}d2} & 3.03\% & 1.57\% & 0.52 & yes \\
{\ttfamily breakable\_\allowbreak{}d2} & 2.58\% & 1.39\% & 0.54 & yes \\
{\ttfamily denial\_\allowbreak{}d1} & 13.8\% & 9.12\% & 0.66 & yes \\
{\ttfamily draw} & 0.175\% & 0.238\% & 1.36 & yes \\
{\ttfamily forced\_\allowbreak{}wait} & 8.84\% & 4.06\% & 0.46 & not comparable \\
{\ttfamily forfeitable\_\allowbreak{}draw} & 0.175\% & 0.238\% & 1.36 & yes \\
{\ttfamily greedy\_\allowbreak{}wrong} & 2.55\% & 2.37\% & 0.93 & yes \\
{\ttfamily jump\_\allowbreak{}asym\_\allowbreak{}a2} & 0.940\% & 0.415\% & 0.44 & not comparable \\
{\ttfamily long\_\allowbreak{}reach\_\allowbreak{}j3} & 2.77\% & 1.24\% & 0.45 & not comparable \\
{\ttfamily mover\_\allowbreak{}loses} & 43.8\% & 48.4\% & 1.10 & yes \\
{\ttfamily mover\_\allowbreak{}wins} & 56.0\% & 51.4\% & 0.92 & yes \\
{\ttfamily mutual\_\allowbreak{}stall} & 7.80\% & 0.850\% & 0.11 & not comparable \\
{\ttfamily nd\_\allowbreak{}blunder} & 11.1\% & 10.9\% & 0.98 & yes \\
{\ttfamily off\_\allowbreak{}type\_\allowbreak{}2plus} & 60.6\% & 61.2\% & 1.01 & yes \\
{\ttfamily on\_\allowbreak{}type} & 5.22\% & 4.51\% & 0.86 & yes \\
{\ttfamily only\_\allowbreak{}move} & 3.37\% & 4.20\% & 1.24 & yes \\
{\ttfamily premature\_\allowbreak{}entry\_\allowbreak{}trap} & 4.12\% & 4.00\% & 0.97 & yes \\
{\ttfamily pseudo\_\allowbreak{}dead} & 4.32\% & 0.168\% & 0.04 & not comparable \\
{\ttfamily sacrifice} & 0.702\% & 0.186\% & 0.26 & not comparable \\
{\ttfamily sharpness\_\allowbreak{}m70} & 13.1\% & 15.8\% & 1.20 & yes \\
{\ttfamily straggler\_\allowbreak{}critical} & 2.33\% & 2.49\% & 1.07 & yes \\
{\ttfamily straggler\_\allowbreak{}s5} & 9.22\% & 5.19\% & 0.56 & yes \\
\bottomrule
\end{tabular}

%% file: generated/table_exam_shift.tex
\setlength{\tabcolsep}{3pt}\begin{tabular}{@{}>{\raggedright\arraybackslash}p{.24\linewidth}>{\raggedright\arraybackslash}p{.12\linewidth}>{\raggedright\arraybackslash}p{.09\linewidth}>{\raggedright\arraybackslash}p{.09\linewidth}>{\raggedright\arraybackslash}p{.16\linewidth}>{\raggedright\arraybackslash}p{.09\linewidth}>{\raggedright\arraybackslash}p{.09\linewidth}@{}}
\toprule
fact & table-taught L0 & L1 & L2 & curriculum-taught L0 & L1 & L2 \\
\midrule
{\ttfamily boost\_\allowbreak{}k2} & $-$0.017 & $-$0.029 & $-$0.028 & $-$0.029 & $-$0.029 & $-$0.024 \\
{\ttfamily borrowed\_\allowbreak{}d2} & $-$0.012 & $-$0.022 & $-$0.025 & $-$0.015 & $-$0.026 & $-$0.018 \\
{\ttfamily breakable\_\allowbreak{}d2} & 0.013 & 0.004 & 0.004 & 0.010 & 0.001 & 0.007 \\
{\ttfamily denial\_\allowbreak{}d1} & 0.024 & 0.023 & 0.024 & 0.022 & 0.022 & 0.021 \\
{\ttfamily forced\_\allowbreak{}wait} & n.c. & n.c. & n.c. & n.c. & n.c. & n.c. \\
{\ttfamily forfeitable\_\allowbreak{}draw} & $-$0.015 & $-$0.011 & $-$0.011 & 0.018 & 0.150 & 0.149 \\
{\ttfamily greedy\_\allowbreak{}wrong} & 0.013 & 0.001 & $-$0.002 & 0.009 & 0.003 & 0.005 \\
{\ttfamily jump\_\allowbreak{}asym\_\allowbreak{}a2} & n.c. & n.c. & n.c. & n.c. & n.c. & n.c. \\
{\ttfamily long\_\allowbreak{}reach\_\allowbreak{}j3} & n.c. & n.c. & n.c. & n.c. & n.c. & n.c. \\
{\ttfamily mover\_\allowbreak{}loses} & $-$0.010 & $-$0.012 & $-$0.014 & $-$0.010 & $-$0.012 & $-$0.013 \\
{\ttfamily mover\_\allowbreak{}wins} & $-$0.010 & $-$0.012 & $-$0.013 & $-$0.010 & $-$0.012 & $-$0.013 \\
{\ttfamily nd\_\allowbreak{}blunder} & 0.025 & 0.020 & 0.016 & 0.023 & 0.022 & 0.026 \\
{\ttfamily off\_\allowbreak{}type\_\allowbreak{}2plus} & 0.030 & 0.033 & 0.019 & 0.034 & 0.029 & 0.018 \\
{\ttfamily on\_\allowbreak{}type} & 0.033 & 0.033 & 0.023 & 0.040 & 0.033 & 0.027 \\
{\ttfamily only\_\allowbreak{}move} & $-$0.012 & $-$0.010 & $-$0.012 & $-$0.013 & $-$0.005 & 0.004 \\
{\ttfamily premature\_\allowbreak{}entry\_\allowbreak{}trap} & $-$0.006 & $-$0.012 & $-$0.013 & $-$0.008 & $-$0.005 & 0.005 \\
{\ttfamily sacrifice} & n.c. & n.c. & n.c. & n.c. & n.c. & n.c. \\
{\ttfamily sharpness\_\allowbreak{}m70} & $-$0.002 & $-$0.007 & $-$0.006 & 0.003 & $-$0.002 & 0.005 \\
{\ttfamily straggler\_\allowbreak{}critical} & $-$0.013 & $-$0.019 & $-$0.021 & $-$0.017 & $-$0.012 & $-$0.006 \\
{\ttfamily straggler\_\allowbreak{}s5} & $-$0.037 & $-$0.061 & $-$0.038 & $-$0.038 & $-$0.046 & $-$0.049 \\
\bottomrule
\end{tabular}

%% file: appendix/shortcut_pass_and_erasure.tex
\paragraph{What it measures.}
D2 and D3 test whether a feature for a \tFact{} moves play. The \defterm{\tShortcut{}} measures the network itself. On positions where every distance-greedy move gives away the solved value (the \tFact{} \texttt{greedy\_wrong}), it records whether the network plays a greedy move and whether its value head prices the position as if greedy play were fine. Two probe-side reads accompany it. The erasure tests whether what the pass measures sits in one linear direction at a layer, and the probe gap tests whether a nonlinear probe reads a \tFact{} better than a linear one.

\paragraph{Procedure.}
The fall-for share is the share of held-out \tScoring{} with \texttt{greedy\_wrong} on which the network's chosen move is a greedy move. It is read beside the same share on \defterm{\tLookAlike{}}: within every stratum of solved value class and \tCell{}, as many positions as there are \texttt{greedy\_wrong} ones, drawn from positions where greedy play is not wrong. The discrimination is the matched difference, each position's indicator minus the reference share of its stratum. The value difference is the value head at a \texttt{greedy\_wrong} position minus the mean value head of its stratum's other positions. The same statistic on \tLookAlike{} is zero by construction, and its scatter over \SetFakeDraws{} draws is the band in whose standard deviations the real statistic is quoted. For the erasure, the held-out \tScoring{} are split by game. On one half a rank-one \tLeace{} erasure \citep{belrose2023leace} of \texttt{greedy\_wrong} is fitted on a population balanced within every stratum, together with the same fit on a look-alike label and \SetRandErase{} random directions. On the other half the fall-for share and the value difference are read after each erasure, along with the same reads on matched positions without the \tFact{}. A linear probe and a one-hidden-layer probe are also read there before and after each erasure. A nonlinear residue is claimed only if the one-hidden-layer probe on the erased activations beats the same probe on the raw board by \SetResidueSE{} standard errors. For the probe gap, the width of the one-hidden-layer probe is chosen from $\{\SetWidths\}$ by selectivity. A gap counts only if, after \SetGapSE{} bootstrap standard errors over \SetBoot{} resamples by game are subtracted, it still exceeds both the gap on a label permuted within \tCell{}s and the gap on the raw board.

\paragraph{Controls.}
\CapTerm{\tLookAlike} rule out the network's plain rate of greedy play as the explanation of the fall-for share, and the band rules out reading one draw's scatter as the reference. Balancing the fit within strata rules out an erased direction that carries distance. The look-alike and random erasures rule out an effect of erasing any rank-one direction, and the matched positions rule out an erasure that moves every position alike. The raw-board probes rule out claiming the board's own nonlinear structure as the network's.

\paragraph{What it cannot distinguish.}
The pass measures one shortcut on one \tFact{}, and a network that avoids greedy play there for another reason reads the same. The band measures the scatter of the reference and cannot measure a systematic difference between the \tFact{}'s positions and their look-alikes beyond value class and \tCell{}. An erased direction is no located circuit, and a residue that survives says only that the discrimination is not linear of rank one at that layer. Whether a residue is claimed depends on the raw-board bar, whose own noise rate we did not measure. The probe gap was run on one \tTaught{} at two layers, is exploratory, and has a synthetic positive control only.

\paragraph{The pass and the erasure on the four networks.}
Table~\ref{tab:greedy-rule} gives the pass for the four networks and Table~\ref{tab:erasure} the outcome of the erasure. On a population balanced on value class and \tCell{}, a \tProbe{} reads the trap fact from the self-play agent's layers at \GwLinearLz{} to \GwLinearLt{} (standard error \GwLinearSe{}). The raw board reads \GwBoardLinear{} to a linear reader and \GwBoardMlp{} to a small non-linear one. The erasure tests whether that discrimination sits in one linear direction, and it does not. At the first layer it takes a linear reader from \GwLinearLz{} to \ErasedLinearLz{}, while a small non-linear reader still reads \ErasedMlpLz{} (\GwLinearLzLabel{}).
The value belief behaves differently. At the first layer the same rank-one erasure takes the \tTaught{}s' value gap to \tLookAlike{} from \EraseGapToldLz{} and \EraseGapSchoolLz{} to \EraseGapToldLzAfter{} and \EraseGapSchoolLzAfter{}, two thirds of it, at a cost of \EraseCostToldLz{} and \EraseCostSchoolLz{} in value-keeping play, and moves the two self-play agents' gaps less. The same erasure fitted to a \tFake{} label leaves the taught gaps at \EraseFakeToldLz{} and \EraseFakeSchoolLz{} (Table~\ref{tab:erasure}; \EraseGapToldLzLabel{} each). So the play-side discrimination does not sit in one linear direction, while most of the \tTaught{}s' under-pricing is removed by one linear cut. The cut is not the belief's alone. It changes the chosen move on \EraseMoveToldLz{} and \EraseMoveSchoolLz{} of ordinary matched positions, and the value of ordinary positions after it was not read.

\begin{table}[htbp]
\centering\footnotesize
\caption{No network holds the greedy rule of thumb. Every value head, the \tTaught{}s' included, under-prices the positions where greedy play fails. The \tShortcut{} on the four networks (one seed each), on the held-out \tScoring{} where every distance-greedy move gives away the solved value. Then, in order: how often the network plays a greedy move there, and on \tLookAlike{}; the matched difference; the value head's estimate there minus its estimate on \tLookAlike{}, and minus the table's value; and the same value difference under a \tFake{} label of the same density. The matched columns rest on the \GwRows{} positions whose stratum holds a look-alike.}
\label{tab:greedy-rule}
\tablegap
\input{generated/table_greedy_rule}
\end{table}

\begin{table}[htbp]
\centering\footnotesize
\caption{The discrimination of the trap \tFact{} does not sit in one linear direction. The rank-one erasure, per network and layer (one seed each): a linear reader's balanced accuracy before and after the erasure; a small non-linear reader's after it; the standard error of a read; the value gap to \tLookAlike{} before and after; the share of matched ordinary positions on which the erasure changes the chosen move; and its cost in value-keeping play.}
\label{tab:erasure}
\tablegap
\input{generated/table_erasure}
\end{table}

%% file: generated/table_greedy_rule.tex
\setlength{\tabcolsep}{3pt}\begin{tabular}{@{}>{\raggedright\arraybackslash}p{.17\linewidth}>{\raggedright\arraybackslash}p{.09\linewidth}>{\raggedright\arraybackslash}p{.10\linewidth}>{\raggedright\arraybackslash}p{.10\linewidth}>{\raggedright\arraybackslash}p{.10\linewidth}>{\raggedright\arraybackslash}p{.11\linewidth}>{\raggedright\arraybackslash}p{.10\linewidth}>{\raggedright\arraybackslash}p{.10\linewidth}@{}}
\toprule
agent & positions & plays a greedy move & on \tLookAlike{} & matched difference & value against \tLookAlike{} & value against the table & value, \tFake{} label \\
\midrule
self-play & 94{,}185 & 16.3\% & 50.2\% & $-$0.339 & $-$0.344 & $-$0.778 & 0.0004 \\
auxiliary-head & 94{,}185 & 17.0\% & 47.1\% & $-$0.300 & $-$0.315 & $-$0.869 & 0.0012 \\
table-taught & 94{,}185 & 11.3\% & 54.1\% & $-$0.427 & $-$0.238 & $-$0.364 & $-$0.0005 \\
curriculum-taught & 94{,}185 & 14.0\% & 59.7\% & $-$0.457 & $-$0.259 & $-$0.401 & $-$0.0014 \\
\bottomrule
\end{tabular}

%% file: generated/table_erasure.tex
\setlength{\tabcolsep}{3pt}\begin{tabular}{@{}>{\raggedright\arraybackslash}p{0.119\linewidth}>{\raggedright\arraybackslash}p{0.046\linewidth}>{\raggedright\arraybackslash}p{0.078\linewidth}>{\raggedright\arraybackslash}p{0.078\linewidth}>{\raggedright\arraybackslash}p{0.078\linewidth}>{\raggedright\arraybackslash}p{0.064\linewidth}>{\raggedright\arraybackslash}p{0.078\linewidth}>{\raggedright\arraybackslash}p{0.078\linewidth}>{\raggedright\arraybackslash}p{0.119\linewidth}>{\raggedright\arraybackslash}p{0.119\linewidth}@{}}
\toprule
agent & layer & linear read before & after the erasure & small network after & SE of a read & value gap before & value gap after & move changed on matched rows & cost in value-keeping play \\
\midrule
self-play & L0 & 0.698 & 0.522 & 0.695 & 0.0016 & $-$0.345 & $-$0.236 & 13.2\% & 0.040 \\
 & L1 & 0.697 & 0.520 & 0.693 & 0.0016 & $-$0.345 & $-$0.227 & 20.0\% & 0.049 \\
 & L2 & 0.690 & 0.511 & 0.688 & 0.0016 & $-$0.345 & 0.014 & 55.3\% & 0.207 \\
\addlinespace
auxiliary-head & L0 & 0.700 & 0.509 & 0.688 & 0.0016 & $-$0.315 & $-$0.241 & 15.6\% & 0.052 \\
 & L1 & 0.699 & 0.512 & 0.683 & 0.0016 & $-$0.315 & $-$0.247 & 16.3\% & 0.054 \\
 & L2 & 0.694 & 0.512 & 0.680 & 0.0016 & $-$0.315 & 0.009 & 59.3\% & 0.209 \\
\addlinespace
table-taught & L0 & 0.740 & 0.507 & 0.750 & 0.0016 & $-$0.239 & $-$0.077 & 45.7\% & 0.042 \\
 & L1 & 0.746 & 0.511 & 0.753 & 0.0016 & $-$0.239 & $-$0.148 & 45.1\% & 0.049 \\
 & L2 & 0.753 & 0.523 & 0.751 & 0.0016 & $-$0.239 & $-$0.057 & 70.7\% & 0.274 \\
\addlinespace
curriculum-taught & L0 & 0.732 & 0.507 & 0.747 & 0.0016 & $-$0.263 & $-$0.074 & 34.6\% & 0.025 \\
 & L1 & 0.742 & 0.526 & 0.742 & 0.0016 & $-$0.263 & $-$0.119 & 34.0\% & 0.004 \\
 & L2 & 0.740 & 0.524 & 0.744 & 0.0016 & $-$0.263 & $-$0.059 & 76.8\% & 0.368 \\
\bottomrule
\end{tabular}

%% file: appendix/depth_pass.tex
\paragraph{What it measures.}
The \tTable{} says who wins from a position and is silent on how soon. The \defterm{\tDepth{}} of a position is the exact number of plies of best play until the game is decided. We compute it for every position whose depth is at most \SetDepthK{} and give all deeper positions, the whole draw region included, a single label. Eleven depth \tFact{}s follow. They are a win or a loss within $k$ plies for $k \in \{\SetDepthRungs\}$, a win or a loss that lies deeper than the horizon, a fork, and the split of one strategic \tFact{} by whether its win is near or far.

\paragraph{Procedure.}
Depth comes from a retrograde solve in synchronised levels, in which each sweep reads only the labels of the sweep before, so a state labelled at sweep $p$ has depth exactly $p$. The usual solver, which chains labels within a pass, does not guarantee this. Predecessors are enumerated exactly, a candidate predecessor being accepted only if the forward move generator produces the move. Whenever depths are attached to a pool, every labelled position's parity is checked against the \tTable{}, where an odd depth must be a win for the mover and an even depth a loss. Depth counts plies to the end of the game under best play, so a lost position has an even depth, and a loss within one ply holds exactly on finished games, where the side to move has already lost. The depth \tFact{}s then join the \tFamily{} and are scored by D1 like any other \tFact{}. Our read of them tests whether any latent is better described by a depth \tFact{} than by the \tFact{} it was assigned before. A latent scores best on a depth \tFact{}, nominally, when its best \tDetector{} on a depth \tFact{} exceeds its best score on the base \tFact{}s; it counts as a depth detector when that score also exceeds the best score of its \tFake{} and the distance-only reference for that depth \tFact{}, the two bars that do the work. Detectors are counted over all latents of a layer and again over the \tReal{} latents.

\paragraph{Controls.}
A dense reference solve agrees with the sweeps at every state of three small boards. The parity check and a least-fixpoint check on sampled states guard the depths used at full size. The three bars rule out a switch that is trivial, since the latent must beat its own previous best, what its density and distance profile earn, and what distance alone predicts.

\paragraph{What it cannot distinguish.}
Depth is exact only inside the horizon, so the depth \tFact{}s separate ``soon'' from ``not soon'' and cannot tell a depth of nine from a depth of thirty. They are highly predictable from distance alone, so a latent can read them well without reading depth, which is why the distance bar binds. No causal test was run on the depth \tFact{}s; a depth detector is a claim about detection and no more. The read covers the first seed of two agents. The fork is one definition among several.

\paragraph{The depth read in numbers.}
Table~\ref{tab:depth-read} gives the read and Table~\ref{tab:depth-distance} shows how far the two distances alone predict each depth \tFact{}.

\begin{table}[htbp]
\centering\footnotesize
\caption{With the bars in force at most \DepthDetMax{} of a layer's \DepthFeatMin{} to \DepthFeatMax{} features are depth detectors, and none of the \tReal{} features is. The depth read on the first seed of two agents (one seed each): the \tSae{} features graded; those that score best on a depth \tFact{} by any margin, with their share and median margin; those that remain depth detectors under the three bars; the \tReal{} features; and the depth detectors among them.}
\label{tab:depth-read}
\tablegap
\input{generated/table_depth_read}
\end{table}

\begin{table}[htbp]
\centering\small
\caption{Balanced accuracy of the two distances to goal alone on each depth \tFact{} (the pool of one seed).}
\label{tab:depth-distance}
\tablegap
\input{generated/table_depth_distance}
\end{table}

%% file: generated/table_depth_read.tex
\setlength{\tabcolsep}{3pt}\begin{tabular}{@{}>{\raggedright\arraybackslash}p{.12\linewidth}>{\raggedright\arraybackslash}p{.05\linewidth}>{\raggedright\arraybackslash}p{.08\linewidth}>{\raggedright\arraybackslash}p{.10\linewidth}>{\raggedright\arraybackslash}p{.07\linewidth}>{\raggedright\arraybackslash}p{.09\linewidth}>{\raggedright\arraybackslash}p{.09\linewidth}>{\raggedright\arraybackslash}p{.07\linewidth}>{\raggedright\arraybackslash}p{.12\linewidth}@{}}
\toprule
agent & layer & features & best on a depth fact & share & median margin & detectors & \tReal{} & detectors among \tReal{} \\
\midrule
self-play & L0 & 3{,}043 & 1{,}076 & 35.4\% & 0.0011 & 1 & 17 & 0 \\
 & L1 & 3{,}023 & 1{,}055 & 34.9\% & 0.0010 & 1 & 23 & 0 \\
 & L2 & 2{,}648 & 970 & 36.6\% & 0.0013 & 1 & 40 & 0 \\
\addlinespace
table-taught & L0 & 778 & 291 & 37.4\% & 0.0020 & 0 & 11 & 0 \\
 & L1 & 908 & 336 & 37.0\% & 0.0026 & 1 & 8 & 0 \\
 & L2 & 2{,}572 & 886 & 34.4\% & 0.0024 & 2 & 1 & 0 \\
\bottomrule
\end{tabular}

%% file: generated/table_depth_distance.tex
\begin{tabular}{@{}ll@{}}
\toprule
depth fact & balanced accuracy from the two distances alone \\
\midrule
{\ttfamily dual\_\allowbreak{}threat} & 0.952 \\
{\ttfamily lose\_\allowbreak{}deeper\_\allowbreak{}7} & 0.862 \\
{\ttfamily lose\_\allowbreak{}in\_\allowbreak{}1} & 0.957 \\
{\ttfamily lose\_\allowbreak{}in\_\allowbreak{}3} & 0.978 \\
{\ttfamily lose\_\allowbreak{}in\_\allowbreak{}5} & 0.986 \\
{\ttfamily sacrifice\_\allowbreak{}deep} & 0.780 \\
{\ttfamily sacrifice\_\allowbreak{}soon} & 0.957 \\
{\ttfamily win\_\allowbreak{}deeper\_\allowbreak{}7} & 0.857 \\
{\ttfamily win\_\allowbreak{}in\_\allowbreak{}1} & 0.870 \\
{\ttfamily win\_\allowbreak{}in\_\allowbreak{}3} & 0.903 \\
{\ttfamily win\_\allowbreak{}in\_\allowbreak{}5} & 0.928 \\
\bottomrule
\end{tabular}

%% file: appendix/world_adapter.tex
\paragraph{What it measures.}
A world is the $5{\times}5$ board under a changed rule, with its own exact table. In the \defterm{\tDelay{}} an attacker races to fill its goal while a defender with \SetKd{} pieces, barred from the goal, delays it; the table gives the number of plies to arrival under best play by both. In the \defterm{\tCoop{}} both sides cooperate to swap camps, and the table gives the length of the shortest joint plan. On a world we read the agent's play first: whether its move is an \defterm{\tOnSchedule{}}, one whose successor's value is exactly one less than the position's, so that the position stays on the shortest schedule the table gives; for each \tFact{} we report how often an agent's chosen move is on schedule on the positions where the \tFact{} holds.

\paragraph{Procedure.}
That share is reported for four agents on identical positions. They are the world's own \tSelfPlay{} and the base control, a \tSelfPlay{} of the unmodified game whose choice is restricted to the moves legal in the world. A \tTaught{} trained on the world's table serves as a ceiling, and a random legal mover as a floor. The instruments of the $6{\times}6$ board are carried over unchanged with the world's objects substituted, so that the on-schedule moves take the place of the value-keeping moves, and the hidden-deadline target of Appendix~\ref{app:tables} takes the place of the value order. Because a $5{\times}5$ pool is smaller, a \tCandidate{} needs \SetWorldPairs{} pairs to be graded, and the firing floor is a share \SetFireDensity{} of the held-out \tScoring{}. One network plays both roles of the \tDelay{} and receives a role plane and a plane for elapsed plies as extra input. Its results are therefore graded once per role. One dictionary is trained on all positions, and everything is scored on one role's positions, where the role plane is constant. A band of \SetNoiseDraws{} random directions per layer measures what a \tFact{} label earns by chance on a pool of this size; a sparse latent cannot reach that band, so the \tPurity{} carries the numbers for sparse rows.

\paragraph{Controls.}
The base control rules out crediting the world's rule with behaviour that the unmodified game already induces, so the claim for a world is the difference between the world's agent and the base control on the same positions. Grading per role rules out the role plane as a free detector of the \tFact{}s of one role. Positions from which the base control started its training games are dropped from every agent's \tScoring{}.

\paragraph{What it cannot distinguish.}
Every position is graded with the elapsed-ply input at zero, a single clock value, so behaviour later in a game is not measured. The unmodified game has no role like the defender's; on the defender's rows the base control plays a role it never met in training, and it is undefined on positions that are illegal in the unmodified game. No positive control exists for the move readout on the worlds; a pass count near zero there is a reading and no failure. The world \tFact{}s are predictable from the race to a fair degree, so a feature can read them without reading the rule. The two role gradings share one dictionary and are not independent samples. Each world agent has one seed.

\paragraph{Behaviour per fact, and the worlds in numbers.}
Tables~\ref{tab:world-selfplay} and~\ref{tab:world-taught} give the behavioural readout per \tFact{}, and Table~\ref{tab:world-description} describes the two worlds. The two facts the rules themselves define are a greedy move that walks into a position the defender can hold for ever (\texttt{att\_greedy\_inf}) and a defender's move that raises the attacker's distance with the defender's pieces as fixed obstacles, a wall (\texttt{wall\_move}); Table~\ref{tab:facts} defines every fact of the worlds.
On ten of the eleven fact rows of the two roles the world's own agent plays on schedule more often than the base-rules agent on the same positions; the exception is the attacker's \tFact{} that some on-schedule move forfeits the base value, \BehSomeWorld{} against \BehSomeBase{}. The attacker's largest shift is on a \tFact{} the rule itself defines, \BehGiWorld{} against \BehGiBase{} where a greedy move walks into a permanent block. On the defender the wall, which the rule also defines, gains \BehWallWorld{} against \BehWallBase{}, and denial, a \tFact{} inherited from the base game, gains more, \BehDenialWorld{} against \BehDenialBase{}. The self-play defender sits at \BehDefWorld{}, between a random mover's \BehDefRandom{} and the taught network's \BehDefTaught{} (\BehGiWorldLabel{}).
Table~\ref{tab:world-description} also holds one board of another shape. Before the four-by-eight board was solved we fixed a threshold of \ShapeThreshold{}, from the trend of the square boards, under which its shape would be read as mattering; the two distances alone read the win class there at \ShapeBa{}, so by the rule fixed in advance board shape matters to how far the race predicts the game.
Set beside the base game, the worlds return more handles, \WorldRealMin{} to \WorldRealMax{} per layer on the four world networks of Section~\ref{sec:travels}, where the self-play agent of the large board holds \AzMoveLayerMin{} to \AzMoveLayerMax{}, and they include \tFact{}s that exist only under the changed rule, in a world where a perfect defender adds \DelayGapMean{} plies to the attacker's arrival (Table~\ref{tab:world-description}). The two ranges do not measure what a rule adds, because they differ in board, dictionary and \tFamily{}, and a world's \tNoise{} belongs to its firing density (Appendix~\ref{app:null}).

\begin{table}[htbp]
\centering\scriptsize
\caption{Self-play did not teach the worlds. How often the move played is an \tOnSchedule{}, on the positions where each \tFact{} holds, in the \tDelay{}: for a random mover, for a base-rules agent placed on the same positions, for the world's own self-play agent and for the taught network (one seed per agent). The first row of each block counts every scored position.}
\label{tab:world-selfplay}
\tablegap
\input{generated/table_world_selfplay}
\end{table}

\begin{table}[htbp]
\centering\scriptsize
\caption{The same for the taught network of the \tCoop{} (one seed). The rows of the two taught networks of the \tDelay{} are the last column of Table~\ref{tab:world-selfplay}.}
\label{tab:world-taught}
\tablegap
\input{generated/table_world_taught}
\end{table}

\begin{table}[htbp]
\centering\footnotesize
\caption{Whole-state-space numbers of the solved rule-variant worlds and of one board of another shape. They are exact and have no seed.}
\label{tab:world-description}
\tablegap
\input{generated/table_world_description}
\end{table}

%% file: generated/table_world_selfplay.tex
\setlength{\tabcolsep}{3pt}\begin{tabular}{@{}>{\raggedright\arraybackslash}p{.150\linewidth}>{\raggedright\arraybackslash}p{.345\linewidth}>{\raggedright\arraybackslash}p{.080\linewidth}>{\raggedright\arraybackslash}p{.080\linewidth}>{\raggedright\arraybackslash}p{.080\linewidth}>{\raggedright\arraybackslash}p{.080\linewidth}>{\raggedright\arraybackslash}p{.080\linewidth}@{}}
\toprule
world, agent & positions where & positions & random mover & base-rules agent & the world's own agent & taught network \\
\midrule
delay, self-play attacker & all positions & 94{,}567 & 8.97\% & 50.5\% & 54.3\% & 81.0\% \\
 & {\ttfamily att\_\allowbreak{}forced\_\allowbreak{}wait} & 36{,}072 & 7.99\% & 43.4\% & 47.0\% & 78.7\% \\
 & {\ttfamily att\_\allowbreak{}greedy\_\allowbreak{}inf} & 10{,}211 & 9.32\% & 32.7\% & 43.6\% & 72.8\% \\
 & {\ttfamily att\_\allowbreak{}greedy\_\allowbreak{}wrong} & 28{,}399 & 7.25\% & 36.4\% & 39.6\% & 73.0\% \\
 & {\ttfamily att\_\allowbreak{}only\_\allowbreak{}move} & 53{,}676 & 4.82\% & 41.8\% & 45.0\% & 76.5\% \\
 & {\ttfamily att\_\allowbreak{}sacrifice} & 12{,}059 & 6.82\% & 40.6\% & 43.0\% & 81.3\% \\
 & {\ttfamily rule\_\allowbreak{}forces\_\allowbreak{}base\_\allowbreak{}blunder} & 1{,}930 & 5.65\% & 24.3\% & 28.3\% & 61.2\% \\
 & {\ttfamily some\_\allowbreak{}schedule\_\allowbreak{}base\_\allowbreak{}blunder} & 5{,}516 & 11.8\% & 55.9\% & 53.6\% & 78.3\% \\
\addlinespace
delay, self-play defender & all positions & 81{,}590 & 26.4\% & 29.8\% & 35.8\% & 75.1\% \\
 & {\ttfamily att\_\allowbreak{}stalled} & 20{,}747 & 22.3\% & 26.3\% & 30.3\% & 81.2\% \\
 & {\ttfamily def\_\allowbreak{}only\_\allowbreak{}move} & 29{,}637 & 6.04\% & 8.29\% & 12.3\% & 60.3\% \\
 & {\ttfamily denial} & 15{,}336 & 16.5\% & 23.8\% & 32.1\% & 77.7\% \\
 & {\ttfamily wall\_\allowbreak{}move} & 36{,}960 & 20.1\% & 26.3\% & 33.8\% & 76.3\% \\
\bottomrule
\end{tabular}

%% file: generated/table_world_taught.tex
\setlength{\tabcolsep}{3pt}\begin{tabular}{@{}>{\raggedright\arraybackslash}p{.155\linewidth}>{\raggedright\arraybackslash}p{.345\linewidth}>{\raggedright\arraybackslash}p{.090\linewidth}>{\raggedright\arraybackslash}p{.090\linewidth}>{\raggedright\arraybackslash}p{.100\linewidth}>{\raggedright\arraybackslash}p{.100\linewidth}@{}}
\toprule
world, agent & positions where & positions & random mover & base-rules agent & taught network \\
\midrule
cooperative, taught & all positions & 234{,}327 & 21.6\% & 41.3\% & 77.9\% \\
 & {\ttfamily coop\_\allowbreak{}forced\_\allowbreak{}wait} & 71{,}113 & 16.9\% & 28.6\% & 71.2\% \\
 & {\ttfamily coop\_\allowbreak{}only\_\allowbreak{}move} & 83{,}765 & 4.36\% & 18.8\% & 70.2\% \\
 & {\ttfamily coop\_\allowbreak{}sacrifice} & 13{,}515 & 12.0\% & 17.4\% & 65.1\% \\
 & {\ttfamily partner\_\allowbreak{}reach\_\allowbreak{}boost} & 71{,}645 & 26.5\% & 45.2\% & 82.5\% \\
 & {\ttfamily rule\_\allowbreak{}forces\_\allowbreak{}base\_\allowbreak{}blunder} & 30{,}810 & 7.76\% & 10.0\% & 70.9\% \\
 & {\ttfamily some\_\allowbreak{}schedule\_\allowbreak{}base\_\allowbreak{}blunder} & 82{,}438 & 26.3\% & 42.9\% & 80.0\% \\
\bottomrule
\end{tabular}

%% file: generated/table_world_description.tex
\begin{tabular}{@{}ll@{}}
\toprule
quantity & value \\
\midrule
cooperative world on the four-by-four board: plies of the optimal joint plan from the start & 19 \\
four-by-eight board: the threshold under which board shape matters, fixed before the solve & 0.825 \\
four-by-eight board: balanced accuracy of the distances alone on the win class & 0.797 \\
cooperative world: plies of the optimal joint plan from the start & 20 \\
delay world: balanced accuracy of the distances alone on 'the defender can delay' & 0.831 \\
delay world: base rate of 'the defender can delay' & 0.963 \\
delay world: plies a perfect defender adds, mean over positions & 15.1 \\
delay world: share of positions the defender holds for ever & 0.0780 \\
\bottomrule
\end{tabular}

%% file: appendix/thresholds.tex
\paragraph{What it measures.}
Four numbers in the causal rule are thresholds: a candidate's shift must beat the random pushes' mean by three of their standard deviations (the \tStrict{}), beat the \tFake{} by \SetFakeMargin{} game-clustered standard errors, show a D3 effect above the random directions' band by one of its standard deviations, and fire on at least \SetFireFloor{} held-out \tScoring{}. A fifth sits in the \tSetTest{}: a feature set counts as standing out when its removal costs at least \SetSetZ{} standard deviations of the random sets more than their mean. This section says how each was chosen and what the counts become when each is moved to a stricter and to a looser value, with the count that random directions or decoy sets reach recomputed beside them, so that a reader can see whether a finding depends on where any one line was drawn.

\paragraph{Procedure.}
The grader keeps, for every candidate it tests and every random direction of the null program, the numbers the rule compares: the D2 score, the random pushes' mean, standard deviation and largest value, the \tFake{}'s score and its error, the D3 effect with the band's mean and standard deviation, and how often the candidate fires. The rule is applied to all of them again with one threshold changed: the \tStrict{} to two and to four standard deviations, the margin over the \tFake{} to one and to three standard errors, the D3 band to half and to twice its standard deviation, the firing floor to 3,000 and to 12,000 positions. At every setting the \tNoise{} is the share of random directions that pass the moved rule, times the number of candidates above the floor at that layer, borrowed across layers as in Table~\ref{tab:causal-agentfree}. Table~\ref{tab:thresholds} lists every constant of the rule with its role, and Table~\ref{tab:threshold-sweep} gives the counts. The four constants moved in Table~\ref{tab:threshold-sweep} are the ones the rule reads when it decides whether a tested candidate is \tReal{}, the decision the handle counts of Section~\ref{sec:results} are made of; the set-level bar, which decides the set counts of Table~\ref{tab:used-sets}, is moved in Table~\ref{tab:setbar-sweep}. Of the others, the sample sizes set how precise the scores are, and their effect is measured by the re-pass experiment of Section~\ref{sec:graders}; the parametric rule decides which facts the scores are computed against; the eligibility floors and the twin filter decide whether a candidate has scores to judge, and both floors sit below the \SetFireFloor{} floor the rule already applies; the state-fact bar enters the decision only on the value readout.

\begin{table}[t]
\centering\footnotesize
\caption{Every constant of the causal rule, what it does, and how it was chosen. A bar decides where a pass line sits; a floor decides which candidates can be tested at all; a sample size decides how precisely a band is known. The four constants moved in Table~\ref{tab:threshold-sweep} are the first four rows; the set-level bar of the last row is moved in Table~\ref{tab:setbar-sweep}.}
\label{tab:thresholds}
\tablegap
\begin{tabular}{@{}p{0.52\linewidth}p{0.2\linewidth}p{0.2\linewidth}@{}}
\toprule
constant & what it does & how chosen \\
\midrule
the \tStrict{}: beat every one of the \SetControls{} random pushes, and their mean by three standard deviations & bar of D2 & convention \\
beat the \tFake{} by \SetFakeMargin{} game-clustered standard errors & bar of D2 & convention \\
D3 effect above the random directions' band by one of its standard deviations & bar of D3 & convention \\
fire on at least \SetFireFloor{} held-out \tScoring{} to be counted \tReal{} & floor & derived \\
\SetControls{} random pushes, \SetRungDraws{} random directions in the D3 band, \SetPairs{} twin pairs & sample sizes & convention \\
a fact-true twin as far from the target as the fact-false twin, within a relative \SetDonorTol{} & filter on D3 & convention \\
on a \tStateFact{}, beat the value head's own gradient direction on at least \SetTowardFloor{} scored pairs & bar of D2 & convention \\
fire on at least \SetAliveCausal{} positions to be graded at all, and on \SetAliveDOne{} held-out positions to enter D1 & eligibility & derived \\
a parametric fact enters at the smallest parameter whose base rate is at most \SetRateTarget{} & defines a fact & convention \\
a feature set stands at least \SetSetZ{} standard deviations above \SetRandSets{} random sets & bar of the set-level test & convention \\
\bottomrule
\end{tabular}
\end{table}

\begin{table}[t]
\centering\footnotesize
\caption{The \tReal{} count beside its \tNoise{} when one threshold is moved. The self-play agent's three seeds, summed over layers; each cell is the \tReal{} count with the \tNoise{} in parentheses, borrowed across layers as in Table~\ref{tab:causal-agentfree}. The random directions behind every noise count fired about as often as a typical \tReal{} feature; their pass rate applies to the two floor rows as well, because every tested candidate, like every random direction, is scored on \SetPairs{} twin pairs, and directions as rare as the 3,000 floor admits were not run.}
\label{tab:threshold-sweep}
\tablegap
\input{generated/table_threshold}
\end{table}

\begin{table}[t]
\centering\footnotesize
\caption{The \tSetTest{}'s counts when its bar is moved. A feature set stands out when its removal costs more than the random sets' mean by at least the stated number of their standard deviations; the self-play agent's three seeds, every readable feature set on the agent-free pool, with the \tDecoy{}s that clear the same bar beside them, as in Table~\ref{tab:used-sets}.}
\label{tab:setbar-sweep}
\tablegap
\input{generated/table_setbar}
\end{table}

\paragraph{What it shows.}
The three bars decide whether a tested candidate passes, and moving any of them changes the count by at most \ThrBarMaxChangePct{} while the noise count stays near zero; its largest value anywhere in Table~\ref{tab:threshold-sweep} is \ThrNoiseMax{} (\ThrNoiseMaxWhere{}). The firing floor decides whether a candidate is tested at all, and moving it changes the count severalfold, from \ThrRealFloorLo{} at 3,000 positions to \ThrRealFloorHi{} at 12,000, again with the noise count near zero. The number of handles the paper reports is therefore set mainly by how rare a feature may be and still be testable, not by where the pass lines sit, and no setting of any one threshold closes the gap between a count and its noise count. The set-level bar behaves the same way (Table~\ref{tab:setbar-sweep}): at two standard deviations \SetBarFeatTwo{} of the readable feature sets stand out and \SetBarDecoyTwo{} decoy sets do, at four \SetBarFeatFour{} and \SetBarDecoyFour{}, so the set result does not depend on the bar's value either. The three sample sizes, \SetControls{} random pushes, \SetRungDraws{} random directions in the D3 band and \SetPairs{} twin pairs, are not thresholds: more draws make each band more precisely known without moving it. Their effect on the counts is measured in Section~\ref{sec:graders}, where the rule with these sizes inside it passes random directions on 0 to 1.5\% of trials and passes the agent's own \tReal{} features again on a fresh draw about half the time.

\paragraph{What it cannot distinguish.}
The thresholds are moved one at a time; no setting moves two of them together. The random directions were run at one firing frequency, about that of a typical \tReal{} feature, so the two floor rows apply a pass rate measured there to candidates that fire more rarely or more often; the rate carries because the test is the same test on the same number of twin pairs, but directions as rare as the 3,000 floor admits were not themselves run.

%% file: generated/table_threshold.tex
\begin{tabular}{@{}lrrr@{}}
\toprule
setting & seed 0 & seed 1 & seed 2 \\
\midrule
the paper's setting & 52 (0) & 62 (0) & 39 (3.8) \\
strict bar at 2 standard deviations & 59 (2.1) & 80 (0) & 44 (3.8) \\
strict bar at 4 standard deviations & 41 (0) & 47 (0) & 25 (0) \\
fake margin 1 SE & 53 (0.7) & 70 (0) & 43 (3.8) \\
fake margin 3 SE & 46 (0) & 50 (0) & 31 (0) \\
D3 band 0.5 standard deviations & 59 (2.1) & 69 (0) & 44 (3.8) \\
D3 band 2 standard deviations & 38 (0) & 51 (0) & 23 (1.9) \\
floor 3,000 fires & 150 (0) & 128 (0) & 52 (5.6) \\
floor 12,000 fires & 21 (0) & 28 (0) & 24 (2.5) \\
\bottomrule
\end{tabular}

%% file: generated/table_setbar.tex
\begin{tabular}{@{}lrrr@{}}
\toprule
set-level bar & seed 0 & seed 1 & seed 2 \\
\midrule
2 standard deviations & 44 of 49; decoys 0 of 90 & 47 of 53; decoys 2 of 94 & 53 of 58; decoys 8 of 99 \\
3 standard deviations (the paper's) & 40 of 49; decoys 0 of 90 & 46 of 53; decoys 1 of 94 & 52 of 58; decoys 5 of 99 \\
4 standard deviations & 39 of 49; decoys 0 of 90 & 44 of 53; decoys 1 of 94 & 51 of 58; decoys 3 of 99 \\
\bottomrule
\end{tabular}

%% file: appendix/planted.tex
\paragraph{What it measures.}
Section~\ref{sec:graders} measures what the causal rule lets through. This section measures what it catches. No feature of the dictionary is known in advance to be a handle, so we planted one into the network and sent it through the unchanged rule at increasing strengths, where a handle's strength is how much value-keeping play the network loses when the direction is removed. The question is the smallest strength at which the rule calls the planted handle \tReal{}, and how that floor compares with the handles the paper found.

\paragraph{Procedure.}
The planted handle is one direction in the first layer, for the rear-piece rule (every move that keeps the value moves the mover's rearmost piece). We draw a random unit direction and, on every position, set the activation's component along it to a fixed positive value where the rule holds and to the same value with the opposite sign where it does not; the value is three standard deviations of that component over the held-out positions. We then make the network's move choice depend on it: wherever the component is positive, the move head receives a push toward moving the rear piece, so the planted network favours rear-piece moves where the rule holds and plays as before where it does not. The push is sized so that removing the direction costs a chosen strength, 0.01, 0.02, 0.04, 0.08, 0.16 or 0.32 of value-keeping play, and at each strength \PlReps{} different random directions were planted. The rule sizes its random pushes by a candidate's effect on the value head, so the plant has to have one or the pushes against it would be tiny and the test too easy: writing the direction alone moves the value head by \PlWriteDv{} at the median, inside the range of the paper's handles, and two larger effects, 0.144 and \PlFootprintHigh{}, were added as a check. The candidate is the direction with the detector ``the component is positive''; D1 assigns it the rear-piece rule with a balanced accuracy of \PlDoneBa{} or better. Twins, the \tFake{} and the random pushes are built on the planted network's activations exactly as for any candidate, and the rule is that of Section~\ref{sec:protocol}. Three controls check the planting itself. The direction is written without any push on the move head, so that the write alone can be tested (\PlZeroN{} candidates: the five directions, each at the full write size with and without a small added effect on the value head and at a smaller write size). \PlNullDrawn{} random directions are sent through the planted network, of which \PlNullResolved{} fired often enough to be tested, to check that the modified network passes nothing it should not. And a variant that also pushes away from rear-piece moves where the rule is false is run beside the primary.

\paragraph{What it shows.}
The rule calls the planted handle \tReal{} from a strength of \PlFirstPassLow{}, where all \PlReps{} directions pass D2 and D3, and not at \PlLastFailLow{}. What stops it at \PlLastFailLow{} is the \tFake{}, not the random pushes: there all \PlStrictAtLastFail{} beat every push and the pushes' mean by three standard deviations, but \PlPerRowAtLastFail{} beat the fake by two game-clustered standard errors, a margin of about \PlBarLow{} for a score read on \SetPairs{} twin pairs. That floor could have been read from the report card before the run. Among the card's \PlCardN{} candidates at this layer with a comparable effect on the value head, the bar their own controls set has a median of \PlCardBar{} (a tenth of them below \PlCardBarLo{}, a tenth above \PlCardBarHi{}), and \PlFirstPassLow{} is the first tested strength above it. The handles the paper found cost a median \EffScoreMed{} when patched, two to four times the floor. When the handle's effect on the value head is larger than any real handle's, the random pushes grow with it, the bar rises to \PlBarHighA{} and \PlBarHighB{}, and the first strength counted is \PlFirstPassHigh{}. D3 passes at every strength, as it must for a handle whose whole effect is the fact's: the fact-false twin removes the direction's push and the fact-true twin leaves it in place. The controls behave as they should: the direction written without a push is not counted (largest $z$ \PlZeroMaxZ{}), none of the \PlNullResolved{} random directions is counted, and the two-way variant is counted at the same strengths as the primary.

\paragraph{What it cannot distinguish.}
The planted handle is one kind, a single direction written and read linearly at one layer, so it is the easiest case for a rule that tests one direction at a time; a handle spread over several directions, or read nonlinearly, may be counted at a smaller or a larger strength. The strengths double from step to step, so the floor is located between \PlLastFailLow{} and \PlFirstPassLow{}, not at a point. The random pushes carry a small component along the planted direction (a median \PlLeakMedian{} of its size); rows with that component removed are counted at the same strengths. It is one layer, one fact and one network.

%% file: appendix/future_work.tex
Interpretability methods are now run on production language models and their features read as evidence about what those models represent \citep{templeton2024scaling, gao2024scaling}, where no concept claim can be checked against the truth of the domain. A solved domain is where a method and its validators can be given measured error rates first, before the method is trusted where no truth is available. The recipe needs an exact oracle and a trained model, so its reach is set by where oracles exist and not by the game; what a checked benchmark says about the methods it grades is a matter of measurement, not of the domain's size.

On a solved world, concept discovery can be automated end to end and every step of it checked. The \tFamily{} is the one human choice left in the pipeline. It can be generated from a stated grammar of board and table terms, or proposed by a language model, and filtered by the \tTable{} through the gates the hand-written family passed. In the other direction, the grammar can be searched for the term whose firing set best matches a \tHandle{} that no \tFact{} names, so that the \tTable{} names what the agent found \citep{peng2025position}.

Any method that returns a direction and a detector fits the \tCard{}. Among them are dictionaries of other forms, attribution-based methods, sets of units proposed with no fact labels, and the \tCvec{} method at every layer and under more than one recipe. The same truth can grade validators we did not grade. A language model names a feature from its top-firing positions \citep{paulo2025autointerp}, and the \tTable{} says whether that name holds where the feature fires; steering scores \citep{turner2024steering} and aggregate dictionary metrics \citep{karvonen2025saebench} can be graded the same way. The named-but-false cell of Figure~\ref{fig:overview} can be filled from the human side by grading the game's own lore, luring potential and the folk rules among it, against the \tTable{}.

Agents trained on the unsolved $9{\times}9$ game can then be checked for the concepts validated here, as evidence about the agents and never a validation of truth. The \tBench{} carries over to any domain with an exact oracle, chess endgames under tablebases, other solved games, and settings where a checker decides every step, formal proof and program execution among them. Removing as many features of other facts on the same positions would show whether the cost of removal belongs to the \tFact{}, and would sharpen the set-level result.

%% file: main.bbl
\begin{thebibliography}{61}
\providecommand{\natexlab}[1]{#1}
\providecommand{\url}[1]{\texttt{#1}}
\expandafter\ifx\csname urlstyle\endcsname\relax
  \providecommand{\doi}[1]{doi: #1}\else
  \providecommand{\doi}{doi: \begingroup \urlstyle{rm}\Url}\fi

\bibitem[Anderson et~al.(2016)Anderson, Kleinberg, and
  Mullainathan]{anderson2016assessing}
Ashton Anderson, Jon Kleinberg, and Sendhil Mullainathan.
\newblock Assessing human error against a benchmark of perfection.
\newblock In \emph{Proceedings of the ACM SIGKDD International Conference on
  Knowledge Discovery and Data Mining}, 2016.
\newblock \doi{10.1145/2939672.2939803}.

\bibitem[Belinkov(2022)]{belinkov2022probing}
Yonatan Belinkov.
\newblock Probing classifiers: Promises, shortcomings, and advances.
\newblock \emph{Computational Linguistics}, 48\penalty0 (1):\penalty0 207--219,
  2022.

\bibitem[Belrose et~al.(2023)Belrose, Schneider-Joseph, Ravfogel, Cotterell,
  Raff, and Biderman]{belrose2023leace}
Nora Belrose, David Schneider-Joseph, Shauli Ravfogel, Ryan Cotterell, Edward
  Raff, and Stella Biderman.
\newblock {LEACE}: Perfect linear concept erasure in closed form.
\newblock In \emph{Advances in Neural Information Processing Systems}, 2023.

\bibitem[Bricken et~al.(2023)Bricken, Templeton, Batson,
  et~al.]{bricken2023monosemanticity}
Trenton Bricken, Adly Templeton, Joshua Batson, et~al.
\newblock Towards monosemanticity: Decomposing language models with dictionary
  learning.
\newblock Transformer Circuits Thread, 2023.

\bibitem[Chawla et~al.(2026)Chawla, Hall, and Lovato]{chawla2026metaothello}
Aviral Chawla, Galen Hall, and Juniper Lovato.
\newblock {MetaOthello}: A controlled study of multiple world models in
  transformers.
\newblock In \emph{International Conference on Machine Learning}, 2026.

\bibitem[Davis et~al.(2026)Davis, Ferrer, and Sukthankar]{probeedits2026}
Austin~L. Davis, Robinson~Vasquez Ferrer, and Gita Sukthankar.
\newblock Exploring the limits of probes for latent representation edits in
  {GPT} models.
\newblock \emph{AI}, 7\penalty0 (3), 2026.
\newblock \doi{10.3390/ai7030092}.

\bibitem[Elhage et~al.(2022)Elhage, Hume, Olsson,
  et~al.]{elhage2022superposition}
Nelson Elhage, Tristan Hume, Catherine Olsson, et~al.
\newblock Toy models of superposition.
\newblock \emph{arXiv preprint arXiv:2209.10652}, 2022.

\bibitem[Feldhus \& Kopf(2025)Feldhus and Kopf]{feldhus2025interpreting}
Nils Feldhus and Laura Kopf.
\newblock Interpreting language models through concept descriptions: A survey.
\newblock In \emph{Proceedings of the 8th BlackboxNLP Workshop}, pp.\
  149--162. Association for Computational Linguistics, 2025.
\newblock \doi{10.18653/v1/2025.blackboxnlp-1.8}.

\bibitem[Fomin et~al.(2026)Fomin, David, and LeVi]{internalstate2026}
Max Fomin, Elad David, and Amit LeVi.
\newblock Internal-state probes read the situation, not the action: Three
  negative results for pre-action misalignment monitoring.
\newblock \emph{arXiv preprint arXiv:2606.30449}, 2026.

\bibitem[Gao et~al.(2025)Gao, Dupr{\'e}~la Tour, Tillman,
  et~al.]{gao2024scaling}
Leo Gao, Tom Dupr{\'e}~la Tour, Henk Tillman, et~al.
\newblock Scaling and evaluating sparse autoencoders.
\newblock In \emph{International Conference on Learning Representations}, 2025.

\bibitem[Geiger et~al.(2021)Geiger, Lu, Icard, and Potts]{geiger2021causal}
Atticus Geiger, Hanson Lu, Thomas Icard, and Christopher Potts.
\newblock Causal abstractions of neural networks.
\newblock In \emph{Advances in Neural Information Processing Systems}, 2021.

\bibitem[Gupta et~al.(2024)Gupta, Arcuschin, Kwa, and
  Garriga-Alonso]{gupta2024interpbench}
Rohan Gupta, Iv{\'a}n Arcuschin, Thomas Kwa, and Adri{\`a} Garriga-Alonso.
\newblock {InterpBench}: Semi-synthetic transformers for evaluating mechanistic
  interpretability techniques.
\newblock In \emph{Advances in Neural Information Processing Systems, Datasets
  and Benchmarks}, 2024.

\bibitem[Gurnee et~al.(2023)Gurnee, Nanda, Pauly, Harvey, Troitskii, and
  Bertsimas]{gurnee2023haystack}
Wes Gurnee, Neel Nanda, Matthew Pauly, Katherine Harvey, Dmitrii Troitskii, and
  Dimitris Bertsimas.
\newblock Finding neurons in a haystack: Case studies with sparse probing.
\newblock \emph{Transactions on Machine Learning Research}, 2023.

\bibitem[Hammersborg \& Str{\"u}mke(2023)Hammersborg and
  Str{\"u}mke]{hammersborg2022reinforcement}
Patrik Hammersborg and Inga Str{\"u}mke.
\newblock Reinforcement learning in an adaptable chess environment for
  detecting human-understandable concepts.
\newblock \emph{IFAC-PapersOnLine}, 56\penalty0 (2):\penalty0 9050--9055, 2023.
\newblock \doi{10.1016/j.ifacol.2023.10.135}.

\bibitem[Harang et~al.(2025)Harang, Naradowsky, Gujju, and
  Miyao]{chess2025statetracking}
Romain Harang, Jason Naradowsky, Yaswitha Gujju, and Yusuke Miyao.
\newblock Tracking world states with language models: State-based evaluation
  using chess.
\newblock \emph{arXiv preprint arXiv:2508.19851}, 2025.

\bibitem[Hewitt \& Liang(2019)Hewitt and Liang]{hewitt2019control}
John Hewitt and Percy Liang.
\newblock Designing and interpreting probes with control tasks.
\newblock In \emph{Proceedings of EMNLP-IJCNLP}, 2019.

\bibitem[Huben et~al.(2024)Huben, Cunningham, Riggs~Smith, Ewart, and
  Sharkey]{cunningham2023sparse}
Robert Huben, Hoagy Cunningham, Logan Riggs~Smith, Aidan Ewart, and Lee
  Sharkey.
\newblock Sparse autoencoders find highly interpretable features in language
  models.
\newblock In \emph{International Conference on Learning Representations}, 2024.

\bibitem[Jacovi \& Goldberg(2020)Jacovi and Goldberg]{jacovi2020towards}
Alon Jacovi and Yoav Goldberg.
\newblock Towards faithfully interpretable {NLP} systems: How should we define
  and evaluate faithfulness?
\newblock In \emph{Proceedings of ACL}, 2020.

\bibitem[Jenner et~al.(2024)Jenner, Kapur, Georgiev, Allen, Emmons, and
  Russell]{jenner2024lookahead}
Erik Jenner, Shreyas Kapur, Vasil Georgiev, Cameron Allen, Scott Emmons, and
  Stuart Russell.
\newblock Evidence of learned look-ahead in a chess-playing neural network.
\newblock In \emph{Advances in Neural Information Processing Systems}, 2024.

\bibitem[Kamel et~al.(2025)Kamel, Rastogi, Ma, Ranganathan, and
  Zhu]{poker2025beliefs}
Adam Kamel, Tanish Rastogi, Michael Ma, Kailash Ranganathan, and Kevin Zhu.
\newblock Emergent world beliefs: Exploring transformers in stochastic games.
\newblock \emph{arXiv preprint arXiv:2512.23722}, 2025.

\bibitem[Karki(2024)]{karki2024evaluating}
Bigyan Karki.
\newblock Evaluating {AlphaZero} in a strongly solved game.
\newblock Master's thesis, University of Alberta, 2024.

\bibitem[Karvonen(2024)]{karvonen2024chess}
Adam Karvonen.
\newblock Emergent world models and latent variable estimation in chess-playing
  language models.
\newblock In \emph{Conference on Language Modeling}, 2024.

\bibitem[Karvonen et~al.(2024)Karvonen, Wright, Rager, Angell, Brinkmann,
  Smith, Mayrink~Verdun, Bau, and Marks]{karvonen2024measuring}
Adam Karvonen, Benjamin Wright, Can Rager, Rico Angell, Jannik Brinkmann, Logan
  Smith, Claudio Mayrink~Verdun, David Bau, and Samuel Marks.
\newblock Measuring progress in dictionary learning for language model
  interpretability with board game models.
\newblock In \emph{Advances in Neural Information Processing Systems}, 2024.

\bibitem[Karvonen et~al.(2025)Karvonen, Rager, Lin, Tigges, Bloom, Chanin, Lau,
  Farrell, et~al.]{karvonen2025saebench}
Adam Karvonen, Can Rager, Johnny Lin, Curt Tigges, Joseph Bloom, David Chanin,
  Yeu-Tong Lau, Eoin Farrell, et~al.
\newblock {SAEBench}: A comprehensive benchmark for sparse autoencoders in
  language model interpretability.
\newblock In \emph{International Conference on Machine Learning}, 2025.

\bibitem[Kim et~al.(2018)Kim, Wattenberg, Gilmer, Cai, Wexler, Vi{\'e}gas, and
  Sayres]{kim2018tcav}
Been Kim, Martin Wattenberg, Justin Gilmer, Carrie Cai, James Wexler, Fernanda
  Vi{\'e}gas, and Rory Sayres.
\newblock Interpretability beyond feature attribution: Quantitative testing
  with concept activation vectors ({TCAV}).
\newblock In \emph{International Conference on Machine Learning}, 2018.

\bibitem[Kong et~al.(2026)Kong, Ram, and Yu]{alphazero2026sparse}
Brent Kong, Tejas Ram, and Tony~Yue Yu.
\newblock {AlphaZero} in sparsely rewarded games: Limits and auxiliary
  supervision.
\newblock \emph{arXiv preprint arXiv:2607.08984}, 2026.

\bibitem[Korznikov et~al.(2026)Korznikov, Galichin, Dontsov, Rogov, Oseledets,
  and Tutubalina]{korznikov2026sanity}
Anton Korznikov, Andrey Galichin, Alexey Dontsov, Oleg Rogov, Ivan Oseledets,
  and Elena Tutubalina.
\newblock Sanity checks for sparse autoencoders: Do {SAEs} beat random
  baselines?
\newblock \emph{arXiv preprint arXiv:2602.14111}, 2026.

\bibitem[Koushik et~al.(2026)Koushik, Kanojia, and Treharne]{misrouted2026}
Girish~A. Koushik, Diptesh Kanojia, and Helen Treharne.
\newblock Decodable but misrouted: Sparse features uncover a readout gap in
  vision-language models for harmful meme detection.
\newblock \emph{arXiv preprint arXiv:2609.18860}, 2026.

\bibitem[Lange et~al.(2026)Lange, Goldstein, Maher, and
  Dearstyne]{lange2026clt}
Georg Lange, Rick Goldstein, Kamal Maher, and Katherine Dearstyne.
\newblock Cross-layer transcoders are incentivized to learn unfaithful
  circuits.
\newblock In \emph{ICML 2026 Workshop on Mechanistic Interpretability}, 2026.

\bibitem[Lee et~al.(2026)Lee, Vi{\'e}gas, and Wattenberg]{tpr2026}
Andrew Lee, Fernanda Vi{\'e}gas, and Martin Wattenberg.
\newblock Tensor product representation probes reveal shared structure across
  linear directions.
\newblock \emph{arXiv preprint arXiv:2605.09967}, 2026.

\bibitem[Li et~al.(2023)Li, Hopkins, Bau, Vi{\'e}gas, Pfister, and
  Wattenberg]{li2023emergent}
Kenneth Li, Aspen~K. Hopkins, David Bau, Fernanda Vi{\'e}gas, Hanspeter
  Pfister, and Martin Wattenberg.
\newblock Emergent world representations: Exploring a sequence model trained on
  a synthetic task.
\newblock In \emph{International Conference on Learning Representations}, 2023.

\bibitem[Lin et~al.(2024)Lin, Lake, and Ma]{lin2024limitations}
Daisy Lin, Brenden Lake, and Wei~Ji Ma.
\newblock Limitations in planning ability in {AlphaZero}.
\newblock In \emph{Conference on Cognitive Computational Neuroscience}, 2024.

\bibitem[Lindner et~al.(2023)Lindner, Kram{\'a}r, Farquhar, Rahtz, McGrath, and
  Mikulik]{lindner2023tracr}
David Lindner, J{\'a}nos Kram{\'a}r, Sebastian Farquhar, Matthew Rahtz, Thomas
  McGrath, and Vladimir Mikulik.
\newblock Tracr: Compiled transformers as a laboratory for interpretability.
\newblock In \emph{Advances in Neural Information Processing Systems}, 2023.

\bibitem[Lomasov et~al.(2025)Lomasov, Goldfeder, Erol, So, Yan, Howard, Kutz,
  and Shwartz~Ziv]{lomasov2025chess}
Semyon Lomasov, Judah Goldfeder, Mehmet~Hamza Erol, Matthew So, Yao Yan,
  Addison Howard, Nathan Kutz, and Ravid Shwartz~Ziv.
\newblock Exploring human-{AI} conceptual alignment through the prism of chess.
\newblock In \emph{Advances in Neural Information Processing Systems, Creative
  AI Track}, 2025.

\bibitem[Lovering et~al.(2022)Lovering, Forde, Konidaris, Pavlick, and
  Littman]{lovering2022evaluation}
Charles Lovering, Jessica~Zosa Forde, George Konidaris, Ellie Pavlick, and
  Michael~L. Littman.
\newblock Evaluation beyond task performance: Analyzing concepts in {AlphaZero}
  in {Hex}.
\newblock In \emph{Advances in Neural Information Processing Systems}, 2022.

\bibitem[Luo(2026)]{matched2026interventions}
Daming Luo.
\newblock When are sparse feature interventions actually localized? matched
  evaluation for {SAE}-based safety control.
\newblock \emph{arXiv preprint arXiv:2607.10226}, 2026.

\bibitem[Lysn{\ae}s-Larsen et~al.(2025)Lysn{\ae}s-Larsen, Eggen, and
  Str{\"u}mke]{lysnaes2025probing}
Jacob Lysn{\ae}s-Larsen, Marte Eggen, and Inga Str{\"u}mke.
\newblock Probing the probes: Methods and metrics for concept alignment.
\newblock \emph{arXiv preprint arXiv:2511.04312}, 2025.

\bibitem[Makelov et~al.(2024)Makelov, Lange, Geiger, and
  Nanda]{makelov2023subspace}
Aleksandar Makelov, Georg Lange, Atticus Geiger, and Neel Nanda.
\newblock Is this the subspace you are looking for? {An} interpretability
  illusion for subspace activation patching.
\newblock In \emph{International Conference on Learning Representations}, 2024.

\bibitem[Marasco \& Givigi(2025)Marasco and Givigi]{marasco2025tictactoe}
Anthony Marasco and Sidney Givigi.
\newblock Can {AlphaZero} master human concepts in tic-tac-toe?
\newblock In \emph{IEEE International Conference on Systems, Man, and
  Cybernetics}, 2025.
\newblock doi:10.1109/SMC58881.2025.11343571.

\bibitem[McGrath et~al.(2022)McGrath, Kapishnikov, Toma{\v{s}}ev, Pearce,
  Wattenberg, Hassabis, Kim, Paquet, and Kramnik]{mcgrath2022acquisition}
Thomas McGrath, Andrei Kapishnikov, Nenad Toma{\v{s}}ev, Adam Pearce, Martin
  Wattenberg, Demis Hassabis, Been Kim, Ulrich Paquet, and Vladimir Kramnik.
\newblock Acquisition of chess knowledge in {AlphaZero}.
\newblock \emph{Proceedings of the National Academy of Sciences}, 119\penalty0
  (47):\penalty0 e2206625119, 2022.
\newblock \doi{10.1073/pnas.2206625119}.

\bibitem[M{\'e}loux et~al.(2026)M{\'e}loux, Pimentel, Portet, and
  Peyrard]{meloux2026validating}
Maxime M{\'e}loux, Tiago Pimentel, Fran{\c{c}}ois Portet, and Maxime Peyrard.
\newblock Validating causal abstraction metrics on simulated complex systems.
\newblock \emph{arXiv preprint arXiv:2607.00267}, 2026.

\bibitem[P{\'a}lsson \& Bj{\"o}rnsson(2023)P{\'a}lsson and
  Bj{\"o}rnsson]{palsson2023unveiling}
A{\dh}alsteinn P{\'a}lsson and Yngvi Bj{\"o}rnsson.
\newblock Unveiling concepts learned by a world-class chess-playing agent.
\newblock In \emph{Proceedings of IJCAI}, pp.\  4864--4872, 2023.

\bibitem[P{\'a}lsson \& Bj{\"o}rnsson(2024)P{\'a}lsson and
  Bj{\"o}rnsson]{palsson2024empirical}
A{\dh}alsteinn P{\'a}lsson and Yngvi Bj{\"o}rnsson.
\newblock Empirical evaluation of concept probing for game-playing agents.
\newblock In \emph{ECAI}, pp.\  874--881, 2024.
\newblock doi:10.3233/FAIA240574.

\bibitem[Paulo \& Belrose(2025)Paulo and Belrose]{paulo2025seeds}
Gon{\c{c}}alo Paulo and Nora Belrose.
\newblock Sparse autoencoders trained on the same data learn different
  features.
\newblock \emph{arXiv preprint arXiv:2501.16615}, 2025.

\bibitem[Paulo et~al.(2025)Paulo, Mallen, Juang, and
  Belrose]{paulo2025autointerp}
Gon{\c{c}}alo Paulo, Alex Mallen, Caden Juang, and Nora Belrose.
\newblock Automatically interpreting millions of features in large language
  models.
\newblock In \emph{International Conference on Machine Learning}, 2025.

\bibitem[Peng et~al.(2026)Peng, Movva, Kleinberg, Pierson, and
  Garg]{peng2025position}
Kenny Peng, Rajiv Movva, Jon Kleinberg, Emma Pierson, and Nikhil Garg.
\newblock Position: Use sparse autoencoders to discover unknowns.
\newblock In \emph{International Conference on Machine Learning}, 2026.

\bibitem[Reblitz-Richardson(2026)]{reblitz2026calibrating}
Orion Reblitz-Richardson.
\newblock Calibrating interpretability instruments before trusting their
  verdicts.
\newblock \emph{arXiv preprint arXiv:2609.14754}, 2026.

\bibitem[Richens et~al.(2025)Richens, Everitt, and Abel]{richens2025general}
Jonathan Richens, Tom Everitt, and David Abel.
\newblock General agents need world models.
\newblock In \emph{International Conference on Machine Learning}, 2025.

\bibitem[Schut et~al.(2025)Schut, Toma{\v{s}}ev, McGrath, Hassabis, Paquet, and
  Kim]{schut2025bridging}
Lisa Schut, Nenad Toma{\v{s}}ev, Thomas McGrath, Demis Hassabis, Ulrich Paquet,
  and Been Kim.
\newblock Bridging the human--{AI} knowledge gap through concept discovery and
  transfer in {AlphaZero}.
\newblock \emph{Proceedings of the National Academy of Sciences}, 2025.
\newblock doi:10.1073/pnas.2406675122.

\bibitem[Sheng \& Fu(2026)Sheng and Fu]{circuits2026claims}
Yang Sheng and Jie Fu.
\newblock Circuit claims depend on what is extracted and how it is compared.
\newblock \emph{arXiv preprint arXiv:2607.18921}, 2026.

\bibitem[Sturtevant(2019)]{sturtevant2019strongly}
Nathan~R. Sturtevant.
\newblock On strongly solving {Chinese} checkers.
\newblock In \emph{Advances in Computer Games}, 2019.
\newblock doi:10.1007/978-3-030-65883-0\_13.

\bibitem[Tan et~al.(2026)Tan, Zhao, Qin, Wang, Feldman, Gallos, Kantor, Menkov,
  and Wang]{gohr2026}
Shiwei Tan, Yusong Zhao, Weiyi Qin, Wentian Wang, Jacob Feldman, Lazaros~K.
  Gallos, Paul~B. Kantor, Vladimir Menkov, and Hao Wang.
\newblock Interpretable {GOHR} agents via sparse autoencoders.
\newblock \emph{arXiv preprint arXiv:2607.25132}, 2026.

\bibitem[Templeton et~al.(2024)Templeton, Conerly, Marcus, Lindsey, Bricken,
  et~al.]{templeton2024scaling}
Adly Templeton, Tom Conerly, Jonathan Marcus, Jack Lindsey, Trenton Bricken,
  et~al.
\newblock Scaling monosemanticity: Extracting interpretable features from
  {Claude 3 Sonnet}.
\newblock Transformer Circuits Thread, 2024.

\bibitem[Terauchi et~al.(2024)Terauchi, Kubota, and
  Matsuzaki]{matsuzaki2024mini2048}
Shunsuke Terauchi, Takaharu Kubota, and Kiminori Matsuzaki.
\newblock Using strongly solved {Mini2048} to analyze players with {N}-tuple
  networks.
\newblock In \emph{Technologies and Applications of Artificial Intelligence},
  volume 2075 of \emph{Communications in Computer and Information Science},
  pp.\  165--178, 2024.
\newblock \doi{10.1007/978-981-97-1714-9_14}.

\bibitem[Tiwari et~al.(2026)Tiwari, Davis, Sinha, and Weaver]{decodability2026}
Devesh Tiwari, Camille Davis, Shivank Sinha, and Talia Weaver.
\newblock Decodability is not causality: Dissociating probe readouts from
  behavioral drivers via {SAE} decomposition.
\newblock \emph{arXiv preprint arXiv:2609.18080}, 2026.

\bibitem[Turner et~al.(2024)Turner, Thiergart, Leech, Udell, Vazquez, Mini, and
  MacDiarmid]{turner2024steering}
Alexander~Matt Turner, Lisa Thiergart, Gavin Leech, David Udell, Juan~J.
  Vazquez, Ulisse Mini, and Monte MacDiarmid.
\newblock Steering language models with activation engineering.
\newblock \emph{arXiv preprint arXiv:2308.10248}, 2024.

\bibitem[Venhoff et~al.(2024)Venhoff, Calinescu, Torr, and Schroeder~de
  Witt]{sage2024scalable}
Constantin Venhoff, Anisoara Calinescu, Philip Torr, and Christian Schroeder~de
  Witt.
\newblock {SAGE}: Scalable ground truth evaluations for large sparse
  autoencoders.
\newblock \emph{arXiv preprint arXiv:2410.07456}, 2024.

\bibitem[Wang et~al.(2023)Wang, Gleave, Tseng, Pelrine, Belrose, Miller,
  Dennis, Duan, et~al.]{wang2023adversarial}
Tony~T. Wang, Adam Gleave, Tom Tseng, Kellin Pelrine, Nora Belrose, Joseph
  Miller, Michael~D. Dennis, Yawen Duan, et~al.
\newblock Adversarial policies beat superhuman {Go} {AI}s.
\newblock In \emph{International Conference on Machine Learning}, 2023.

\bibitem[Wu et~al.(2025)Wu, Arora, Geiger, Wang, Huang, Jurafsky, Manning, and
  Potts]{wu2025axbench}
Zhengxuan Wu, Aryaman Arora, Atticus Geiger, Zheng Wang, Jing Huang, Dan
  Jurafsky, Christopher~D. Manning, and Christopher Potts.
\newblock {AxBench}: Steering {LLMs}? even simple baselines outperform sparse
  autoencoders.
\newblock In \emph{International Conference on Machine Learning}, 2025.

\bibitem[Yuan \& S{\o}gaard(2025)Yuan and S{\o}gaard]{othello2025revisiting}
Yifei Yuan and Anders S{\o}gaard.
\newblock Revisiting the {Othello} world model hypothesis.
\newblock \emph{arXiv preprint arXiv:2503.04421}, 2025.

\bibitem[Zhang \& Nanda(2024)Zhang and Nanda]{zhang2024patching}
Fred Zhang and Neel Nanda.
\newblock Towards best practices of activation patching in language models:
  Metrics and methods.
\newblock In \emph{International Conference on Learning Representations}, 2024.

\end{thebibliography}
